\pdfoutput=1
\documentclass[10pt,letterpaper]{article}
\usepackage[T1]{fontenc}
\PassOptionsToPackage{table}{xcolor}

\usepackage[pagenumbers]{agilab}
\renewenvironment{figure*}[1][t]{\begin{figure}[!htbp]}{\end{figure}}
\renewenvironment{table*}[1][t]{\begin{table}[!htbp]}{\end{table}}
\usepackage{array}
\usepackage{makecell}
\usepackage{multirow}
\usepackage{pifont}
\usepackage{placeins}
\usepackage{tcolorbox}
\usepackage{tikz}
\usetikzlibrary{arrows.meta,positioning,fit,calc,backgrounds}

\newcommand{\cmark}{\ding{51}}
\newcommand{\xmark}{\ding{55}}

\let\origresizebox\resizebox
\renewcommand{\resizebox}[3]{%
  \ifx#1\columnwidth
    \sbox0{#3}%
    \ifdim\wd0>\linewidth \origresizebox{\linewidth}{#2}{\usebox0}\else\usebox0\fi
  \else
    \origresizebox{#1}{#2}{#3}%
  \fi
}

\usepackage[pagebackref,breaklinks,colorlinks,allcolors=wagiblue]{hyperref}

\newcommand{\method}{Design2Real\xspace}
\newcommand{\papertitle}{\method: Programmable Indoor Walkthrough Video Generation from Floor Plans}
\title{\papertitle}
\author{Chenxi Song, YuJie Yan, Jiuyun Zhang, Zirui Li, Minghui Hu, Chi Zhang}
\wagilogo{\includegraphics[height=0.27in]{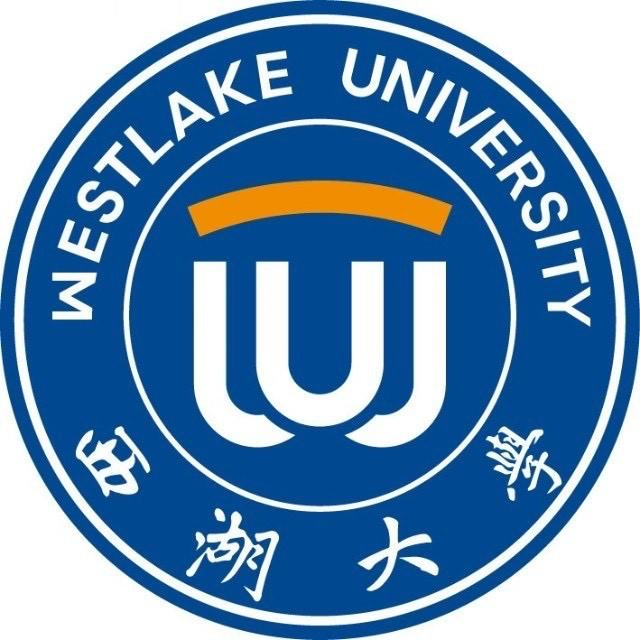}}

\hypersetup{
  pdftitle={Design2Real: Programmable Indoor Walkthrough Video Generation from Floor Plans},
  pdfauthor={Chenxi Song, YuJie Yan, Jiuyun Zhang, Zirui Li, Minghui Hu, Chi Zhang}
}

\begin{document}

\vspace*{-0.50in}%
\wagibanner
\vspace{6pt}

\begin{tcolorbox}[
  colback=wagiblue!4,
  colframe=wagiblue!40,
  boxrule=0.6pt,
  arc=10pt,
  left=22pt,
  right=22pt,
  top=8pt,
  bottom=8pt,
  before skip=0pt,
  after skip=0pt
]
  {\centering
    {\LARGE\bfseries \papertitle\par}
    \vspace{8pt}
    {\large
      Chenxi Song\textsuperscript{1,*}\quad
      YuJie Yan\textsuperscript{2,*}\quad
      Jiuyun Zhang\textsuperscript{2}\quad
      Zirui Li\textsuperscript{2}\quad
      Minghui Hu\textsuperscript{3}\quad
      Chi Zhang\textsuperscript{1,\ensuremath{\dagger}}\par}
    \vspace{4pt}
    {\normalsize
      \textsuperscript{1}Westlake University\quad
      \textsuperscript{2}Nanyang Technological University\quad
      \textsuperscript{3}Spellbrush\par}
    \vspace{4pt}
    {\large
      \href{https://chenxi-song.github.io/design2real/}{%
        \textcolor{red}{\texttt{https://chenxi-song.github.io/design2real/}}}\par}
  }
  \vspace{4pt}
  {\renewenvironment{abstract}{\centerline{\large\bfseries Abstract}\vspace{4pt}\itshape\noindent}{\par}%
   \begin{abstract}
Video generation models show strong potential for architectural visualization and interior design, motivating \emph{floor-plan-conditioned indoor walkthrough generation} from 2D layouts, style prompts, and optional furniture references.
However, existing layout- and reference-conditioned generators rely on sparse 2D cues that suffer 3D layout drift under large viewpoint changes, incur cross-object interference under multi-reference conditioning, and lose historical object appearances beyond finite context windows.
To address these challenges jointly, we present \textbf{\method}, coupling a coding agent with a pretrained reference-to-video model around a verifiable, editable 3D scene program.
First, to enforce view-consistent 3D geometry, \emph{agent-driven 3D scene programming} converts 2D floor plans into deterministically verified 3D box programs rendered into Depth--UV--Front (DUVF) proxy videos (depth, surface semantics, and front-face orientations), enabling accurate camera/layout control and localized edits.
Second, to customize furniture appearances without cross-object interference, \emph{region-routed reference conditioning} adapts the backbone via LoRA, keeping reference image tokens globally readable while routing each object's text line and reference binding to its 2D projected region under regional supervision.
Third, to prevent cross-clip appearance drift, a training-free \emph{object-centric revisit memory} caches generated furniture appearances by persistent 3D IDs and re-injects them as references upon revisit.
Across real indoor captures and 36 floor-plan designs, \method cuts camera pose errors by 42\%--46\% and doubles 3D layout mIoU ($0.400$ vs.\ $0.199$) over the state-of-the-art layout-conditioned generator LIFT, raises floor-plan layout mIoU by up to 48\%, and substantially improves multi-object reference fidelity and revisit consistency.
\end{abstract}
}
\end{tcolorbox}

\begingroup
  \renewcommand{\thefootnote}{}
  \footnotetext[0]{%
    \textsuperscript{*}\,Equal contribution.\quad
    \textsuperscript{\ensuremath{\dagger}}\,Corresponding author.}
\endgroup
\vspace{6pt}

\noindent\begin{minipage}{\textwidth}
  \centering
  \captionsetup{skip=4pt,hypcap=false}
  \includegraphics[width=0.92\linewidth]{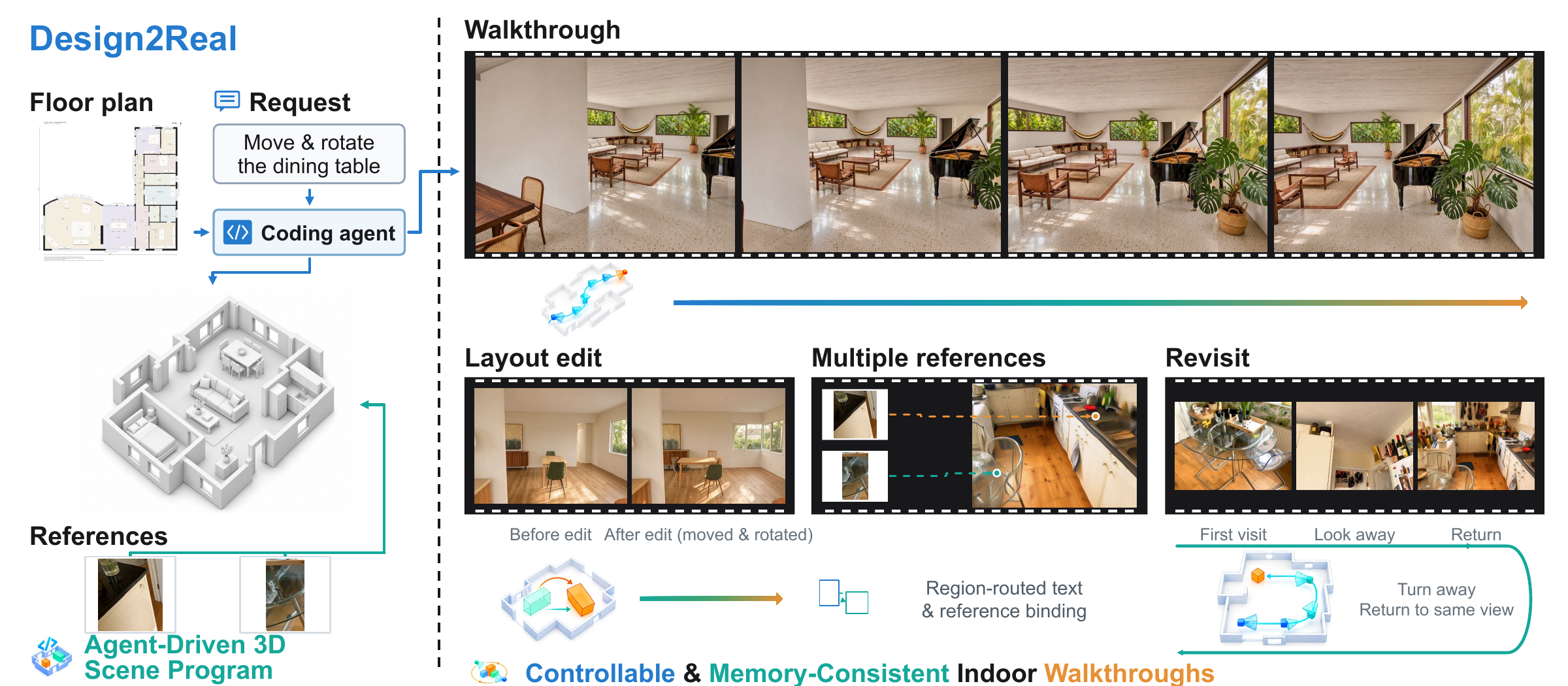}
  \captionof{figure}{\textbf{\method: programmable indoor walkthrough video generation from floor plans.} A coding agent writes an editable scene program from the floor plan and user requests, specifying the layout and camera path. A proxy video rendered from this program guides walkthrough generation alongside an externally generated first-frame image and optional object references. The panels show walkthrough generation, layout editing, multiple object-reference binding, and revisiting from distinct examples; the white room model and trajectory icons are schematic.}
  \label{fig:teaser}
\end{minipage}
\clearpage

\section{Introduction}
\label{sec:intro}

Recent video generation models have achieved remarkable progress in synthesizing photorealistic scenes with rich visual detail and continuous viewpoint changes, offering a promising pathway for virtual environment construction, architectural visualization, and interactive content creation.
However, existing generators primarily rely on text prompts or global reference images, making it difficult to specify the precise spatial layouts, object placements, and geometric relationships required for interior and architectural design.
To improve spatial controllability, recent studies have explored \emph{map-conditioned scene generation} using structured layouts such as 2D floor plans, top-down layouts, or object position maps.
Unlike text prompts, spatial maps explicitly define room topology, furniture placement, and inter-object relationships, allowing users to plan and edit scenes directly on a layout without manually constructing 3D assets.
Following this direction, we focus on \emph{floor-plan-conditioned indoor walkthrough generation}: given a floor plan, user specifications for furniture layout and interior style, and optional furniture reference images, we aim to synthesize photorealistic walkthrough videos that adhere to the specified spatial structure and object appearances under continuous viewpoint exploration.

Although spatial maps provide explicit layout specifications, translating 2D constraints into cross-view-consistent 3D scenes remains challenging.
One line of work reconstructs explicit 3D scenes or panoramic representations~\cite{nguyen2024housecrafter,li2026homeworld,jia2026panoworld} from floor plans for structural modeling and indoor visualization.
Another line directly conditions video generation on layout cues; for instance, LIFT~\cite{ji2026lift} combines camera rays with 2D object bounding boxes to guide synthesis.
However, 2D boxes do not explicitly capture 3D depth, object orientation, or occlusion relationships, often causing layout drift under continuous viewpoint changes.
Furthermore, indoor walkthroughs require fine-grained appearance control over multiple furniture items across different rooms or outside the initial field of view.
While existing reference-conditioned video models can preserve single-subject appearance, supplying reference images and text descriptions for multiple objects simultaneously often causes cross-object feature interference and inaccurate reference-to-object correspondence.

Maintaining scene consistency during long-horizon exploration further compounds the challenge.
An indoor walkthrough typically spans multiple consecutive video clips; when the camera revisits a region later, the generator must recover both the spatial layout and fine-grained visual attributes such as furniture color, material, and texture.
Constrained by the finite context window of video diffusion models, visual information from earlier clips becomes inaccessible once those frames leave the active window, causing appearance drift upon revisit.
Although recent long-video and world-modeling approaches incorporate historical context, accurately binding historical appearances to specific scene entities and restoring them upon revisit remains an open challenge.

Addressing these challenges requires jointly achieving precise spatial control, multi-object appearance customization, and long-horizon consistency.
To this end, we present \textbf{\method}, an indoor walkthrough generation framework coupling a coding agent with a pretrained video generation model (\cref{fig:teaser}).
Our core idea is to enforce accurate spatial constraints via a programmable 3D scene representation while integrating object-level reference conditioning and revisit memory for controllable, consistent synthesis.
Specifically, \method comprises two main parts: a coding agent first translates a 2D floor plan into a verifiable, editable 3D scene program; subsequently, 3D geometric conditions, object appearance references, and revisit memory jointly guide a pretrained reference-to-video backbone~\cite{minimax2026h3} to synthesize photorealistic indoor walkthroughs.

Inspired by programmable world models such as Code World Model (CWM)~\cite{chen2026cwm}, which compile executable 3D scene programs into geometric proxy videos, we develop \emph{agent-driven 3D scene programming} to convert 2D floor plans into 3D scenes with explicit layouts and camera trajectories.
Given a floor plan and user requirements, the coding agent builds a coarse 3D box scene (walls, doors, windows, oriented furniture boxes, and a camera path) and iteratively refines it via deterministic geometric checks on metric scale, collisions, and trajectory feasibility.
We then render the verified scene along the camera path into a Depth--UV--Front (DUVF) structural proxy video encoding log depth (D), chroma-coded surface semantics (U, V), and object front-face orientations (F), alongside per-frame 2D object projections.
This frame-aligned 3D guidance enables the video model to follow the specified layout and camera motion while supporting flexible edits such as moving, adding, or removing furniture.

Second, while the 3D structural proxy provides explicit geometric constraints, coarse bounding boxes do not specify fine-grained visual appearances for individual furniture items.
We therefore propose \emph{region-routed reference conditioning}, which establishes an explicit link between each object's appearance reference and its corresponding spatial region so that multiple reference conditions act accurately on their designated targets.
Combining the structural proxy with the reference-to-video capability of the pretrained backbone via LoRA~\cite{hu2021lora} from an image-generated initial frame, we keep reference image tokens globally readable while routing each furniture item's text line and reference binding to its 2D projected region under target-region training supervision, effectively mitigating cross-object appearance interference.
This enables the model to synthesize target furniture appearances---including objects that enter the field of view only after the initial frame---while adhering to the 3D layout.

Finally, to address the loss of historical object appearances during long-horizon exploration, we introduce an \emph{object-centric revisit memory}.
Leveraging the persistent object identifiers defined in the 3D scene program, our mechanism stores previously generated appearances as retrievable visual memory entries and restores them upon viewpoint revisit.
Specifically, we segment and record the visual appearance of generated furniture under its object identifier; when the camera returns to the corresponding region in a later clip, the historical appearance is retrieved and re-injected into the video generation model as a reference condition, preserving visual consistency even after earlier frames have exited the model's context window.

Extensive evaluations on real-world indoor benchmarks and diverse floor-plan designs demonstrate that \method substantially improves camera trajectory adherence, 3D spatial layout accuracy, multi-object appearance fidelity, and long-horizon revisit consistency over existing baselines, while supporting flexible scene editing.
Our main contributions are summarized as follows:
\begin{itemize}[leftmargin=*,nosep,topsep=2pt]
    \item \textbf{Agent-driven 3D scene construction:} We propose \method and an agent-driven 3D scene programming method that converts indoor floor plans into verifiable, editable 3D scene programs and structural proxy videos for explicit control over spatial layout and camera motion.
    \item \textbf{Region-routed multi-object reference conditioning:} We propose a multi-object reference conditioning method with regional attention routing that binds target reference appearances to their corresponding spatial regions for joint control over 3D layout and multiple furniture appearances.
    \item \textbf{Object-centric revisit memory:} We propose a long-horizon revisit memory mechanism based on persistent object identifiers that retrieves and re-injects previously generated object appearances to maintain visual consistency across extended indoor walkthroughs.
\end{itemize}

\begin{figure*}[t]
\centering
\includegraphics[width=0.95\linewidth]{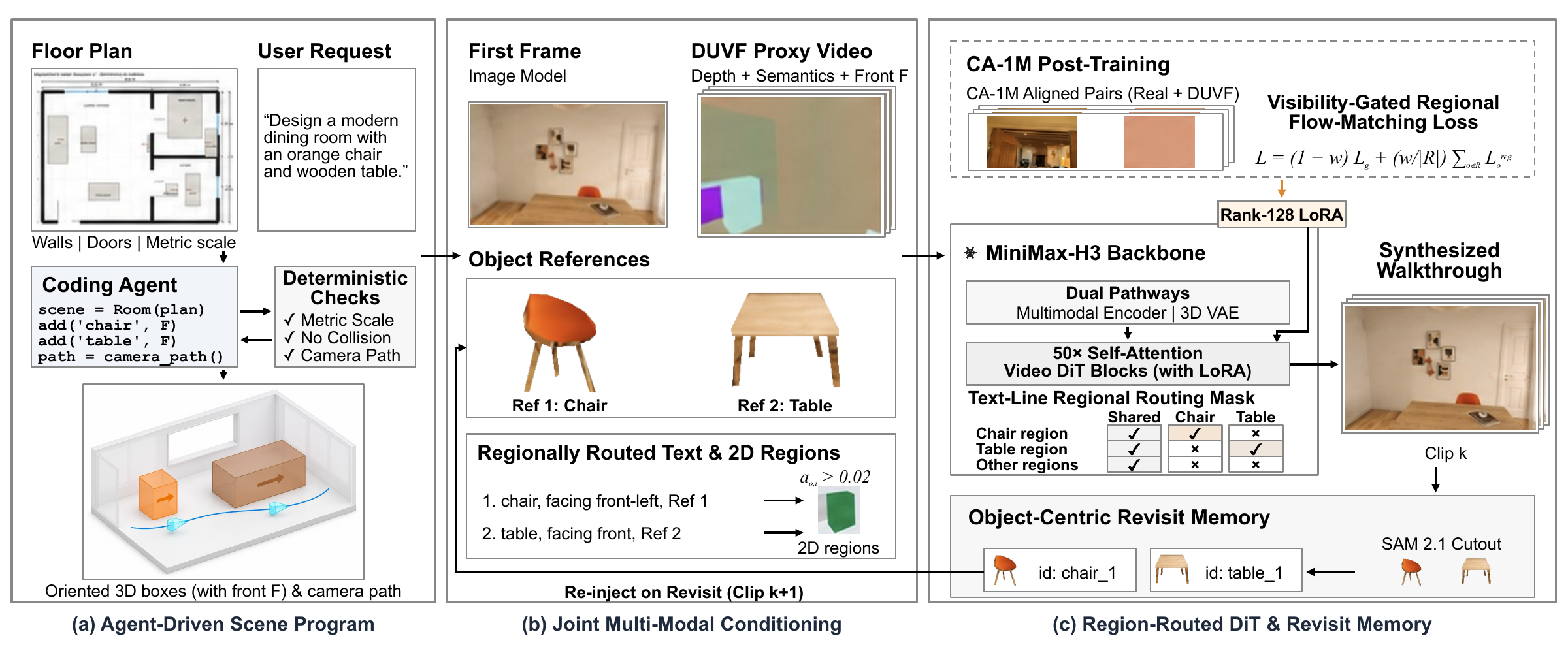}
\caption{\textbf{Overview of \method.}
(a) A coding agent converts a floor plan and furniture requests into a scene program, with deterministic checks returning feedback.
(b) The first frame, DUVF proxy video, object references, structured text and projected object regions form the joint inputs.
(c) The frozen H3 backbone uses text-line regional routing and a LoRA adapter to generate a walkthrough. Object-centric memory caches furniture cutouts by persistent ID and re-injects them as references on revisit. The orange dashed arrow denotes post-training supervision from aligned CA-1M real/proxy pairs with a regional loss. The room, reference and walkthrough thumbnails are illustrative examples.}
\label{fig:overview}
\end{figure*}

\section{Related Work}
\label{sec:related}

\paragraph{Map-Conditioned and Programmable Scene Generation.}
Existing layout- and floor-plan-conditioned methods reconstruct 3D room meshes~\cite{nguyen2024housecrafter,fang2025spatialgen,zhou2025roomcraft}, asset-populated layouts~\cite{li2026homeworld,yang2023holodeck,aguinakang2024openuniverse,yang2024scenecraft,chen2025roompilot,ainetter2026absolute,zeng2026plancraft}, or panoramic tours~\cite{jia2026panoworld}, while Code-as-Room~\cite{yang2026codeasroom} synthesizes Blender box proxies from top-down views via VLM critiques.
Meanwhile, programmable world models (CWM~\cite{chen2026cwm}, PWM~\cite{huang2026pwm}, WNM~\cite{wnm2026}) compile 3D scene programs into proxy videos, but do not parse metric 2D floor plans into verified 3D indoor programs; in contrast, \method parses metric 2D floor plans into deterministically verified 3D programs and DUVF proxies for real interiors~\cite{baruch2021arkitscenes,lazarow2024cubify}.

\paragraph{Geometry and Camera Control in Video Generation.}
Camera- and geometry-conditioned video models guide synthesis via camera ray trajectories~\cite{he2025cameractrl,zhang2025dualcamctrl}, mesh or panorama warping~\cite{kim2025videofrom3d,su2026geniesimpanoworld}, or projected 3D boxes~\cite{zou2026mev,rigo2026pocidiff}.
Closest to our setting, LIFT~\cite{ji2026lift} conditions on Pl\"ucker rays and sparse 2D boxes, which lack metric depth, 3D orientation, and occlusion and thus drift under large viewpoint changes, whereas our DUVF proxy encodes pixel-aligned depth, semantics, and front-face orientations.

\paragraph{Multi-Object Reference Control and Revisit Memory.}
Subject-consistent video generation~\cite{jiang2025vace,wei2026dreamvideoomni,wang2025multishotmaster,song2026mvs2v,ahn2026omnishowcase} and video object insertion~\cite{jin2025insertanywhere,xia2026movi} integrate reference images with masks or trajectory embeddings, yet feeding multiple furniture references simultaneously causes cross-object interference.
Mise-en-Video~\cite{zou2026mev} routes only text captions without visual references, and PWM~\cite{huang2026pwm} maintains compressed world-space memory rather than object-level reference crops; \method instead pairs region-routed reference conditioning with an ID-indexed object-centric revisit memory.

\section{Method}
\label{sec:method}

\subsection{Overview}
\label{sec:method:task}
\label{sec:method:overview}

Given a metric-annotated floor plan, user text specifications for furnishing and style, and optional reference images for target furniture items, \method synthesizes a photorealistic indoor walkthrough video ($1024{\times}768$, $T{=}56$ frames per clip) that can be chained across consecutive clips for multi-clip exploration (\cref{fig:overview}).
Our framework organizes 3D scene geometry, per-object semantic descriptions, and visual appearance references around a single machine-verifiable \emph{3D scene program}:
(1)~a multimodal coding agent converts the floor plan and user request into a deterministically verified 3D coarse box scene, which renders into a frame-aligned DUVF proxy video~\cite{chen2026cwm} and per-object 2D regions (\cref{sec:method:program});
(2)~a LoRA-adapted~\cite{hu2021lora} reference-to-video backbone (MiniMax-H3~\cite{minimax2026h3}) jointly conditions on the initial frame, DUVF proxy, and reference images, while a bidirectional attention routing mask restricts each object's text line to its 2D projected region under a visibility-gated regional flow-matching loss~\cite{lipman2022flow} on CA-1M~\cite{lazarow2024cubify} (\cref{sec:method:reference}); and
(3)~during multi-clip inference, an object-centric revisit memory indexed by persistent scene-program identifiers caches segmented appearances of generated furniture and re-injects them through the reference interface upon viewpoint revisit (\cref{sec:method:inference}).

\subsection{Agent-Driven 3D Scene Programming and DUVF Proxy}
\label{sec:method:program}
\label{sec:method:proxy}

\paragraph{Scene Program and Geometric Verification.}
To bridge flat 2D drawings and 3D video synthesis while supporting localized editing, we represent the interior as a structured metric scene program in meters.
Specifically, the program defines the room contour, walls with door and window openings, furniture placements, and sparse camera keyframes, which are interpolated into a smooth per-frame camera trajectory.
Each furniture entry carries a persistent identifier $o$, a semantic category, an appearance description, and an oriented 3D bounding box with an explicit front-face normal.
Given the floor plan and user prompt, a coding agent writes the scene program and logs the metric spans read from the drawing.
A deterministic geometric verifier then checks structural consistency (ensuring logged dimensions match coordinate spans), furniture validity (boundary containment, wall/window clearance, and collision-free placement), and camera path feasibility (obstacle clearance and per-frame velocity bounds; details in the supplement).
The agent iteratively refines the program from diagnostic feedback for up to five rounds.
Because each furniture item is an independent entry with a persistent identifier, editing a single item modifies only the proxy pixels and region masks covered by that item before or after the edit.

\paragraph{DUVF Proxy and Object Regions.}
Along the camera trajectory, we render the verified 3D box scene at the output resolution into a frame-aligned DUVF proxy video.
In each frame, the luminance channel encodes normalized log depth (D), while the two chroma channels (U, V) color-code four surface types: empty space, room structure, generic furniture faces, and furniture front faces (F).
Intuitively, the front face (F) marks the canonical functional front of asymmetric items---such as the door side of a refrigerator, the opening side of a cabinet, or the seating side of a sofa---whereas symmetric or orientation-ambiguous objects (\eg, plain square boxes or round tables) leave all sides unmarked as generic faces.
From the same 3D rendering, the visible pixels belonging to object $o$ in each frame form its occlusion-aware 2D projected \emph{region}; for each spatiotemporal video token $i$ (covering a $32{\times}32$-pixel spatial cell), we compute its coverage $a_{o,i}\in[0,1]$ as the fraction of pixels falling inside object $o$'s region.

\subsection{Region-Routed Reference Conditioning and Training}
\label{sec:method:reference}
\label{sec:method:training}

\paragraph{Dual-Pathway Reference Conditioning.}
MiniMax-H3~\cite{minimax2026h3} encodes visual conditions and text prompts through two complementary pathways prior to joint self-attention:
(1)~a causal multimodal encoder followed by a token refiner jointly encodes all visual inputs and the text prompt into context-aware prompt tokens; and
(2)~a 3D VAE encodes visual inputs into clean latent tokens that remain unnoised and globally readable by all target video tokens.
We feed the initial frame, the DUVF proxy video, and segmented foreground reference images for target objects through this native interface, paired with a structured prompt comprising a shared header and one text line per scene box.
Each object's text line specifies its category (or description), its initial front-face direction relative to the camera, and, when a reference image is provided, the index of its assigned reference image (prompt formatting details in the supplement).

\paragraph{Transformer Text-Line Regional Routing.}
While reference image tokens remain globally accessible along the VAE pathway to preserve pretrained visual transfer (\cref{sec:exp:interface}), feeding multiple object descriptions and reference bindings globally causes attributes to bleed across objects.
We therefore apply a bidirectional attention routing mask in every self-attention layer to bind each object $o$'s text line to its 2D projected region.
Specifically, between object $o$'s text line and the visual stream (both DUVF proxy and noisy target video tokens), self-attention is permitted only for spatiotemporal tokens with coverage $a_{o,i}>0.02$.
Each object line may attend to the shared prompt header, the initial frame, and the reference image tokens, but is masked from attending to other objects' text lines, and no non-video token reads the object lines.
Thus, a target video token can read what an object is, which way it faces, and which reference image it is bound to only within the 2D region where the scene program places that object.

\paragraph{Region-Weighted Flow-Matching Training.}
We freeze the backbone and train a rank-128 LoRA adapter on all transformer attention projections using real indoor captures from CA-1M~\cite{lazarow2024cubify}, whose annotated 3D boxes and camera poses are compiled into frame-aligned DUVF proxies and object lines via \cref{sec:method:proxy}.
To supervise appearance synthesis for objects entering the view after the initial frame, we pair each object invisible in the first frame with a SAM~2.1-segmented~\cite{ravi2024sam2} reference crop taken from a different viewpoint outside the clip's time span in the same capture, enabling the model to learn target appearance synthesis from cross-view images of the same object (\cref{sec:exp:setup}).
Let $\mathcal{S}$ denote the target video tokens after clamping the first latent frame to the clean initial frame, and let $e_i$ be the channel-averaged squared velocity prediction error at token $i$ under standard flow matching, giving the global loss $\mathcal{L}_{\mathrm{g}}=|\mathcal{S}|^{-1}\sum_{i\in\mathcal{S}}e_i$.
Since referenced objects often occupy only a small portion of the video, optimizing $\mathcal{L}_{\mathrm{g}}$ alone under-weights their appearance fidelity, motivating an explicit regional loss term.
However, in real captures, a projected 3D box can still be temporarily occluded by unannotated foreground clutter; supervising those frames would wrongly penalize the occluder.
To restrict regional supervision to unoccluded views, we identify latent frames where referenced object $o$ is genuinely visible via DINOv2~\cite{oquab2023dinov2} feature similarity to its reference crop (see supplement), defining a visibility-gated weight $\tilde a_{o,i}$ that retains $a_{o,i}$ in visible frames and zeros out occluded frames ($\tilde a_{o,i}=0$).
Collecting all referenced objects that accumulate sufficient visible coverage across the clip into the active set $\mathcal{R}=\{o \mid \sum_{i\in\mathcal{S}}\tilde a_{o,i}\ge 1\}$ (excluding objects that remain mostly occluded), we optimize
\begin{equation}
\mathcal{L} = (1-w)\,\mathcal{L}_{\mathrm{g}} \;+\; \frac{w}{|\mathcal{R}|}\sum_{o\in\mathcal{R}} \frac{\sum_{i\in\mathcal{S}} \tilde a_{o,i}\,e_i}{\sum_{i\in\mathcal{S}} \tilde a_{o,i}} ,
\label{eq:loss}
\end{equation}
where we set $\mathcal{L}=\mathcal{L}_{\mathrm{g}}$ directly on clips without active references ($\mathcal{R}=\emptyset$) to supervise full-scene layout and camera motion, whereas on clips with active references ($\mathcal{R}\neq\emptyset$) we sample $w\in\{\tfrac12, 1\}$ with equal probability to prevent global background gradients from overwhelming fine-grained reference appearance learning while preserving overall scene coherence.

\subsection{Object-Centric Revisit Memory and Multi-Clip Inference}
\label{sec:method:inference}

At inference time, an external image generation model synthesizes the initial RGB frame from a shaded perspective view of the verified 3D box scene at the starting camera pose, verified by a VLM alignment check (details in the supplement); user-provided reference images for objects already visible in the initial frame are omitted during video synthesis, as their appearances are already established in the initial frame and propagated directly by the backbone.
To generate extended walkthroughs across $K$ consecutive clips ($K(T{-}1)+1$ poses sharing boundary poses), we render all proxies, regions, and object lines from the same 3D scene program and use the last generated frame of clip $k$ as the initial frame of clip $k{+}1$.

While frame chaining preserves local continuity across clip boundaries, the starting frame of clip $k{+}1$ carries no visual record of furniture that left the field of view in earlier clips.
To maintain cross-clip revisit consistency without additional training, we introduce an object-centric revisit memory indexed by persistent scene-program identifiers.
Specifically, clearly visible objects are segmented from the initial frame at the start of exploration; after each generated clip, any uncached furniture item reaching a minimum visibility threshold is segmented from the generated frame where its non-border-touching region is largest using SAM~2.1 and stored under its object ID $o$.
Whenever a subsequent clip brings cached objects back into view (while they are absent or nearly absent from that clip's starting frame), up to two cached crops are retrieved by ID and supplied as their reference images through the trained interface when the objects return to view.

\section{Experiments}
\label{sec:exp}

\begin{table*}[t]
\centering
\small
\caption{\textbf{Quantitative comparison on CA-1M held-out captures} (210 common windows across 14 scene groups; layout evaluated on the 184 windows with visible target boxes). All methods share the initial frame, source camera trajectory, and target categories under the matched $640{\times}352$, 5.0\,s protocol. \emph{Real video}: score assigned by the same layout checker to source footage (not ranked; DA3 pose estimator error on real footage is $0.61^\circ$ / $0.006$\,m). $^\dagger$Dense teacher of LIFT given per-frame ground-truth 2D boxes. $^\ast$Identical to \method on windows without eligible reference objects. \textbf{Best} and \underline{second-best} results are highlighted.}
\setlength{\tabcolsep}{4.8pt}
\begin{tabular}{@{}llcccccc@{}}
\toprule
 & & \textbf{Quality} & \multicolumn{2}{c}{\textbf{Camera Error}} & \multicolumn{3}{c}{\textbf{Layout Adherence}} \\
\cmidrule(lr){3-3}\cmidrule(lr){4-5}\cmidrule(lr){6-8}
Method & Conditioning input & FVD$\downarrow$ & RotErr ($^\circ$)$\downarrow$ & TransErr (m)$\downarrow$ & mIoU$\uparrow$ & SR$_E\uparrow$ & CLIP$_{\text{local}}\uparrow$ \\
\midrule
\textcolor{gray}{Real video (checker ref.)} & \textcolor{gray}{--} & \textcolor{gray}{--} & \textcolor{gray}{--} & \textcolor{gray}{--} & \textcolor{gray}{0.444} & \textcolor{gray}{0.734} & \textcolor{gray}{0.2351} \\
\midrule
LIFT~\cite{ji2026lift} & poses, final 2D boxes & 214.8 & 8.67 & 0.0975 & 0.199 & 0.466 & 0.2140 \\
LIFT$^\dagger$~\cite{ji2026lift} & poses, per-frame 2D boxes & 245.4 & 8.22 & 0.0825 & 0.288 & 0.512 & 0.2135 \\
Native H3~\cite{minimax2026h3} & DUVF only & 425.1 & 47.11 & 0.1349 & 0.070 & 0.326 & 0.1896 \\
\method w/o LoRA & DUVF, regions, refs & 252.4 & 21.36 & 0.1303 & 0.166 & 0.448 & 0.2067 \\
\method routing off & DUVF, regions, refs & 377.4 & 16.39 & 0.0759 & 0.186 & 0.479 & 0.2012 \\
\method w/o facing & DUVF (w/o F), regions, refs & \textbf{198.5} & 6.27 & 0.0590 & 0.355 & \textbf{0.711} & \underline{0.2240} \\
\method w/o reference$^\ast$ & DUVF, regions & 207.8 & \textbf{5.00} & \textbf{0.0520} & \underline{0.395} & 0.680 & 0.2233 \\
\textbf{\method} & DUVF, regions, refs & \underline{198.8} & \textbf{5.00} & \underline{0.0522} & \textbf{0.400} & \underline{0.705} & \textbf{0.2242} \\
\bottomrule
\end{tabular}
\label{tab:layout}
\end{table*}

\subsection{Experimental Setup}
\label{sec:exp:setup}

\paragraph{Implementation Details.}
We adapt the guidance-distilled MiniMax-H3~\cite{minimax2026h3} reference-to-video backbone using a rank-128 LoRA across all 50 transformer blocks, trained for 1{,}000 updates on 16 H200 GPUs on real indoor captures from CA-1M~\cite{lazarow2024cubify}.
At inference time, we generate 56-frame clips at $1024{\times}768$ resolution (additional sampling details are provided in the supplement).

\paragraph{Datasets and Metrics.}
On CA-1M~\cite{lazarow2024cubify}, we evaluate on three held-out sets: 210 common windows across 14 scene groups for main camera and layout evaluation (\cref{tab:layout}), an additional 97 windows across 29 unseen scene groups without references to test generalization, and 94 windows containing 47 referenced objects that are invisible in the initial frame and emerge later (\cref{tab:reference}).
For floor-plan walkthrough synthesis, we evaluate 36 indoor designs (residences, offices, clinics, schools, hotels, and shops) across three route tiers of increasing path length and rotation (\emph{slow1}, \emph{mid2}, \emph{hard3}) and a \emph{motion-cam} suite of 196 trajectories spanning seven canonical camera motions (\emph{pan}, \emph{tilt-pan}, \emph{dolly-pan}, \emph{dolly}, \emph{truck}, \emph{orbit}, and \emph{crane}; \cref{tab:floorplan}).
Using poses estimated by Depth Anything~3~\cite{lin2025da3} on the first 51 frames ($t{=}0\dots 5.0$\,s; 10\,fps on CA-1M, 24\,fps on floor plans; center-cropped to $640{\times}352$), we report mean geodesic rotation error (RotErr) and Sim(3)-aligned camera-center translation error in meters (TransErr).
Following LIFT~\cite{ji2026lift}, we evaluate 3D layout adherence via frame-50 projected 2D box mIoU, entity success rate SR$_E$, and CLIP$_{\text{local}}$ from OverLayBench~\cite{li2026overlaybench}, and visual quality via FVD~\cite{unterthiner2018fvd,skorokhodov2022styleganv}.
For reference control, we report target-region DINOv2~\cite{oquab2023dinov2} cosine to the reference crop (Ref-Sim), target-object presence rate (Placed), and own-minus-other reference similarity (Margin); for revisits, we report DINOv2 and CLIP~\cite{radford2021clip} similarities on re-observed object regions (full formulas and scene-cluster CIs in the supplement).

\paragraph{Compared Methods.}
For camera and layout control, we compare against LIFT~\cite{ji2026lift}---whose official distilled model takes per-frame camera poses and target final-frame 2D boxes---as well as its dense teacher LIFT$^\dagger$ on real captures, which additionally receives ground-truth 2D boxes in \emph{every} frame under identical initial frames, camera trajectories, and target categories (additional prompt fairness audits are provided in the supplement).
We also compare against the unadapted backbone (\emph{Native H3}) and ablated variants of our framework (\emph{w/o LoRA}, \emph{Routing off}, \emph{w/o facing}, and \emph{w/o reference}).

\subsection{Camera and 3D Layout-Controlled Generation}
\label{sec:exp:layout}

As shown in \cref{tab:layout,tab:floorplan}, \method achieves strong camera alignment and 3D layout adherence across real captures and floor plans.
On held-out CA-1M captures (\cref{tab:layout}), our method cuts camera rotation and translation errors by 42\%--46\% and doubles layout mIoU ($0.400$ vs.\ $0.199$) over LIFT while maintaining comparable FVD, closely approaching the real-footage checker reference and surpassing the dense teacher LIFT$^\dagger$ across both camera and layout metrics.
This margin holds on the 97 unseen-scene windows ($0.391$ mIoU vs.\ $0.175$ for LIFT and $0.290$ for LIFT$^\dagger$; see supplement).

On the 36 floor-plan designs (\cref{tab:floorplan}, evaluated against ground-truth design specifications; blind floor-plan parsing achieves a $36/36$ pass rate, $0.989$ wall F1, $4.6$\,cm furniture error, and $98.6\%$ repair across $144$ injected faults in the supplement), \method achieves the lowest translation error, comparable rotation accuracy to LIFT, and raises layout mIoU by 34\%--48\% ($0.489$ vs.\ $0.330$ on \emph{Mid2}) across all suites.
Analyzing \emph{motion-cam} by trajectory type shows how our 3D proxy addresses the limits of 2D box conditioning: on forward or vertical translations (\emph{dolly}, \emph{crane}) where most furniture is visible in frame 0, LIFT retains reasonable layout accuracy; however, on rotational paths (\emph{pan}, \emph{tilt-pan}, \emph{dolly-pan}) that sweep unseen walls and furniture into view, sparse 2D boxes lack metric depth, 3D orientation, and occlusion structure, causing severe layout drift.
Encoding pixel-aligned depth, semantics, and front-face orientations from a unified 3D program reconstructs newly revealed regions coherently under large viewpoint changes (per-motion breakdowns in the supplement).

\begin{figure}[t]
\centering
\setlength{\tabcolsep}{0.8pt}
\renewcommand{\arraystretch}{0.6}
\begin{tabular}{@{}m{0.95cm}>{\centering\arraybackslash}m{2.1cm}>{\centering\arraybackslash}m{2.55cm}>{\centering\arraybackslash}m{2.55cm}@{}}
 & \multicolumn{1}{@{}l}{\hspace{0.9cm}\scriptsize Reference} & {\scriptsize $t_1$ (first frame)} & {\scriptsize $t_2$} \\
{\scriptsize Own ref.} & \includegraphics[width=2.1cm]{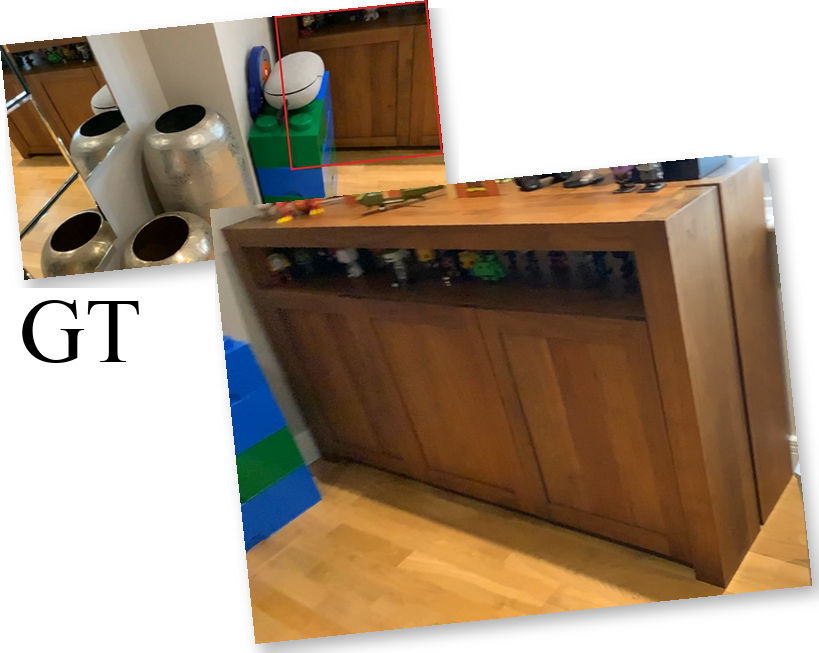} & \includegraphics[width=2.55cm]{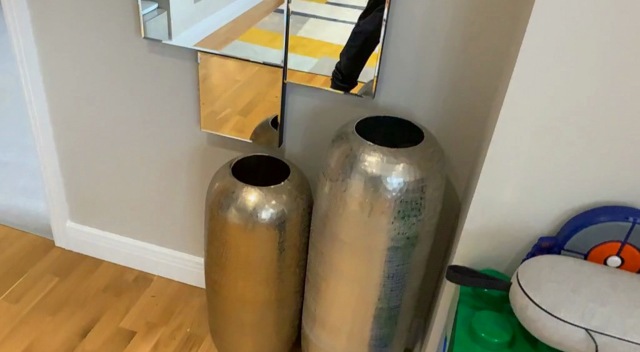} & \includegraphics[width=2.55cm]{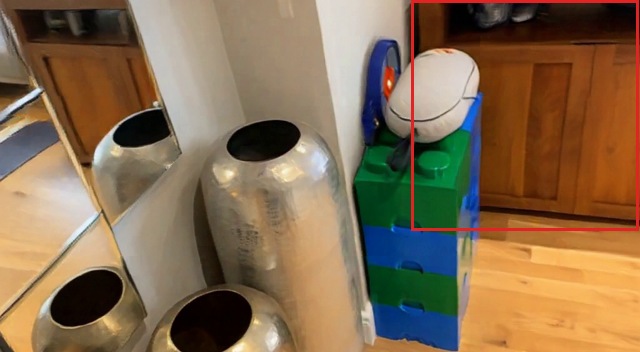} \\
{\scriptsize Other ref.} & \includegraphics[width=1.15cm]{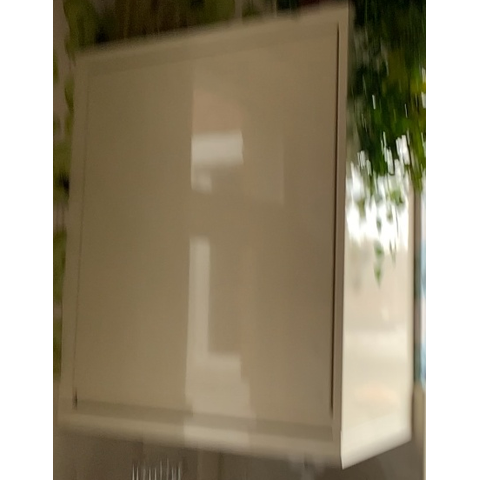} & \includegraphics[width=2.55cm]{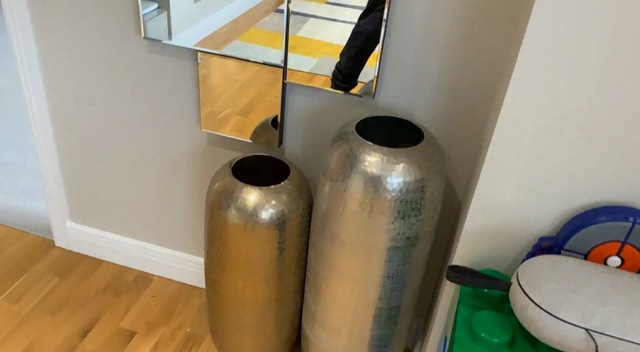} & \includegraphics[width=2.55cm]{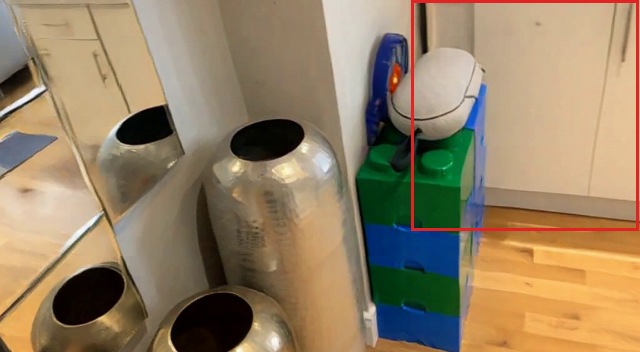} \\
{\scriptsize No ref.} & {\scriptsize --} & \includegraphics[width=2.55cm]{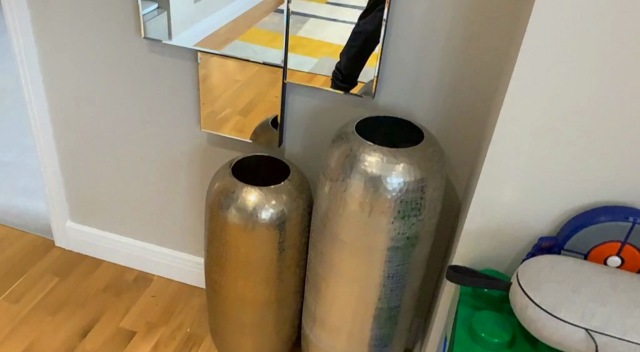} & \includegraphics[width=2.55cm]{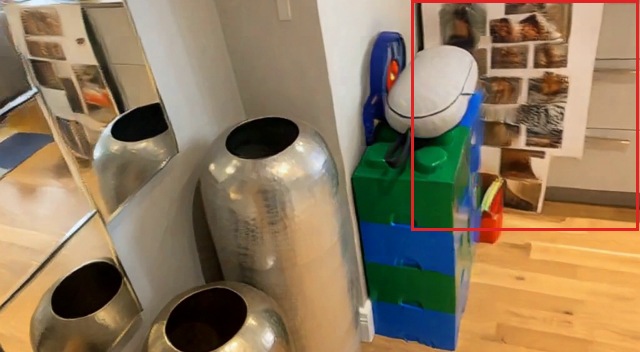} \\
\end{tabular}
\caption{\textbf{One clip under three reference conditions} for a cabinet that is outside the first frame ($t_1$) and enters later (red box at $t_2$): its own picture, a picture of another cabinet from a different capture, or none. Behind the own picture: the real capture at $t_2$ (GT). The first frame, layout, camera, text, and seed are identical; frames are shown in the $640{\times}352$ evaluation crop. The cabinet follows the picture it is given (wood or white); without a picture, the region is filled with unrelated content.}
\label{fig:qual_reference}
\end{figure}

\begin{figure*}[t]
\centering
\setlength{\tabcolsep}{1pt}
\renewcommand{\arraystretch}{0.6}
\newcommand{\ew}{2.63cm}
\begin{tabular}{@{}m{0.95cm}>{\centering\arraybackslash}m{\ew}>{\centering\arraybackslash}m{\ew}@{\hspace{5pt}}>{\centering\arraybackslash}m{\ew}>{\centering\arraybackslash}m{\ew}@{\hspace{5pt}}>{\centering\arraybackslash}m{\ew}>{\centering\arraybackslash}m{\ew}@{}}
 & \multicolumn{2}{c}{\scriptsize Move} & \multicolumn{2}{c}{\scriptsize Add} & \multicolumn{2}{c}{\scriptsize Remove} \\
 & {\scriptsize before} & {\scriptsize after} & {\scriptsize before} & {\scriptsize after} & {\scriptsize before} & {\scriptsize after} \\
{\scriptsize Layout} & \includegraphics[width=\ew]{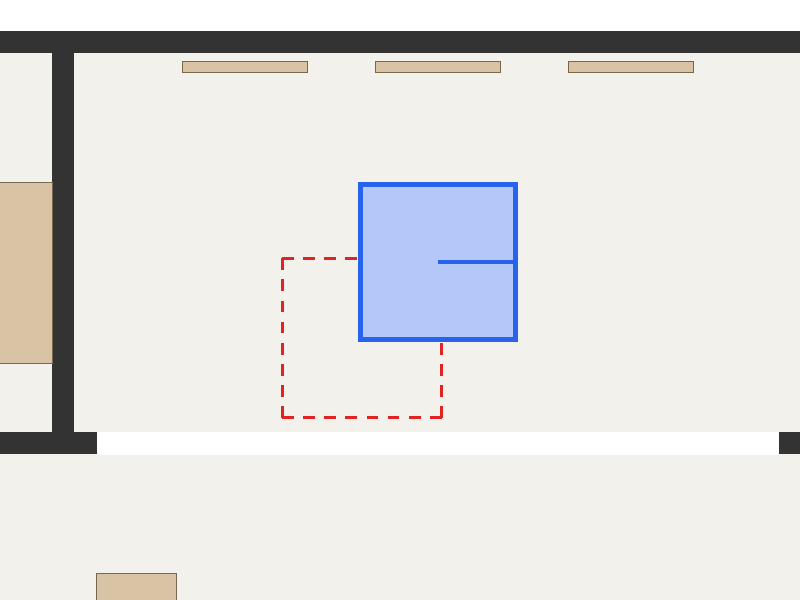} & \includegraphics[width=\ew]{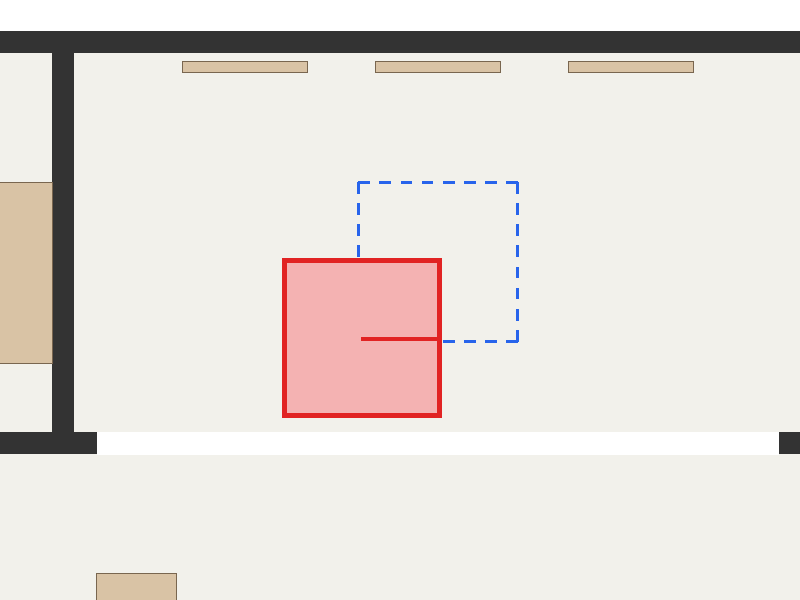} & \includegraphics[width=\ew]{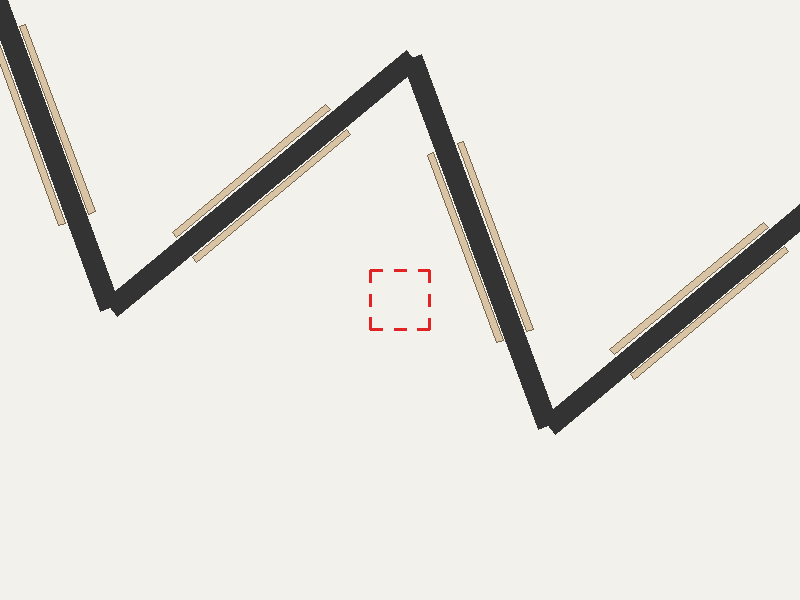} & \includegraphics[width=\ew]{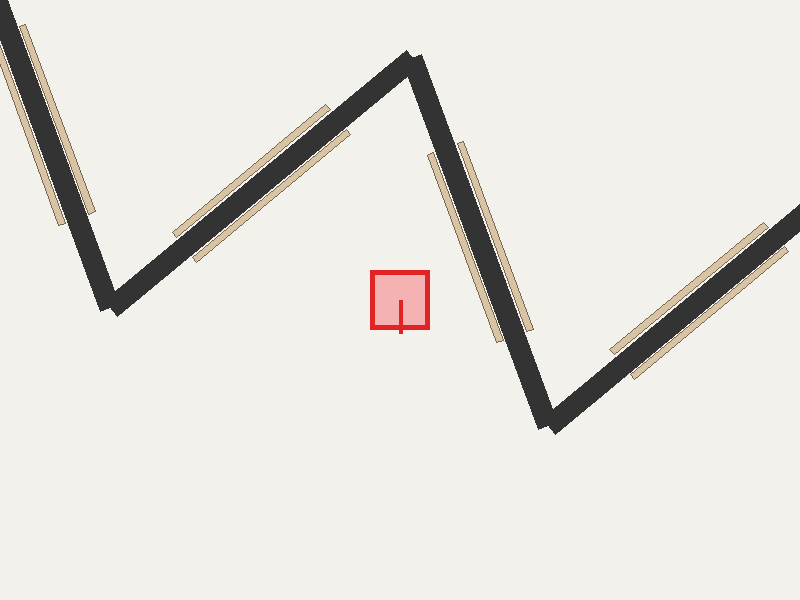} & \includegraphics[width=\ew]{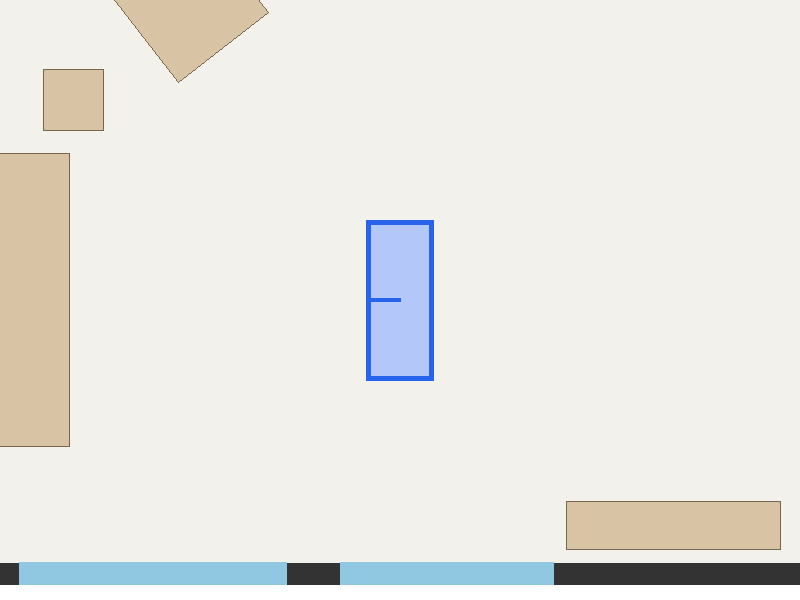} & \includegraphics[width=\ew]{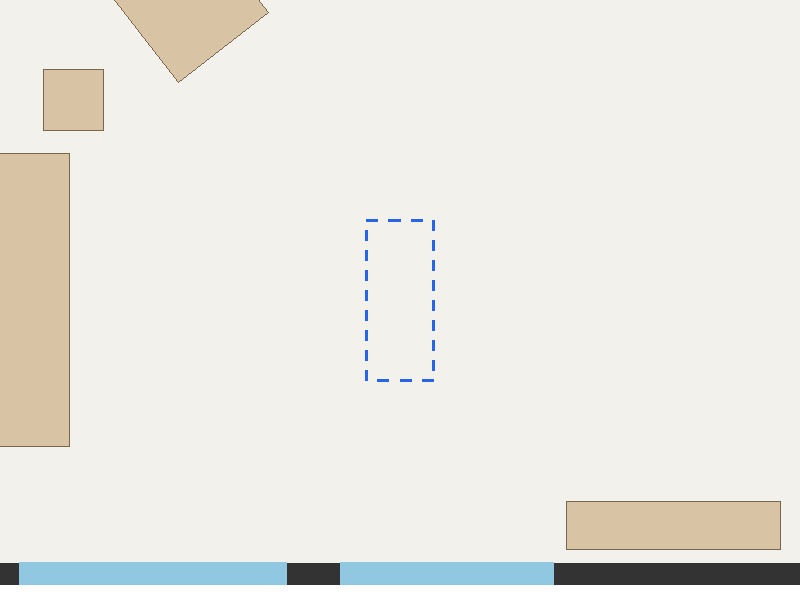} \\
{\scriptsize Proxy} & \includegraphics[width=\ew]{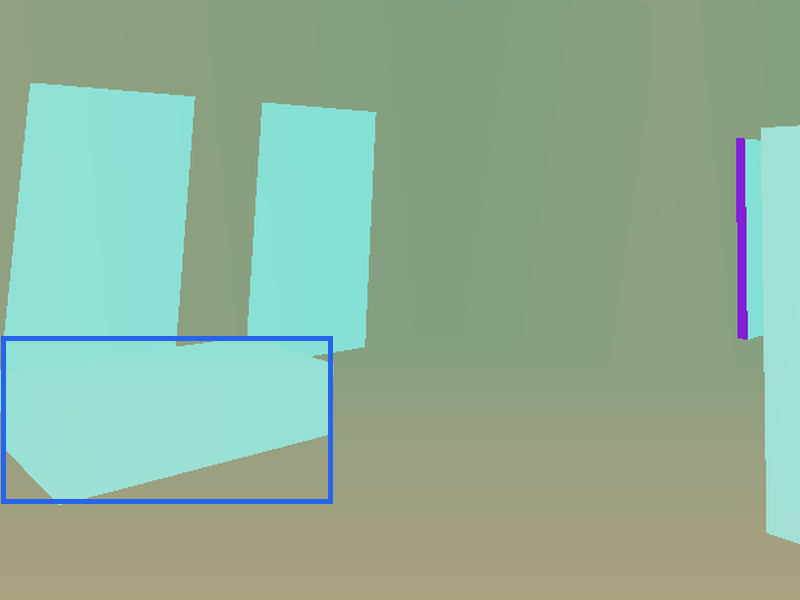} & \includegraphics[width=\ew]{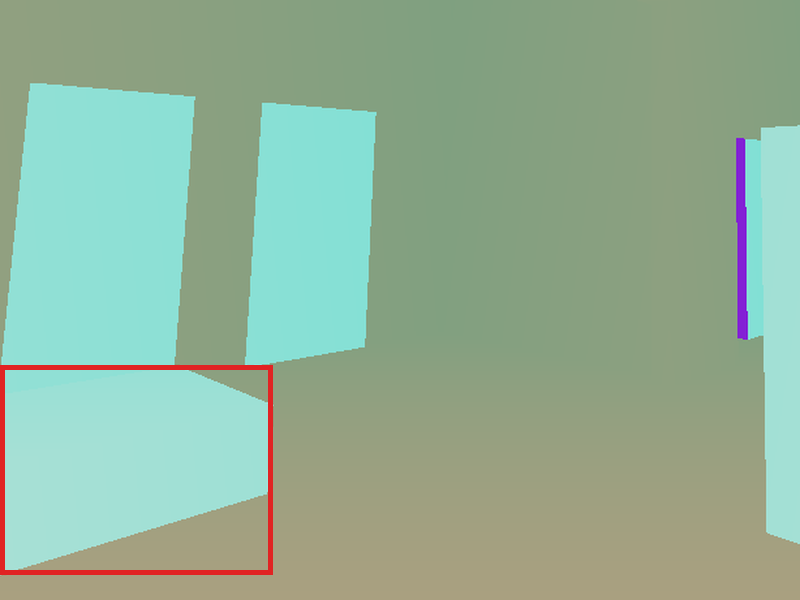} & \includegraphics[width=\ew]{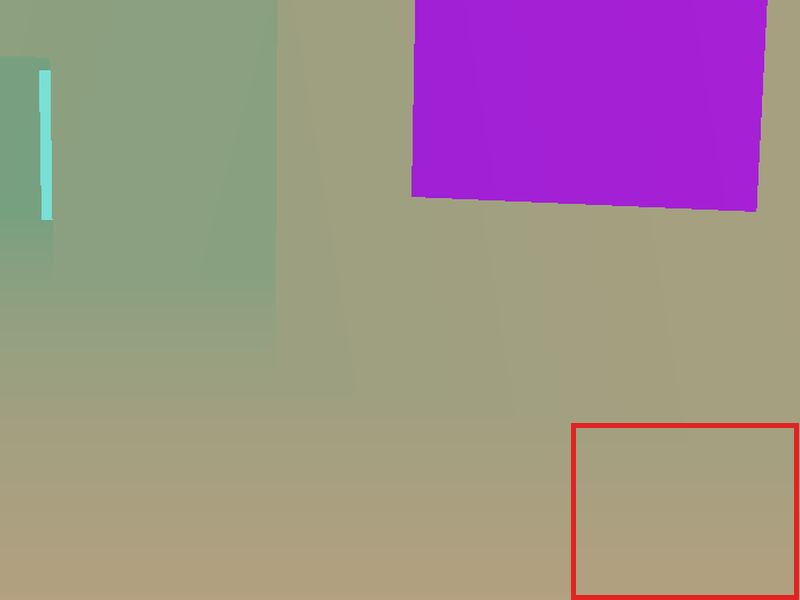} & \includegraphics[width=\ew]{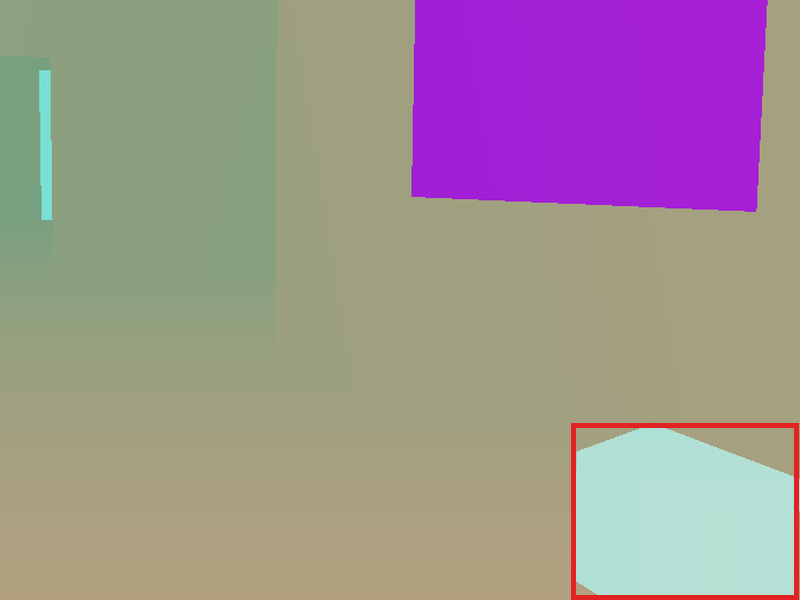} & \includegraphics[width=\ew]{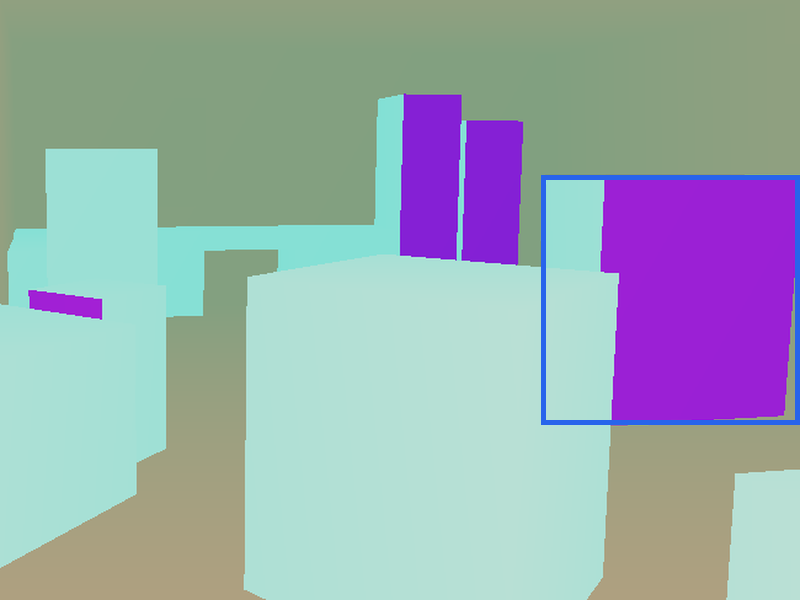} & \includegraphics[width=\ew]{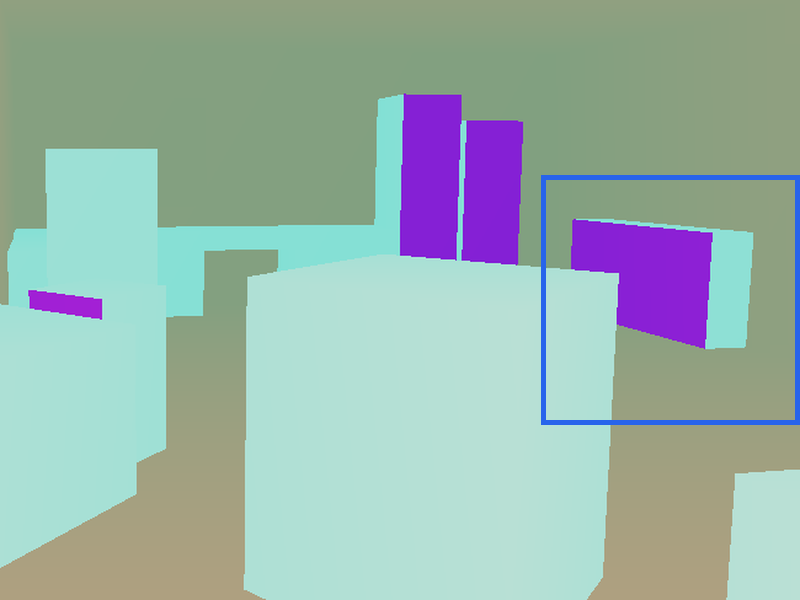} \\
{\scriptsize Video} & \includegraphics[width=\ew]{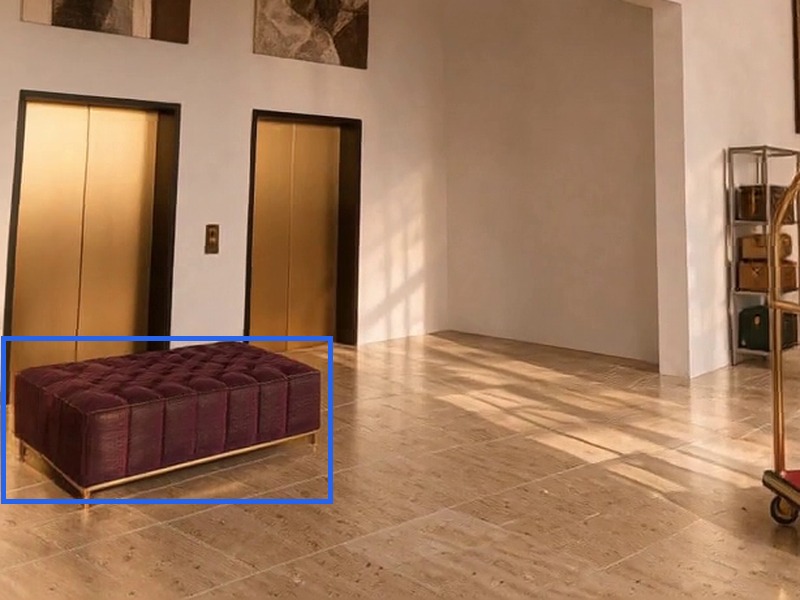} & \includegraphics[width=\ew]{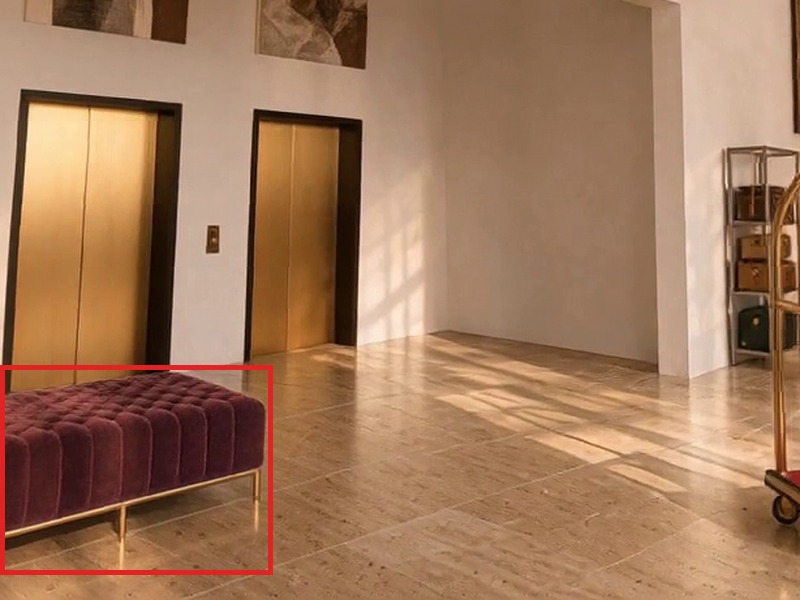} & \includegraphics[width=\ew]{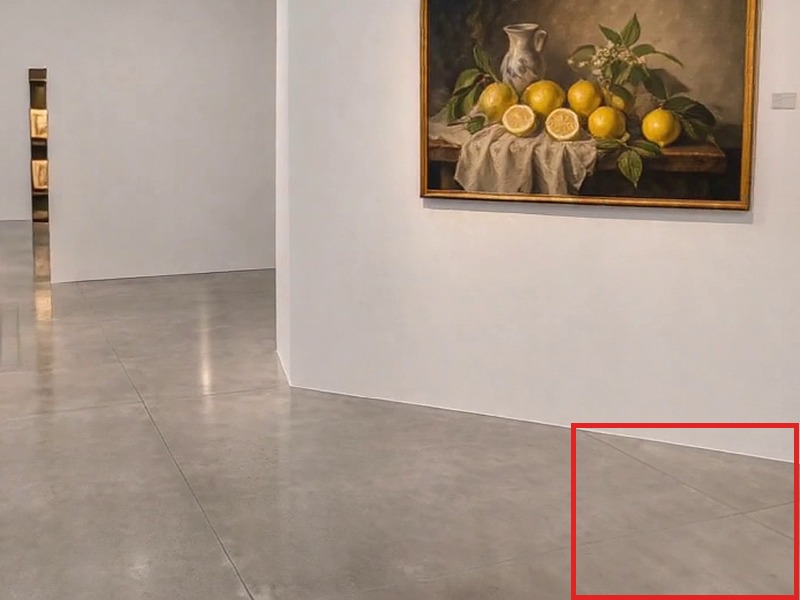} & \includegraphics[width=\ew]{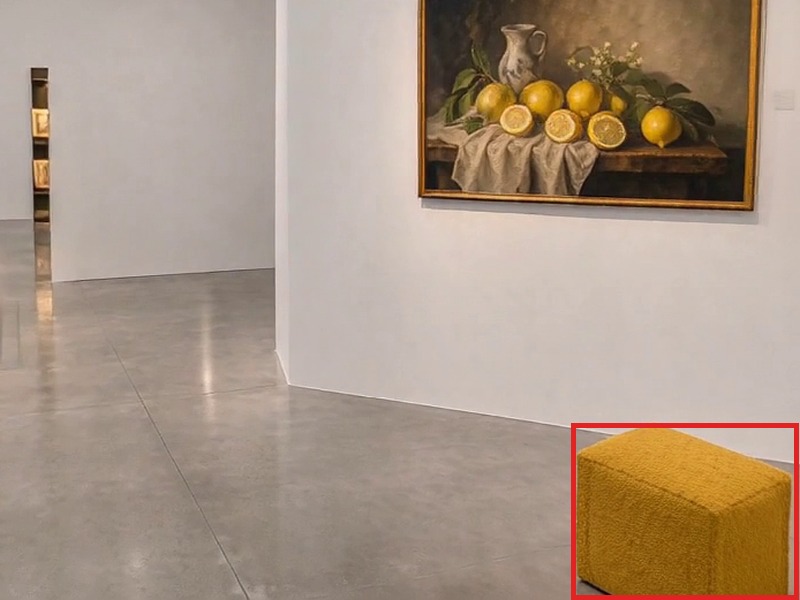} & \includegraphics[width=\ew]{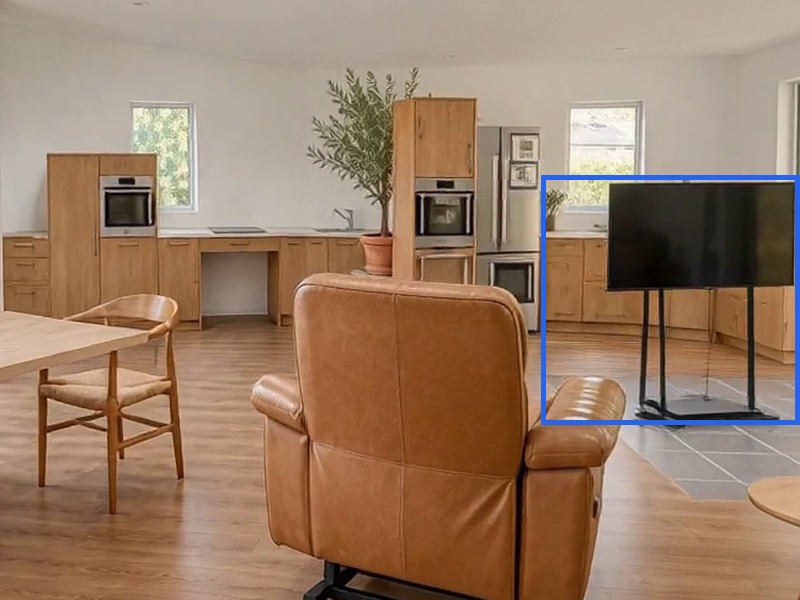} & \includegraphics[width=\ew]{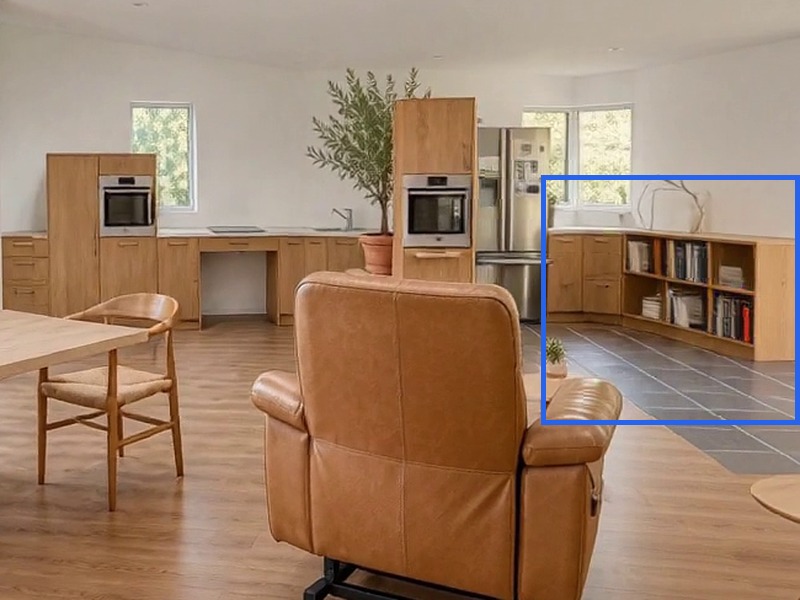} \\
\end{tabular}
\caption{\textbf{Single-object layout edits on three floor-plan designs, before and after.} Each edit changes one entry of the layout program: an ottoman is moved in a hotel lobby, a stool is added to a gallery, or a TV stand is removed from an apartment. Rows: top view of the program (edited object blue before and red after; dashed: its other state), the proxy frame, and the generated frame, both cropped around the edit (blue: old box, red: new box). The first frame, camera trajectory, and seed are unchanged.}
\label{fig:edits}
\end{figure*}

\begin{table}[ht]
\centering
\small
\caption{\textbf{Multi-object reference control} on 47 initially unseen referenced objects across 94 held-out CA-1M windows (8 scene groups; Margin on 36 objects in multi-reference windows; source-footage scorer reference: Ref-Sim $=0.513$).}
\begin{tabular*}{\columnwidth}{@{\extracolsep{\fill}}lccc@{}}
\toprule
Method & Ref-Sim$\uparrow$ & Placed$\uparrow$ & Margin$\uparrow$ \\
\midrule
Native H3~\cite{minimax2026h3} & 0.221 & 0.417 & +0.007 \\
\method w/o LoRA & 0.340 & 0.509 & +0.064 \\
\method w/o reference & 0.325 & 0.657 & +0.052 \\
\method routing off & 0.315 & 0.559 & +0.039 \\
\method w/o facing & \underline{0.413} & \underline{0.716} & \underline{+0.087} \\
\textbf{\method} & \textbf{0.431} & \textbf{0.749} & \textbf{+0.112} \\
\bottomrule
\end{tabular*}
\label{tab:reference}
\end{table}

\subsection{Multi-Object Reference and Revisit Consistency}
\label{sec:exp:reference}
\label{sec:exp:interface}
\label{sec:exp:revisit}

\paragraph{Multi-Object Appearance Customization.}
\cref{tab:reference} and \cref{fig:qual_reference} evaluate appearance control for furniture items that lie outside the initial field of view and enter later.
Providing reference images in \method substantially raises target-region appearance similarity (Ref-Sim) and object placement (Placed) over \emph{w/o reference}, whereas the unadapted backbone yields weak transfer.
Without reference images, category text alone provides a modest baseline Margin in multi-object scenes; supplying region-routed references more than doubles this own-versus-other binding specificity and far exceeds \emph{w/o LoRA}, whereas disabling regional routing collapses both appearance similarity and binding.
Furthermore, when replacing a target item's reference image with another piece of the same category, the target furniture faithfully adopts the new appearance while limiting cross-object interference on surrounding furniture (\cref{fig:qual_reference}; quantitative substitution results are provided in the supplement).
This capability transfers directly to floor-plan walkthroughs, consistently improving reference similarity across 29 out-of-view referenced objects in 19 designs.

\begin{table}[t]
\centering
\small
\caption{\textbf{Cross-clip object revisit consistency across indoor floor-plan designs} ($45^\circ$ and $60^\circ$ camera excursions on $n{=}31$ and $n{=}29$ designs where initial furniture leaves the view in clip 1 and re-enters in clip 2; DINOv2 and CLIP feature similarity on re-observed furniture regions).}
\setlength{\tabcolsep}{0pt}
\begin{tabular*}{\columnwidth}{@{\extracolsep{\fill}}llcccc@{}}
\toprule
 & & \multicolumn{2}{c}{\textbf{45$^\circ$ Turn ($n{=}31$)}} & \multicolumn{2}{c}{\textbf{60$^\circ$ Turn ($n{=}29$)}} \\
\cmidrule(lr){3-4}\cmidrule(lr){5-6}
Method & Mode & DINO$\uparrow$ & CLIP$\uparrow$ & DINO$\uparrow$ & CLIP$\uparrow$ \\
\midrule
Native H3 & w/o mem. & 0.382 & 0.756 & 0.327 & 0.707 \\
 & w/ mem. & 0.400 & 0.756 & 0.339 & 0.727 \\
\textbf{\method} & w/o mem. & \underline{0.604} & \underline{0.869} & \underline{0.548} & \underline{0.849} \\
 & \textbf{w/ mem.} & \textbf{0.630} & \textbf{0.882} & \textbf{0.588} & \textbf{0.870} \\
\bottomrule
\end{tabular*}
\label{tab:revisit}
\end{table}

\paragraph{Cross-Clip Revisit Consistency.}
\cref{tab:revisit} evaluates cross-clip object consistency across indoor floor-plan walkthroughs ($45^\circ$ and $60^\circ$ camera excursions) where the camera pans away until initial furniture leaves the field of view and later brings those objects back into view in a subsequent clip.
Across both excursion angles, our training-free object-centric revisit memory (\emph{w/ mem.}) consistently improves both DINOv2 and CLIP similarity on re-observed furniture over \emph{w/o mem.}, with larger gains under wider $60^\circ$ turns where objects remain out of view longer, whereas \emph{Native H3} without regional routing shows minimal benefit and much lower fidelity.
Consistent improvements also hold on three-clip (166-frame) real indoor trajectories from CA-1M when previously seen furniture re-enters the view (see supplement).

\begin{table}[!htbp]
\centering
\footnotesize
\caption{\textbf{Camera and layout adherence across floor-plan suites} (no references; identical initial frames, camera paths, and ground-truth target boxes). Per-motion and \emph{slow1} results are in the supplement.}
\setlength{\tabcolsep}{0pt}
\begin{tabular*}{\columnwidth}{@{\extracolsep{\fill}}llccccc@{}}
\toprule
 & & \multicolumn{2}{c}{\textbf{Camera}} & \multicolumn{3}{c}{\textbf{Layout}} \\
\cmidrule(lr){3-4}\cmidrule(lr){5-7}
Suite & Method & Rot($^\circ$)$\downarrow$ & Trans(m)$\downarrow$ & mIoU$\uparrow$ & SR$_E\uparrow$ & CLIP$_{\text{local}}\uparrow$ \\
\midrule
\textbf{Mid2} & Native H3~\cite{minimax2026h3} & 24.75 & 0.1174 & 0.153 & 0.598 & 0.212 \\
($\le 2.0$\,m, & LIFT~\cite{ji2026lift} & \underline{2.96} & \underline{0.0492} & \underline{0.330} & \underline{0.677} & \underline{0.230} \\
$90^\circ$, $n{=}36$) & \textbf{\method} & \textbf{2.44} & \textbf{0.0443} & \textbf{0.489} & \textbf{0.850} & \textbf{0.243} \\
\midrule
\textbf{Hard3} & Native H3~\cite{minimax2026h3} & 32.91 & 0.1969 & 0.117 & 0.402 & 0.196 \\
($\le 2.5$\,m, & LIFT~\cite{ji2026lift} & \textbf{3.78} & \underline{0.0764} & \underline{0.331} & \underline{0.664} & \underline{0.224} \\
$120^\circ$, $n{=}36$) & \textbf{\method} & \underline{3.82} & \textbf{0.0643} & \textbf{0.448} & \textbf{0.820} & \textbf{0.241} \\
\midrule
\textbf{Motion} & Native H3~\cite{minimax2026h3} & 23.10 & 0.0482 & 0.219 & 0.621 & 0.212 \\
(7 types, & LIFT~\cite{ji2026lift} & \textbf{1.76} & \underline{0.0168} & \underline{0.369} & \underline{0.671} & \underline{0.232} \\
$n{=}196$) & \textbf{\method} & \underline{1.83} & \textbf{0.0140} & \textbf{0.495} & \textbf{0.845} & \textbf{0.239} \\
\bottomrule
\end{tabular*}
\label{tab:floorplan}
\end{table}

\subsection{Ablation Studies and Scene Editing}
\label{sec:exp:floorplan}

\paragraph{Component Analysis.}
Across \cref{tab:layout,tab:reference,tab:revisit}, we ablate each core design choice.
Feeding the DUVF proxy and regional masks without LoRA adaptation (\emph{w/o LoRA}) fails to align the backbone with the 3D proxy, resulting in large camera errors and weaker reference binding.
Disabling text-line regional routing (\emph{Routing off}) severely degrades layout placement and reference transfer, as object descriptions and reference bindings interfere globally across tokens; training from scratch without routing under an identical setup likewise underperforms in layout adherence and reference binding (see supplement).
Removing the front-face encoding (F) and orientation text (\emph{w/o facing}) degrades camera translation accuracy and multi-reference appearance binding, confirming that explicit orientation cues help disambiguate 3D furniture boxes.
Conversely, omitting reference images (\emph{w/o reference}) preserves overall camera tracking and scene layout accuracy when appearance references are not supplied.
Moreover, simplifying detailed object descriptions to bare category labels on floor plans yields similar layout accuracy (see supplement), showing that spatial placement is guided primarily by the 3D proxy and regional masks.

\paragraph{Programmable Scene Editing.}
Because the 3D scene program assigns each furniture piece an independent entry, modifying a single item alters only its projected pixels in the DUVF proxy (\cref{fig:edits}).
Across object movement, addition, and removal tasks, localized edits to the scene program translate into corresponding updates in the generated walkthroughs while preserving surrounding unedited regions (additional system and editing evaluations are provided in the supplement).

\section{Conclusion}
\label{sec:conclusion}

\method synthesizes furnished indoor walkthrough videos from 2D floor plans by organizing geometric and object-level conditions around an executable 3D scene program.
Coupling agent-driven 3D scene programming and DUVF proxies with a LoRA-adapted video backbone featuring region-routed reference conditioning and an object-centric revisit memory, \method achieves lower camera translation error and substantially higher layout adherence than LIFT and the unadapted backbone across real indoor captures and 36 floor-plan designs, while improving multi-object reference transfer, cross-clip revisit consistency, and localized scene editing.
As \method currently assumes static, single-storey interiors with oriented boxes, extending scene programs to dynamic motion and time-varying lighting is a promising future direction.

\clearpage
{
  \small
  \bibliographystyle{ieeenat_fullname}
  \bibliography{references}
}

\clearpage
\appendix
\setcounter{section}{0}
\setcounter{table}{0}
\setcounter{figure}{0}
\setcounter{equation}{0}
\renewcommand{\thesection}{S\arabic{section}}
\renewcommand{\thetable}{S\arabic{table}}
\renewcommand{\thefigure}{S\arabic{figure}}
\renewcommand{\theequation}{S\arabic{equation}}
\renewcommand{\theHsection}{S\arabic{section}}
\renewcommand{\theHtable}{S\arabic{table}}
\renewcommand{\theHfigure}{S\arabic{figure}}
\renewcommand{\theHequation}{S\arabic{equation}}
\renewcommand{\topfraction}{0.95}
\renewcommand{\bottomfraction}{0.95}
\renewcommand{\dbltopfraction}{0.95}
\renewcommand{\textfraction}{0.04}
\renewcommand{\floatpagefraction}{0.8}
\renewcommand{\dblfloatpagefraction}{0.8}
\setcounter{topnumber}{4}
\setcounter{bottomnumber}{4}
\setcounter{totalnumber}{6}

\begin{tcolorbox}[
  colback=wagiblue!4,
  colframe=wagiblue!40,
  boxrule=0.6pt,
  arc=10pt,
  left=22pt,
  right=22pt,
  top=8pt,
  bottom=8pt,
  before skip=0pt,
  after skip=12pt
]
  \centering
  {\Large\bfseries \papertitle\par}
  \vspace{4pt}
  {\large\bfseries\color{wagiblue} Supplementary Material\par}
\end{tcolorbox}

\section{Evaluation Metrics and Protocols}
\label{sec:supp:protocols}

We evaluate indoor walkthrough synthesis across four complementary dimensions: camera trajectory fidelity ($\text{RotErr}$, $\text{TransErr}$), frame-50 3D layout adherence ($\text{mIoU}$, $\text{SR}_E$, $\text{CLIP}_{\text{local}}$) and video quality ($\text{FVD}$), multi-object reference customization ($\text{Ref-Sim}$, $\text{Placed}$, $\text{Margin}$, $\text{Follow}$), and cross-clip revisit consistency ($\text{DINO}$, $\text{CLIP}$), corresponding to Section~4.1 of the \emph{main} paper.

\subsection{Camera Trajectory Evaluation}
\label{sec:supp:metrics:cam}

Following LIFT~\cite{ji2026lift}, camera alignment is evaluated over a unified $T_{\text{eval}}{=}51$-frame window (frames $0\dots 50$ of each generated sequence, spanning $5.0\,\text{s}$ on $10\,\text{fps}$ CA-1M~\cite{lazarow2024cubify} captures and the first $51$ poses of each 56-frame floor-plan walkthrough exported at $24\,\text{fps}$, i.e., $2.08\,\text{s}$ playback).
Each $1024{\times}768$ ($4{:}3$) frame is aspect-ratio-preservingly resized to cover and center-cropped to LIFT's native $640{\times}352$ evaluation resolution (scaling focal lengths $(f_x, f_y)$ and shifting principal points $(c_x, c_y)$ accordingly, with target 2D evaluation boxes mapped through the same crop), and camera-to-world poses $\{(\hat{\mathbf{R}}_t, \hat{\mathbf{c}}_t)\}_{t=0}^{T_{\text{eval}}-1}$ are estimated using Depth Anything~3 (\texttt{DA3-GIANT}~\cite{lin2025da3}).
Following CameraCtrl~\cite{he2025cameractrl}, both estimated and target trajectories $\{(\mathbf{R}_t, \mathbf{c}_t)\}$ are expressed relative to the initial frame ($t{=}0$):
\begin{equation}
    \tilde{\mathbf{R}}_t = \mathbf{R}_0^\top \mathbf{R}_t, \qquad \tilde{\mathbf{c}}_t = \mathbf{R}_0^\top(\mathbf{c}_t - \mathbf{c}_0),
    \label{eq:supp:relpose}
\end{equation}
and analogously $(\hat{\tilde{\mathbf{R}}}_t, \hat{\tilde{\mathbf{c}}}_t)$ for the estimated trajectory.

\paragraph{Rotation Error (RotErr).}
$\text{RotErr}$ measures the mean per-frame geodesic angular discrepancy (in degrees) between estimated and target relative camera orientations:
{\small
\begin{equation}
    \text{RotErr} = \frac{180}{\pi\,T_{\text{eval}}} \sum_{t=0}^{T_{\text{eval}}-1} \arccos\!\left(\frac{\operatorname{tr}(\hat{\tilde{\mathbf{R}}}_t \tilde{\mathbf{R}}_t^\top) - 1}{2}\right).
    \label{eq:supp:roterr}
\end{equation}
}

\paragraph{Sim(3)-Aligned Translation Error (TransErr).}
To account for global scale ambiguity in monocular video pose estimation, we align the estimated camera centers $\{\hat{\tilde{\mathbf{c}}}_t\}$ to the metric target camera centers $\{\tilde{\mathbf{c}}_t\}$ (in meters) via closed-form Umeyama $\mathrm{Sim}(3)$ alignment $(s^\star, \mathbf{R}_{\text{sim}}^\star, \mathbf{t}_{\text{sim}}^\star)$:
{\small
\begin{equation}
\begin{split}
    (s^\star, \mathbf{R}_{\text{sim}}^\star, \mathbf{t}_{\text{sim}}^\star) = \arg\min_{\substack{s\ge 0,\,\mathbf{R}\in\mathrm{SO}(3)\\\mathbf{t}\in\mathbb{R}^3}} \sum_{t=0}^{T_{\text{eval}}-1} \big\| \tilde{\mathbf{c}}_t - (s\,\mathbf{R}\,\hat{\tilde{\mathbf{c}}}_t + \mathbf{t}) \big\|_2^2,
\end{split}
    \label{eq:supp:sim3}
\end{equation}
}
and compute the mean per-frame Euclidean camera-center distance in meters:
\begin{equation}
    \text{TransErr} = \frac{1}{T_{\text{eval}}} \sum_{t=0}^{T_{\text{eval}}-1} \big\| \tilde{\mathbf{c}}_t - (s^\star \mathbf{R}_{\text{sim}}^\star \hat{\tilde{\mathbf{c}}}_t + \mathbf{t}_{\text{sim}}^\star) \big\|_2.
    \label{eq:supp:transerr}
\end{equation}
Under pure-rotation trajectories where $\tilde{\mathbf{c}}_t \equiv \mathbf{0}$, scale-normalized $\mathrm{Sim}(3)$ alignment yields $s^\star{=}0$ (marked `--' on pure-rotation rows and $0$ in full-suite averages matching Table~4 of the main paper, alongside a separate average over translating trajectories in \cref{tab:supp:motion}). On real CA-1M source footage, \texttt{DA3-GIANT} achieves an estimator floor of $0.49^\circ\text{--}0.61^\circ$ and $0.006\,\text{m}$.

\subsection{3D Layout and Visual Quality Evaluation}
\label{sec:supp:metrics:layout}

\paragraph{Layout Adherence (mIoU, SR$_E$, CLIP$_{\text{local}}$).}
Following LIFT~\cite{ji2026lift}, adherence to the target 3D scene layout is evaluated at frame 50 ($640{\times}352$ cover crop) via projected 2D bounding-box detection and entity verification using the released OverLayBench~\cite{li2026overlaybench} evaluation prompts and scoring code with \texttt{Qwen3.6-27B} as the VLM judge (matching LIFT's evaluation setup).
Let $\mathcal{B}_{\text{gt}} = \{(c_m, b_m)\}_{m=1}^{M}$ denote the ground-truth target instances at source frame 50 mapped into the $640{\times}352$ crop (excluding boxes $<8\,\text{px}$; windows with $M{=}0$ are skipped):
\begin{itemize}[leftmargin=*,nosep,topsep=2pt]
    \item \textbf{Mean Intersection-over-Union (mIoU):} Given only the unique category list, the VLM predicts bounding boxes $\hat{\mathcal{B}}$. Within each category $c$, predicted and target boxes are matched greedily in descending order of pairwise IoU, assigning $\text{IoU}_m{=}0$ to unmatched targets:
    \begin{equation}
        \text{mIoU}_{\text{win}} = \frac{1}{M}\sum_{m=1}^{M} \text{IoU}(b_m, \hat{b}_{\pi(m)}),
    \end{equation}
    which is then averaged across all evaluated windows.
    \item \textbf{Entity Success Rate (SR$_E$):} Given each target's category $c_m$ and ground-truth box $b_m$, the VLM answers an entity-verification prompt (\emph{Yes}/\emph{No}) checking whether a complete, uncorrupted instance of $c_m$ occupies $b_m$. $\text{SR}_E$ is the pooled fraction of positive verdicts across all target instances.
    \item \textbf{Local CLIP Similarity (CLIP$_{\text{local}}$):} Cropping each target box $I[b_m]$ from frame 50, we compute ViT-B/32 CLIP~\cite{radford2021clip} cosine similarity against its category prompt $y(c_m)$ pooled over all target boxes:
    {\small
    \begin{equation}
        \text{CLIP}_{\text{local}} = \frac{1}{\sum_w M_w} \sum_{w}\sum_{m=1}^{M_w} \cos\!\big(\phi_{\text{img}}(I_w[b_m]),\,\phi_{\text{txt}}(y(c_m))\big).
    \end{equation}
    }
\end{itemize}

\paragraph{Fr\'echet Video Distance (FVD).}
Using the official StyleGAN-V~\cite{skorokhodov2022styleganv} I3D pipeline, each 51-frame clip is partitioned into three non-overlapping 16-frame sub-clips (frames $0\text{--}15$, $16\text{--}31$, $32\text{--}47$ at $640{\times}352$), and Fr\'echet distance~\cite{unterthiner2018fvd} is computed between Gaussian fits $(\mu_r, \Sigma_r)$ and $(\mu_g, \Sigma_g)$ of real and generated clip features:
\begin{equation}
    \text{FVD} = \|\mu_r - \mu_g\|_2^2 + \operatorname{Tr}\!\big(\Sigma_r + \Sigma_g - 2(\Sigma_r\Sigma_g)^{1/2}\big).
    \label{eq:supp:fvd}
\end{equation}
Because subsets with fewer than 400 sub-clips are smaller than the 400-D I3D feature dimension, FVD exhibits finite-sample bias and differences of a few tens lie within scene-bootstrap noise.

\subsection{Reference Control and Revisit Evaluation}
\label{sec:supp:metrics:ref}

\paragraph{Multi-Object Reference Metrics.}
On the 94 held-out CA-1M windows containing 47 distinct referenced objects (168 window--slot pairs) completely absent in frame 0, frames are evaluated at $448{\times}336$ ($32{\times}24$ DINOv2 ViT-L/14~\cite{oquab2023dinov2} patch grid, $N_p{=}768$). We extract $\ell_2$-normalized foreground patch tokens $\mathcal{P}(r_o)$ from reference crop $r_o$ (taking the maximum over long sides $112$ and $224$) and frame patch tokens $\mathcal{P}_t(\Omega_o)$ inside object $o$'s 1-patch-dilated projected region $\Omega_o$ on frames $t\ge 1$ where the object's ground-truth label projection is non-empty.
Region-to-crop similarity on frame $t$ is the mean-max patch cosine:
\begin{equation}
    s_t(o, r) = \frac{1}{|\mathcal{P}(r)|}\sum_{p\in\mathcal{P}(r)} \max_{q\in\mathcal{P}_t(\Omega_o)} (p^\top q),
    \label{eq:supp:refsim}
\end{equation}
averaged over visible frames ($t\ge 1$), then across window--slot occurrences of object $o$, and finally across distinct objects to give $\textbf{Ref-Sim}(o) = \bar{s}(o, r_o)$.
To measure patch-level spatial category placement independently of reference appearance, let $\Omega_o^{\text{core}}(t)$ denote un-dilated patches with $\ge 25\%$ target label coverage and $\Omega_{c(o)}^{\text{dil}}(t)$ the 1-patch-dilated union of ground-truth regions sharing $o$'s category: on each frame $t\ge 1$ with $\Omega_o^{\text{core}}(t)\neq\emptyset$, $\textbf{Placed}$ is the fraction of generated core patches $q_{t,i}\in\Omega_o^{\text{core}}(t)$ whose nearest ground-truth frame patch $\arg\max_{j\in\{1\dots N_p\}} (q_{t,i}^\top q_{t,j}^{\text{gt}})$ lies in $\Omega_{c(o)}^{\text{dil}}(t)$, averaged over frames and objects.
In windows with $|\mathcal{R}_w|\ge 2$ referenced objects ($36$ objects), the multi-reference binding $\textbf{Margin}$ measures specificity to an object's own reference over co-present references in the same video:
\begin{equation}
    \text{Margin}(o) = \bar{s}(o, r_o) - \frac{1}{|\mathcal{R}_w|-1}\sum_{o'\in\mathcal{R}_w\setminus\{o\}} \bar{s}(o, r_{o'}).
    \label{eq:supp:margin}
\end{equation}
Under donor substitution---where slot $k$'s crop $r_k$ is replaced by a category-matched donor crop $r_k^{\text{don}}$ from another scene while keeping all other inputs and the seed fixed---let $\Delta\bar{s}(k, r) = \bar{s}_{\text{don}}(k, r) - \bar{s}_{\text{orig}}(k, r)$ denote the paired shift in region similarity; target appearance adoption is measured by $\textbf{Follow} = \Delta\bar{s}(k, r_k^{\text{don}}) - \Delta\bar{s}(k, r_k)$, and cross-object interference on surrounding unedited furniture is measured by $\textbf{Non-Ref Drift}$ ($1$ minus mean same-position DINOv2 patch cosine to the unedited video across non-referenced listed furniture regions over $t\ge 1$; lower indicates better isolation).

\paragraph{Cross-Clip Revisit Similarity Metrics.}
On two-clip floor-plan revisit suites ($45^\circ$ excursions on 31 designs and $60^\circ$ excursions on 29 designs whose room geometry admits an unobstructed out-and-back yaw turn), the camera holds for 4 frames ($0\dots 3$), pans away in clip 1 until initial furniture leaves the view, and turns back in clip 2 (chained from clip 1's frame 55) to hold at the exact starting pose over frames $52\dots 55$.
Pairing pose-matched initial-hold frames $j\in\{0,1,2,3\}$ of clip 1 with return-hold frames $52+j$ of clip 2, we compute same-position DINOv2 ViT-L/14~\cite{oquab2023dinov2} patch cosine similarity (over patches with $\ge 25\%$ mask coverage) and ViT-B/32 CLIP~\cite{radford2021clip} image-embedding cosine similarity on re-observed furniture regions (objects $\ge 4{,}000\,\text{px}$ at $1024{\times}768$, masked on neutral gray for CLIP), alongside same-position DINOv2 similarity on background ($\text{Bg}$) and full-scene ($\text{Scene}$) patches.
On 3-clip (166-frame) CA-1M revisits, where objects seen in clip 1 leave the view and are retrieved from memory in clip 3, we compute DINOv2 mean-max patch cosine of each retrieved object's clip-3 region against its ground-truth clip-3 region (\emph{vs.\ GT}) and against its own generated clip-1 region (\emph{vs.\ Clip 1}).

\subsection{Dataset Splits, Statistical Tests, and Audits}
\label{sec:supp:eval_proto}
\label{sec:supp:lift_audit}

\paragraph{Scene-Disjoint CA-1M Splits.}
All CA-1M~\cite{lazarow2024cubify} evaluation splits are strictly disjoint at the scene-group and capture level from the $360$ training scene groups.
The main held-out validation split spans $14$ unseen scene groups, yielding $210$ common 56-frame evaluation windows ($110$ native 56-frame validation clips plus $100$ initial 56-frame prefixes of longer validation clips); the $94$ multi-object reference windows in Table~2 are the subset of held-out validation windows with $\ge 1$ eligible frame-0-absent reference object ($8$ of the $14$ scene groups).
In addition, \cref{tab:supp:t1n} evaluates $97$ windows across $29$ further held-out CA-1M validation scene groups with zero reference objects.

\paragraph{Cluster Bootstrap and Permutation Tests.}
All continuous 95\% confidence intervals use $10{,}000$-resample percentile \emph{cluster bootstrap} over scene groups or floor-plan designs ($1{,}000$ identical resamples with bootstrap-bias centering for FVD; Wilson 95\% binomial intervals for pass rates in \cref{tab:supp:e2}), and paired $p$-values use two-sided \emph{cluster-level sign-flip permutation tests} (exact enumeration for $\le 20$ clusters; $200{,}000$ random sign patterns otherwise).

\begin{table}[!t]
\centering
\footnotesize
\caption{\textbf{LIFT prompt audit on 8 held-out CA-1M windows} (1 per scene group; layout on the 6 windows with frame-50 targets). Replacing LIFT's released motion-aware prompt template with verbose 2--3 sentence Qwen3.6-27B descriptions of frame 0 degrades both rotation tracking and layout adherence on this subset; see \cref{tab:supp:slow1}(b) for the complementary \emph{category-only} check on \method.}
\setlength{\tabcolsep}{6pt}
\begin{tabular}{@{}llccc@{}}
\toprule
Model & Prompt Setting & RotErr ($^\circ$)$\downarrow$ & mIoU$\uparrow$ & SR$_E\uparrow$ \\
\midrule
LIFT & Default template & \textbf{8.61} & \textbf{0.280} & \textbf{0.711} \\
 & VLM rich scene desc. & 13.61 & 0.237 & 0.494 \\
\midrule
LIFT$^\dagger$ & Default template & \textbf{8.75} & \textbf{0.264} & \textbf{0.628} \\
 & VLM rich scene desc. & 11.63 & 0.190 & 0.378 \\
\bottomrule
\end{tabular}
\label{tab:supp:lift_audit}
\end{table}

\paragraph{LIFT Protocol and Identical-Target Check.}
For fair comparison, LIFT~\cite{ji2026lift} is configured for $57$ frames using the exact source cameras of frames $0\dots 55$ plus one constant-velocity extrapolated pose at frame $56$, conditioned on frame-56 target 2D boxes (\emph{LIFT}) or per-frame 2D boxes across frames $0\dots 56$ (\emph{LIFT$^\dagger$}), identical initial frame 0, and its official 50-step CFG-$6.0$ sampler, and evaluated over frames $0\dots 50$ identically to \method.
To stay within LIFT's released 5-object training regime, LIFT is conditioned and scored on up to 5 target objects per clip ($594$ frame-50 instances across the 184 CA-1M layout windows vs.\ all $674$ visible instances for H3-based rows, while on all floor-plan suites every method shares the exact same target set).
Note that restricting LIFT to $\le 5$ prominent objects slightly favors LIFT rather than \method: on the $111$ CA-1M windows ($13$ scene groups) where both methods share $100\%$ identical frame-50 target sets, \method's mIoU lead widens slightly from $+0.201$ to $+0.210$ ($0.419$ vs.\ $0.209$, $p{=}0.0005$; vs.\ $0.301$ for LIFT$^\dagger$).
Furthermore, auditing 8 held-out windows with richer frame-0 VLM descriptions (\cref{tab:supp:lift_audit}) shows worse tracking and layout adherence than LIFT's released motion-aware template ($8.61^\circ \to 13.61^\circ$, $0.280 \to 0.237$ mIoU), so LIFT's official template is retained.

\section{Implementation Details}
\label{sec:supp:method}

This section summarizes key technical specifications for our 3D scene program and geometric verifier (Section~3.2 of the \emph{main} paper), DUVF proxy encoding and regional attention routing (Sections~3.2--3.3), CA-1M training curation (Section~3.3), and multi-clip inference with revisit memory (Section~3.4).

\subsection{Scene Program Schema and Geometric Verifier}
\label{sec:supp:program}

\paragraph{Program Fields.}
Every indoor scene program is defined in metric world coordinates (meters, $+z$ up).
The floor footprint is a union of axis-aligned rectangles and simple polygons (approximating curved architectural walls via polygon segments).
Each wall is a 2D line segment with thickness and height, carrying optional door or window openings parameterized by along-wall intervals, sill heights, and head heights.
Each furniture entry specifies a persistent identifier $o$, a semantic category, an appearance description, a 3D base position $(x, y, z_0)$, oriented box extents $(l_x, l_y, l_z)$, and yaw $\psi$, with the local $+x$ face denoting the nominal front face.
Camera trajectories specify a horizontal field of view (FOV) and ordered keyframes $(t_m, \mathbf{p}_m, \psi_m, \theta_m)$ interpolated into $T{=}56$ poses per clip via smoothstep easing, alongside a dimension ledger pairing metric values read from the drawing with their coordinate endpoints.

\paragraph{Four-Stage Deterministic Verification.}
Before proxy rendering, our deterministic verifier executes four stages of checks and returns structured diagnostics to the coding agent (up to 5 revision rounds):
\begin{enumerate}[leftmargin=*,nosep,topsep=2pt]
    \item \emph{Metric ledger consistency:} Metric units must be declared; all dimensions and box extents must be positive; and each logged span $L$ must match the Euclidean distance between its declared endpoints within $\max(0.02\,\text{m},\,0.005L)$.
    \item \emph{Architectural validity:} Floor polygons must be simple with non-zero area; identifiers must be unique; wall heights cannot exceed storey height; openings must lie strictly inside their host wall without overlap, with doorways reaching the floor ($z_0{=}0$).
    \item \emph{Furniture containment and collision:} Every furniture box must fit between the floor and ceiling with its horizontal footprint contained inside the floor polygon, must not intersect solid wall segments or window panes, and must satisfy a pairwise horizontal/3D box overlap bound of $\le 5\,\text{cm}$ (accommodating functional contact such as chairs tucked beneath tables).
    \item \emph{Camera path feasibility:} Horizontal FOV must lie in $[20^\circ, 120^\circ]$ and $|\theta| < 85^\circ$, with right-handed orthonormal rotations across all $T{=}56$ poses. Every segment between consecutive poses and keyframes must stay over the floor polygon and outside all structural and furniture boxes inflated by an obstacle clearance ($0.12\,\text{m}$ default), with per-step motion bounded by $7^\circ$ and $0.10\,\text{m}$.
\end{enumerate}

\subsection{DUVF Proxy, Structured Prompt, and Routing}
\label{sec:supp:routing}

\paragraph{DUVF Encoding.}
Primary-ray casting at $1024{\times}768$ records optical-axis depth $d$ and nearest surface class.
Channel 0 (luminance $D$) encodes log depth clipped to $[0.3, 256]\,\text{m}$:
\begin{equation}
    D = \operatorname{round}\!\left(255 \cdot \frac{\ln 256 - \ln \operatorname{clip}(d, 0.3, 256)}{\ln 256 - \ln 0.3}\right),
    \label{eq:supp:duvf}
\end{equation}
with $D{=}0$ on empty rays, while channels 1--2 (chrominance $U, V$) assign four distinct color codes to empty space, room structure, generic furniture faces, and functional front faces (F) on asymmetric categories.

\begin{table}[!t]
\centering
\footnotesize
\caption{\textbf{Direct query--key attention routing mask} applied in all 50 transformer blocks. $\mathcal{T}_o$ denotes text-line tokens of object $o$; $\mathcal{V}_o = \{i \mid a_{o,i} > 0.02\}$ denotes spatiotemporal target-video and DUVF-proxy tokens covered by object $o$; $\mathcal{V}_{\neg o}$ denotes video/proxy tokens outside $\mathcal{V}_o$; and Global denotes the shared header, initial-frame tokens $I_0$, and reference VAE tokens.}
\setlength{\tabcolsep}{4.2pt}
\begin{tabular}{@{}lccccc@{}}
\toprule
 & \multicolumn{5}{c}{\textbf{Query (Reader) Token Group}} \\
\cmidrule(lr){2-6}
\textbf{Key (Read) Group} & $\mathcal{V}_o$ & $\mathcal{V}_{\neg o}$ & $\mathcal{T}_o$ & $\mathcal{T}_{o'\neq o}$ & Global \\
\midrule
Object line $\mathcal{T}_o$ & \textcolor{ForestGreen}{\cmark} & \textcolor{red}{\xmark} & \textcolor{ForestGreen}{\cmark} & \textcolor{red}{\xmark} & \textcolor{red}{\xmark} \\
Covered video/proxy $\mathcal{V}_o$ & \textcolor{ForestGreen}{\cmark} & \textcolor{ForestGreen}{\cmark} & \textcolor{ForestGreen}{\cmark} & $\mathcal{V}_o{\cap}\mathcal{V}_{o'}$ & \textcolor{ForestGreen}{\cmark} \\
Uncovered video/proxy $\mathcal{V}_{\neg o}$ & \textcolor{ForestGreen}{\cmark} & \textcolor{ForestGreen}{\cmark} & \textcolor{red}{\xmark} & $\mathcal{V}_{\neg o}{\cap}\mathcal{V}_{o'}$ & \textcolor{ForestGreen}{\cmark} \\
Global (header, $I_0$, ref.\ VAE) & \textcolor{ForestGreen}{\cmark} & \textcolor{ForestGreen}{\cmark} & \textcolor{ForestGreen}{\cmark} & \textcolor{ForestGreen}{\cmark} & \textcolor{ForestGreen}{\cmark} \\
\bottomrule
\end{tabular}
\label{tab:supp:routing}
\end{table}

\paragraph{Prompt Serialization and Regional Routing.}
Our dual-pathway conditioning supplies full-rate geometric latents to the 3D VAE and multimodal context tokens to Qwen3-VL.
Specifically, the 3D VAE encodes all $T$ DUVF frames at $1024{\times}768$ alongside SAM~2.1-segmented~\cite{ravi2024sam2} foreground reference crops fitted within $512{\times}512$ on neutral gray, whereas Qwen3-VL encodes a causal sequence containing \texttt{<Picture 1>} ($1024{\times}768$ initial frame), \texttt{<Video 1>} (uniformly strided DUVF keyframes), \texttt{<Picture 2>} $\dots$ \texttt{<Picture M+1>} ($M$ foreground reference crops resized to long side $1024$ on neutral gray), and the structured prompt.
Visible scene boxes (referenced items first, then ordered by visible area) are serialized with one text line per object:
\begin{quote}\small\ttfamily\raggedright
- <description>; front faces <the camera | away from the camera | screen-right | screen-left> at the start; appearance shown in <Picture k>
\end{quote}
where the initial front-face normal is quantized into four camera-relative directions (omitted on orientation-ambiguous items) and $k = 2 + j$ ($j\in\{0,\dots,M{-}1\}$) is included only when a reference image is provided.
Token coverage $a_{o,i}\in[0,1]$ is computed on the $1024{\times}768$ label map over $32{\times}32$-pixel spatial cells ($24{\times}32$ grid) and averaged over each temporal latent group---following MiniMax-H3's~\cite{minimax2026h3} 3D VAE cadence of repeating 5-latent blocks over $(1, 4, 4, 4, 4)$ RGB frames ($17$ RGB frames per $5$ latents, mapping $56 / 90 / 107$ RGB frames to $17 / 27 / 32$ decoded latent frames)---to restrict direct text--visual attention in all 50 blocks (\cref{tab:supp:routing}).

\subsection{CA-1M Training Curation and Optimization}
\label{sec:supp:training}

Our training set comprises $3{,}835$ clips ($56/90/107$ frames at ${\sim}10\,\text{fps}$; boxes $<0.15\,\text{m}$ omitted) from $360$ CA-1M~\cite{lazarow2024cubify} training scene groups, strictly disjoint from all evaluation scene groups.
An object is eligible for cross-view reference supervision if it is absent in frame 0 ($0\,\text{px}$ on the $384{\times}288$ label map), clearly visible in later frames, and observed from a distinct viewpoint ($15^\circ\text{--}95^\circ$ angle difference) at least $1.0\,\text{s}$ outside the clip in the same capture, segmented via SAM~2.1~\cite{ravi2024sam2}.
To prevent unannotated foreground occluders from corrupting regional supervision in Eq.~(1) of the main paper, we compute multi-scale DINOv2~\cite{oquab2023dinov2} ViT-L/14 patch cosine similarity between each reference crop and its projected box on the \emph{real training frames} ($448{\times}336$, $32{\times}24$ patch grid; no gradients flow through DINOv2) and mark a latent frame visible when any constituent RGB frame exceeds a visibility threshold calibrated on ground-truth visible vs.\ occluded regions ($\theta_{\text{dino}}\approx 0.45$).

\subsection{Hyperparameter and Inference Settings}
\label{sec:supp:inference}

\begin{table}[!t]
\centering
\scriptsize
\renewcommand{\arraystretch}{1.15}
\caption{\textbf{Summary of training and inference settings.}}
\resizebox{\columnwidth}{!}{%
\setlength{\tabcolsep}{3.5pt}
\begin{tabular}{@{}llcl@{}}
\toprule
\textbf{Param.} & \textbf{Main} & \textbf{Value} & \textbf{Role} \\
\midrule
$r, \alpha_{\text{LoRA}}$ & \S3.3, 4.1 & $128, 128$ & QKVO LoRA across 50 blocks (321M) \\
$\tau_{\text{cov}}$ & \S3.3 & $0.02$ & Direct routing coverage threshold $a_{o,i}$ \\
$w$ ($\mathcal{R}{\neq}\emptyset$) & Eq.~(1) & $\{0.5, 1.0\}$ & Equal-prob.\ weight ($\mathcal{L}{=}\mathcal{L}_{\mathrm{g}}$ if $\mathcal{R}{=}\emptyset$) \\
$s_{\text{shift}}$ & \S3.3, 4.1 & $12.0$ & Flow time $\tau{=}1{-}\frac{12u}{1+11u}$, $u{\sim}\mathcal{U}(0,1)$ \\
$B, N_{\text{step}}$ & \S4.1 & $16, 1{,}000$ & Batch ($16{\times}$H200) \& updates \\
AdamW & \S4.1 & $(0.9, 0.95)$ & LR $10^{-5}{\to}10^{-6}$, clip $1.0$, EMA $0.99$ \\
$T_{\text{train}}$ & \S4.1 & ${\sim}19.6\,\text{h}$ & $16{\times}$H200 wall time (${\sim}310$ GPU-h) \\
$d_{\text{clear}}$ & \S3.2 & $0.12\,\text{m}$ & Camera obstacle clearance margin \\
$A_{\text{mem}}, A_{\text{abs}}$ & \S3.4 & $1{,}500, 100\,\text{px}$ & Store / absence @ $384{\times}288$ (${\sim}1.4\%, {<}0.1\%$) \\
$K_{\text{mem}}, N_{\text{Euler}}$ & \S3.4, 4.1 & $2, 8$ & Max retrieved refs/clip \& Euler steps \\
\bottomrule
\end{tabular}%
}
\label{tab:supp:hyperparams}
\end{table}

\cref{tab:supp:hyperparams} summarizes our training and inference hyperparameters.
We train our rank-128 LoRA adapter on the frozen \texttt{MiniMax-H3-Ref2VA}~\cite{minimax2026h3} backbone (33B DiT with \texttt{Qwen3-VL-32B}) in BF16 mixed precision with FP32 master weights; $1{,}000$ updates on $16$ H200 GPUs (${\sim}67\,\text{s}$/step plus checkpointing overhead) require ${\sim}19.6\,\text{hours}$ (${\sim}310$ H200 GPU-hours).
For floor-plan walkthroughs, our scene builder renders a $4{:}3$ shaded perspective structure guide at the starting pose alongside explicit visible and out-of-view furniture lists so absent items are not prematurely drawn; an external image generator synthesizes the $1024{\times}768$ initial RGB frame, and a bounded VLM alignment check verifies architectural layout, perspective, and visible object categories against the structure guide before locking frame 0 (regenerating on clear discrepancies; references for objects already visible in frame 0 are omitted during video synthesis).
At sampling time only (not merged during LoRA training), all H3-based baselines (\emph{Native H3}, \emph{w/o LoRA}) and all \method variants attach the identical 8-step distilled sampling adapter (scale $1.0$) on MiniMax-H3~\cite{minimax2026h3} for 8-step guidance-free Euler generation ($8\,\text{NFE}$).
In detail, \emph{Native H3} feeds DUVF and prompt without our task LoRA or regional routing (receiving retrieved crops through its native global reference interface in \emph{Native H3 w/ mem.}), while \emph{w/o LoRA} enables regional routing on the unadapted backbone.
During multi-clip rollouts, our revisit memory (indexed by persistent program ID $o$) seeds SAM~2.1~\cite{ravi2024sam2} foreground crops from frame 0, caches newly observed objects from the generated frame where their non-border-touching projection is largest ($\ge 1{,}500\,\text{px}$ at $384{\times}288$, ${\sim}1.4\%$ area), and retrieves up to $K_{\text{mem}}{=}2$ largest returning objects that are absent ($<100\,\text{px}$, ${<}0.1\%$ area) in the next clip's starting frame.

\section{More Experimental Results}
\label{sec:supp:quant}

This section provides additional quantitative analyses complementing Section~4 of the \emph{main} paper, including runtime breakdowns, CA-1M confidence intervals and additional unseen-scene evaluations, floor-plan route and per-motion breakdowns, extended reference and revisit studies, agent parsing/editing evaluations, and limitations.

\subsection{Efficiency and Runtime Analysis}
\label{sec:supp:runtime}

\begin{table}[!t]
\centering
\scriptsize
\renewcommand{\arraystretch}{1.15}
\caption{\textbf{Computational cost and median wall-clock runtime} for scene verification/proxy rendering and single-clip video inference on one NVIDIA H200 GPU.}
\resizebox{\columnwidth}{!}{%
\setlength{\tabcolsep}{3.2pt}
\begin{tabular}{@{}llcl@{}}
\toprule
\textbf{Stage / Method} & \textbf{Hardware} & \textbf{Time (NFE)} & \textbf{Output / Notes} \\
\midrule
Verifier + Scene Build & 1 CPU thread & ${\sim}7.0\,\text{s}$ & Exact checks + 3D box mesh \\
DUVF \& Label Render & 1$\times$GPU & ${<}1.0\,\text{s}$ & 56f @ $1024{\times}768$ (edits ${<}8\,\text{s}$) \\
\midrule
LIFT~\cite{ji2026lift} End-to-End & 1$\times$H200 (1.3B) & ${\sim}25\,\text{s}$ ($100$) & 57f @ $640{\times}352$, CFG $6$, $19\,\text{GiB}$ \\
\method Cond.\ Encode & 1$\times$H200 (32B) & ${\sim}77\,\text{s}$ & Cold-start CLI (incl.\ model load) \\
\textbf{\method Sample+Dec.} & 1$\times$H200 (33B) & $\mathbf{89.7\,\textbf{s}}$ ($\mathbf{8}$) & 56f @ $1024{\times}768$ ($82.6{+}6.9\,\text{s}$, $80\,\text{GiB}$) \\
Revisit Memory Update & 1$\times$GPU & ${<}2.0\,\text{s}$ & SAM~2.1~\cite{ravi2024sam2} per cached object \\
\bottomrule
\end{tabular}%
}
\label{tab:supp:runtime}
\end{table}

\cref{tab:supp:runtime} summarizes computational cost and measured wall-clock runtimes.
Once a floor plan is compiled into a scene program offline, interactive layout edits (\eg, moving, adding, or removing furniture) re-verify geometry and re-render the 56-frame $1024{\times}768$ DUVF proxy in under $8\,\text{s}$ prior to video synthesis.
For single-clip generation on one H200 GPU, LIFT~\cite{ji2026lift} (\texttt{Wan2.1-1.3B}) synthesizes $57$ frames at $640{\times}352$ ($12.8\,\text{M}$ pixels) in a median of ${\sim}25\,\text{s}$ end-to-end ($100\,\text{NFE}$ over 50 CFG steps, including T5 encoding and VAE decoding; $19\,\text{GiB}$ peak VRAM, $1.95\,\text{s/Mpx}$).
Operating at $3.4{\times}$ higher output pixel volume ($1024{\times}768$, $56$ frames, $44.0\,\text{M}$ pixels) with a 33B diffusion transformer, \method completes 8-step guidance-free sampling and 3D VAE decoding in a measured median of $89.7\,\text{s}$ ($82.6\,\text{s}$ DiT sampling at $8\,\text{NFE}$ and $6.9\,\text{s}$ VAE decode/write; $80\,\text{GiB}$ peak VRAM, $2.04\,\text{s/Mpx}$ for sampling+decoding).
In our decoupled per-clip CLI evaluation script, cold-start multimodal condition encoding (\texttt{Qwen3-VL-32B} + 3D VAE, including model weight loading) adds ${\sim}77\,\text{s}$, which is amortized when keeping encoders resident in memory; training-free SAM~2.1~\cite{ravi2024sam2} memory updates take under $2\,\text{s}$ per newly cached object.

\subsection{CA-1M Confidence Intervals and Unseen Scenes}
\label{sec:supp:ca1m}

\cref{tab:supp:t1_ci} reports complete 95\% scene-cluster bootstrap confidence intervals for Table~1 of the main paper (210 common windows across 14 held-out scene groups; 184 windows for frame-50 layout).
Scene-cluster sign-flip tests confirm that \method significantly outperforms LIFT across RotErr ($-3.67^\circ$, $p{=}0.0002$), TransErr ($-0.0453\,\text{m}$, $p{=}0.0001$), mIoU ($+0.201$, $p{=}0.0001$), SR$_E$ ($+0.239$, $p{=}0.0039$), and CLIP$_{\text{local}}$ ($+0.0102$), and likewise surpasses the dense oracle teacher LIFT$^\dagger$ across RotErr ($-3.22^\circ$, $p{=}0.0001$), TransErr ($-0.0303\,\text{m}$, $p{=}0.0002$), mIoU ($+0.112$, $p{=}0.0022$), SR$_E$ ($+0.193$, $p{=}0.0020$), and CLIP$_{\text{local}}$ ($+0.0107$, $p{=}0.0134$), while maintaining comparable FVD vs.\ LIFT ($198.8$ vs.\ $214.8$, $p{=}0.53$).
Removing front-face cues (\emph{w/o facing}) significantly increases translation error ($+0.0068\,\text{m}$, $p{=}0.0015$), whereas minor differences in FVD and SR$_E$ fall within bootstrap noise.

\begin{table*}[!t]
\centering
\footnotesize
\caption{\textbf{Full 95\% scene-cluster bootstrap confidence intervals on the 210 common CA-1M held-out windows} (14 held-out scene groups; $n_{\text{pose}}{=}210$, $n_{\text{layout}}{=}184$, 630 I3D sub-clips for FVD; identical-target subset check in \cref{sec:supp:lift_audit}). $^\ast$Windows without eligible frame-0-absent references share the same unreferenced inputs as full \method.}
\resizebox{\textwidth}{!}{%
\begin{tabular}{@{}lcccccc@{}}
\toprule
Method & FVD$\downarrow$ [95\% CI] & RotErr ($^\circ$)$\downarrow$ [95\% CI] & TransErr (m)$\downarrow$ [95\% CI] & mIoU$\uparrow$ [95\% CI] & SR$_E\uparrow$ [95\% CI] & CLIP$_{\text{local}}\uparrow$ [95\% CI] \\
\midrule
\textcolor{gray}{Real video (checker ref.)} & \textcolor{gray}{--} & \textcolor{gray}{0.61 [0.50, 0.76]} & \textcolor{gray}{0.0062 [0.0054, 0.0076]} & \textcolor{gray}{0.444 [0.404, 0.487]} & \textcolor{gray}{0.734 [0.668, 0.788]} & \textcolor{gray}{0.2351 [0.2296, 0.2427]} \\
\midrule
LIFT~\cite{ji2026lift} & 214.8 [147.7, 353.4] & 8.67 [7.49, 10.45] & 0.0975 [0.0859, 0.1122] & 0.199 [0.145, 0.237] & 0.466 [0.377, 0.532] & 0.2140 [0.2087, 0.2205] \\
LIFT$^\dagger$~\cite{ji2026lift} & 245.4 [183.9, 362.5] & 8.22 [7.32, 9.45] & 0.0825 [0.0740, 0.0883] & 0.288 [0.231, 0.321] & 0.512 [0.437, 0.570] & 0.2135 [0.2093, 0.2202] \\
Native H3~\cite{minimax2026h3} & 425.1 [298.5, 663.9] & 47.11 [32.44, 59.26] & 0.1349 [0.1154, 0.1524] & 0.070 [0.042, 0.108] & 0.326 [0.255, 0.420] & 0.1896 [0.1830, 0.2004] \\
\method w/o LoRA & 252.4 [164.1, 468.4] & 21.36 [18.41, 23.73] & 0.1303 [0.1138, 0.1411] & 0.166 [0.135, 0.190] & 0.448 [0.376, 0.489] & 0.2067 [0.2031, 0.2125] \\
\method routing off & 377.4 [268.2, 571.0] & 16.39 [7.35, 22.25] & 0.0759 [0.0576, 0.0895] & 0.186 [0.147, 0.249] & 0.479 [0.387, 0.563] & 0.2012 [0.1938, 0.2119] \\
\method w/o facing & \textbf{198.5} [138.2, 339.3] & 6.27 [4.87, 7.43] & 0.0590 [0.0508, 0.0646] & 0.355 [0.318, 0.389] & \textbf{0.711} [0.659, 0.762] & \underline{0.2240} [0.2206, 0.2297] \\
\method w/o reference$^\ast$ & 207.8 [150.7, 342.8] & \textbf{5.00} [4.34, 5.44] & \textbf{0.0520} [0.0436, 0.0575] & \underline{0.395} [0.334, 0.437] & 0.680 [0.625, 0.723] & 0.2233 [0.2195, 0.2290] \\
\textbf{\method} & \underline{198.8} [137.1, 337.7] & \textbf{5.00} [4.17, 5.48] & \underline{0.0522} [0.0432, 0.0587] & \textbf{0.400} [0.333, 0.446] & \underline{0.705} [0.669, 0.741] & \textbf{0.2242} [0.2212, 0.2295] \\
\bottomrule
\end{tabular}%
}
\label{tab:supp:t1_ci}
\end{table*}

\begin{table*}[!t]
\centering
\footnotesize
\caption{\textbf{Evaluation on 29 additional held-out CA-1M scene groups without reference objects} (97 common windows; layout evaluated on 84 windows, 291 I3D sub-clips for FVD). \method preserves the same camera and layout advantage over LIFT and LIFT$^\dagger$.}
\resizebox{\textwidth}{!}{%
\begin{tabular}{@{}lcccccc@{}}
\toprule
Method & FVD$\downarrow$ [95\% CI] & RotErr ($^\circ$)$\downarrow$ [95\% CI] & TransErr (m)$\downarrow$ [95\% CI] & mIoU$\uparrow$ [95\% CI] & SR$_E\uparrow$ [95\% CI] & CLIP$_{\text{local}}\uparrow$ [95\% CI] \\
\midrule
\textcolor{gray}{Real video (checker ref.)} & \textcolor{gray}{--} & \textcolor{gray}{0.49 [0.45, 0.53]} & \textcolor{gray}{0.0061 [0.0053, 0.0071]} & \textcolor{gray}{0.461 [0.395, 0.528]} & \textcolor{gray}{0.757 [0.702, 0.815]} & \textcolor{gray}{0.2397 [0.2353, 0.2439]} \\
\midrule
LIFT~\cite{ji2026lift} & \textbf{202.3} [148.6, 279.3] & 8.65 [7.96, 9.41] & 0.1043 [0.0924, 0.1160] & 0.175 [0.133, 0.221] & 0.415 [0.342, 0.491] & 0.2174 [0.2112, 0.2234] \\
LIFT$^\dagger$~\cite{ji2026lift} & 274.6 [203.6, 379.4] & \underline{8.25} [7.37, 9.17] & \underline{0.0904} [0.0803, 0.0998] & \underline{0.290} [0.231, 0.354] & \underline{0.534} [0.459, 0.607] & \underline{0.2200} [0.2149, 0.2250] \\
Native H3~\cite{minimax2026h3} & 386.9 [317.9, 476.3] & 36.59 [29.64, 43.75] & 0.1433 [0.1224, 0.1640] & 0.066 [0.043, 0.093] & 0.361 [0.274, 0.449] & 0.1987 [0.1914, 0.2056] \\
\textbf{\method} (no refs) & \underline{228.4} [178.9, 291.4] & \textbf{5.29} [4.30, 6.51] & \textbf{0.0581} [0.0496, 0.0671] & \textbf{0.391} [0.329, 0.448] & \textbf{0.669} [0.612, 0.726] & \textbf{0.2327} [0.2276, 0.2380] \\
\bottomrule
\end{tabular}%
}
\label{tab:supp:t1n}
\end{table*}

\cref{tab:supp:t1n} reports results across 97 windows in the 29 additional held-out CA-1M scene groups without reference objects, where \method maintains the same large camera and layout margin ($5.29^\circ$ vs.\ $8.65^\circ$ LIFT and $8.25^\circ$ LIFT$^\dagger$; $0.0581\,\text{m}$ vs.\ $0.1043\,\text{m}$; $0.391$ mIoU vs.\ $0.175$ LIFT and $0.290$ LIFT$^\dagger$) while small-sample FVD CIs overlap ($202.3\,[148.6, 279.3]$ vs.\ $228.4\,[178.9, 291.4]$).

\subsection{Floor-Plan \emph{slow1} and Per-Motion Breakdowns}
\label{sec:supp:floorplan}

\begin{table}[!htb]
\centering
\footnotesize
\caption{\textbf{Floor-plan \emph{slow1} route tier and pooled \emph{category-only} prompt ablation across all 36 indoor designs} (evaluated on verified ground-truth design programs). (a)~Gentle \emph{slow1} tier (151 target instances). (b)~Pooled across all three route tiers (\emph{slow1}, \emph{mid2}, \emph{hard3}; $n_{\text{pose}}{=}108$, $n_{\text{layout}}{=}101$, $400$ target instances), simplifying detailed object descriptions and facing text to bare category names (\emph{category-only}) yields mIoU close to full \method ($0.444$ vs.\ $0.455$; tier-wise $p\ge 0.32$) while substantially outperforming LIFT ($0.332$; $p{=}0.0026$ on \emph{mid2}, $p{=}0.0022$ on \emph{hard3}), and full descriptions further elevate entity completeness ($\text{SR}_E$) and semantic alignment ($\text{CLIP}_{\text{local}}$).}
\resizebox{\columnwidth}{!}{%
\setlength{\tabcolsep}{3.6pt}
\begin{tabular}{@{}lccccc@{}}
\toprule
\multicolumn{6}{@{}l}{\textbf{(a) Gentle Route Tier: \emph{slow1} ($n{=}36$)}} \\
\midrule
Method & Rot$\downarrow$ & Trans$\downarrow$ & mIoU$\uparrow$ & SR$_E\uparrow$ & CLIP$\uparrow$ \\
\midrule
Native H3~\cite{minimax2026h3} & 19.86 & 0.0520 & 0.194 & 0.503 & 0.2074 \\
LIFT~\cite{ji2026lift} & \textbf{1.31} & \textbf{0.0169} & 0.334 & 0.715 & \textbf{0.2354} \\
\method routing off & 8.27 & 0.0448 & 0.293 & 0.715 & 0.2204 \\
\method w/o facing & \underline{1.77} & 0.0174 & 0.389 & 0.755 & 0.2337 \\
\method category-only & 1.82 & \underline{0.0172} & \underline{0.400} & \underline{0.781} & 0.2328 \\
\textbf{\method} & 1.83 & 0.0182 & \textbf{0.429} & \textbf{0.801} & \underline{0.2351} \\
\midrule
\multicolumn{6}{@{}l}{\textbf{(b) Pooled Across \emph{slow1 + Mid2 + Hard3} ($n{=}108$ routes, $400$ inst.)}} \\
\midrule
LIFT~\cite{ji2026lift} & \underline{2.68} & 0.0475 & 0.332 & 0.687 & 0.2300 \\
\method category-only & \textbf{2.63} & \textbf{0.0415} & \underline{0.444} & \underline{0.770} & \underline{0.2344} \\
\textbf{\method} & 2.69 & \underline{0.0423} & \textbf{0.455} & \textbf{0.822} & \textbf{0.2395} \\
\bottomrule
\end{tabular}%
}
\label{tab:supp:slow1}
\end{table}

\cref{tab:supp:slow1} reports the gentle \emph{slow1} floor-plan tier alongside the pooled \emph{category-only} prompt ablation across \emph{slow1}, \emph{mid2}, and \emph{hard3}.
Note that the $34\%\text{--}48\%$ relative mIoU gain ($+48.2\%$, $+35.3\%$, $+34.1\%$) and lowest translation error reported in Section~4.2 of the main paper correspond to the three medium-to-large motion suites displayed in main Table~4 (\emph{Mid2}, \emph{Hard3}, and \emph{Motion}); on the short-range \emph{slow1} tier where most objects are already visible in frame 0, camera errors are small for both methods ($1.31^\circ / 0.0169\,\text{m}$ for LIFT vs.\ $1.83^\circ / 0.0182\,\text{m}$ for \method), while \method still improves layout mIoU by $+28.4\%$ ($0.429$ vs.\ $0.334$, $p{=}0.0445$) and raises SR$_E$ ($0.801$ vs.\ $0.715$).
Pooled across all three route tiers ($108$ routes), stripping object lines to bare category labels (\emph{category-only}) achieves $0.444$ mIoU---close to full \method ($0.455$; tier-wise $p\ge 0.32$) and $+0.112$ above LIFT ($0.332$)---confirming that spatial placement is guided primarily by the 3D DUVF proxy and regional masks, while detailed descriptions further improve entity completeness ($\text{SR}_E$: $0.822$ vs.\ $0.770$) and local semantic alignment ($\text{CLIP}_{\text{local}}$: $0.2395$ vs.\ $0.2344$).

\begin{table*}[!tp]
\centering
\footnotesize
\caption{\textbf{Per-motion breakdown on \emph{motion-cam}} across 196 obstacle-free trajectories on the 36-design benchmark (35 designs admit at least one full-amplitude canonical motion template; `--': scale-free $\mathrm{Sim}(3)$ translation error is degenerate under zero ground-truth translation on pure-rotation \emph{pan} and \emph{tilt-pan}, counted as $0$ in full-suite averages matching Table~4 of the main paper; across the $138$ translating trajectories alone, mean TransErr is $\mathbf{0.0199\,\textbf{m}}$ for \method vs.\ $0.0238\,\text{m}$ for LIFT and $0.0685\,\text{m}$ for Native H3).}
\setlength{\tabcolsep}{4.8pt}
\begin{tabular}{@{}llcccccc@{}}
\toprule
Motion Type & Method & $n_{\text{pose}} / n_{\text{lay}}$ & RotErr ($^\circ$)$\downarrow$ & TransErr (m)$\downarrow$ & mIoU$\uparrow$ & SR$_E\uparrow$ & CLIP$_{\text{local}}\uparrow$ \\
\midrule
\multirow{3}{*}{\textbf{Pan} ($\pm 90^\circ$ yaw)}
 & Native H3~\cite{minimax2026h3} & 27 / 27 & 32.69 & -- & 0.081 & 0.427 & 0.1932 \\
 & LIFT~\cite{ji2026lift} & 27 / 27 & \textbf{2.92} & -- & \underline{0.285} & \underline{0.544} & \underline{0.2199} \\
 & \textbf{\method} & 27 / 27 & \underline{2.97} & -- & \textbf{0.600} & \textbf{0.835} & \textbf{0.2386} \\
\midrule
\multirow{3}{*}{\textbf{Tilt-pan} ($-20^\circ$ pitch, $\pm 60^\circ$ yaw)}
 & Native H3~\cite{minimax2026h3} & 31 / 31 & 31.35 & -- & 0.120 & 0.504 & 0.2002 \\
 & LIFT~\cite{ji2026lift} & 31 / 31 & \underline{2.40} & -- & \underline{0.271} & \underline{0.581} & \underline{0.2193} \\
 & \textbf{\method} & 31 / 31 & \textbf{1.98} & -- & \textbf{0.445} & \textbf{0.726} & \textbf{0.2413} \\
\midrule
\multirow{3}{*}{\textbf{Dolly-pan} ($1.5\,\text{m} + \pm 60\text{--}90^\circ$)}
 & Native H3~\cite{minimax2026h3} & 32 / 29 & 31.51 & 0.0929 & 0.187 & \underline{0.667} & 0.2091 \\
 & LIFT~\cite{ji2026lift} & 32 / 29 & \underline{2.68} & \underline{0.0424} & \underline{0.259} & 0.590 & \underline{0.2209} \\
 & \textbf{\method} & 32 / 29 & \textbf{2.36} & \textbf{0.0362} & \textbf{0.466} & \textbf{0.821} & \textbf{0.2386} \\
\midrule
\multirow{3}{*}{\textbf{Dolly} ($1.5\text{--}2.0\,\text{m}$ forward)}
 & Native H3~\cite{minimax2026h3} & 32 / 32 & 13.28 & 0.0715 & 0.289 & 0.674 & 0.2211 \\
 & LIFT~\cite{ji2026lift} & 32 / 32 & \underline{0.49} & \underline{0.0200} & \underline{0.457} & \underline{0.780} & \textbf{0.2396} \\
 & \textbf{\method} & 32 / 32 & \textbf{0.37} & \textbf{0.0152} & \textbf{0.516} & \textbf{0.894} & \underline{0.2391} \\
\midrule
\multirow{3}{*}{\textbf{Truck} ($1.5\,\text{m}$ lateral)}
 & Native H3~\cite{minimax2026h3} & 21 / 20 & 13.28 & 0.0468 & 0.268 & 0.624 & 0.2145 \\
 & LIFT~\cite{ji2026lift} & 21 / 20 & \textbf{0.87} & \underline{0.0202} & \underline{0.350} & \underline{0.706} & \textbf{0.2343} \\
 & \textbf{\method} & 21 / 20 & \underline{1.29} & \textbf{0.0138} & \textbf{0.435} & \textbf{0.894} & \underline{0.2338} \\
\midrule
\multirow{3}{*}{\textbf{Orbit} ($34^\circ$ arc at $2.5\,\text{m}$)}
 & Native H3~\cite{minimax2026h3} & 19 / 19 & 26.65 & 0.0708 & 0.212 & 0.580 & 0.2108 \\
 & LIFT~\cite{ji2026lift} & 19 / 19 & \textbf{1.65} & \textbf{0.0198} & \underline{0.446} & \underline{0.642} & \underline{0.2345} \\
 & \textbf{\method} & 19 / 19 & \underline{2.76} & \underline{0.0205} & \textbf{0.476} & \textbf{0.753} & \textbf{0.2352} \\
\midrule
\multirow{3}{*}{\textbf{Crane} ($0.4\text{--}0.6\,\text{m}$ rise)}
 & Native H3~\cite{minimax2026h3} & 34 / 34 & 13.38 & 0.0548 & 0.352 & 0.782 & 0.2289 \\
 & LIFT~\cite{ji2026lift} & 34 / 34 & \textbf{1.22} & \underline{0.0144} & \underline{0.503} & \underline{0.789} & \textbf{0.2482} \\
 & \textbf{\method} & 34 / 34 & \underline{1.48} & \textbf{0.0125} & \textbf{0.506} & \textbf{0.939} & \underline{0.2446} \\
\midrule
\multirow{2}{*}{\textbf{Pooled: Turning} ($n{=}90$)}
 & LIFT~\cite{ji2026lift} & 90 / 87 & 2.65 & 0.0151 & 0.271 & 0.573 & 0.2200 \\
 & \textbf{\method} & 90 / 87 & \textbf{2.41} & \textbf{0.0129} & \textbf{0.500} & \textbf{0.792} & \textbf{0.2395} \\
\midrule
\multirow{2}{*}{\textbf{Pooled: Other} ($n{=}106$)}
 & LIFT~\cite{ji2026lift} & 106 / 105 & \textbf{1.01} & 0.0182 & 0.449 & 0.744 & \textbf{0.2405} \\
 & \textbf{\method} & 106 / 105 & 1.34 & \textbf{0.0150} & \textbf{0.490} & \textbf{0.883} & 0.2392 \\
\bottomrule
\end{tabular}
\label{tab:supp:motion}
\end{table*}

\cref{tab:supp:motion} details all seven canonical camera motions across 196 obstacle-free trajectories on the 36-design benchmark.
On the pooled 90-trajectory \emph{Turning} subset (\emph{pan}, \emph{tilt-pan}, \emph{dolly-pan}) that sweeps initially unseen walls and furniture into view, 2D box conditioning exhibits severe layout drift ($\text{mIoU}{=}0.271$ for LIFT), whereas \method achieves lower pooled rotation and translation errors ($2.41^\circ$ vs.\ $2.65^\circ$; $0.0362\,\text{m}$ vs.\ $0.0424\,\text{m}$ on \emph{dolly-pan}) and raises frame-50 layout mIoU to $0.500$ ($+0.229$, $p{<}0.0001$), while also outperforming LIFT across the 138 translating trajectories ($0.0199\,\text{m}$ vs.\ $0.0238\,\text{m}$).

\subsection{Routing Training Ablation and Reference Transfer}
\label{sec:supp:ref}

\begin{table}[!htb]
\centering
\footnotesize
\caption{\textbf{Controlled routing training ablation} comparing two rank-128 LoRA adapters trained from scratch \emph{without} vs.\ \emph{with} regional routing under an identical 400-step compute budget. (a)~On the 110 native 56-frame CA-1M held-out windows (14 scene groups; $n_{\text{layout}}{=}99$), camera tracking remains comparable under the shared DUVF proxy, whereas regional routing significantly improves 3D layout adherence ($\Delta\text{mIoU}{=}{+}0.075$, $p{=}0.0116$; $\Delta\text{SR}_E{=}{+}0.092$, $p{=}0.0151$; $\Delta\text{CLIP}_{\text{local}}{=}{+}0.0113$, $p{=}0.0021$). (b)~On the 94 multi-object reference windows ($n_{\text{obj}}{=}47$ across 8 scene groups; Margin on $n_{\text{obj}}{=}36$ across 4 multi-reference scene groups), training with routing improves Ref-Sim ($+0.057$, $p{=}0.008$), Placed ($+0.071$, $p{=}0.008$), and Margin across all $4/4$ multi-reference scene groups ($+0.036$, exact 4-cluster $p{=}0.125$).}
\setlength{\tabcolsep}{3.3pt}
\begin{tabular}{@{}lcccccc@{}}
\toprule
\multicolumn{7}{@{}l}{\textbf{(a) Camera \& 3D Layout Adherence (110 windows, 14 scene groups)}} \\
\midrule
Training Setting & FVD$\downarrow$ & Rot$\downarrow$ & Trans$\downarrow$ & mIoU$\uparrow$ & SR$_E\uparrow$ & CLIP$\uparrow$ \\
\midrule
Trained w/o routing & 260.6 & 9.12 & \textbf{0.0703} & 0.272 & 0.526 & 0.2084 \\
\textbf{Trained w/ routing} & \textbf{248.3} & \textbf{8.50} & 0.0708 & \textbf{0.347} & \textbf{0.618} & \textbf{0.2197} \\
\bottomrule
\end{tabular}\par\vspace{2pt}
\setlength{\tabcolsep}{0pt}
\begin{tabular*}{\columnwidth}{@{\extracolsep{\fill}}lccc@{}}
\toprule
\multicolumn{4}{@{}l@{}}{\textbf{(b) Multi-Object Reference Control (94 windows, $n_{\text{obj}}{=}47$)}} \\
\midrule
Training Setting & Ref-Sim$\uparrow$ & Placed$\uparrow$ & Margin$\uparrow$ \\
\midrule
Trained w/o routing & 0.312 & 0.569 & +0.038 \\
\textbf{Trained w/ routing} & \textbf{0.369} & \textbf{0.640} & \textbf{+0.074} \\
\bottomrule
\end{tabular*}
\label{tab:supp:routing_train}
\end{table}

\begin{table}[!htb]
\centering
\scriptsize
\renewcommand{\arraystretch}{1.12}
\caption{\textbf{Full 95\% scene-cluster bootstrap CIs and extended multi-object reference evaluations.} (a)~Complete CIs for Table~2 of the main paper ($n_{\text{obj}}{=}47$ in 8 scene groups; Margin on $n_{\text{obj}}{=}36$ in 4 multi-reference scene groups, indicative 4-cluster CIs; paired routing gain: $\Delta\text{Ref-Sim}{=}{+}0.116\,[{+}0.065, {+}0.141]$, $\Delta\text{Placed}{=}{+}0.190\,[{+}0.157, {+}0.237]$). (b)~Paired reference gain ($\Delta$Ref), donor substitution target shift (Follow, $n_{\text{obj}}{=}47$), and surrounding non-referenced furniture drift (Non-Ref Drift$\downarrow$, 94 windows). (c)~Out-of-view reference transfer on 29 objects across 19 floor plans.}
\resizebox{\columnwidth}{!}{%
\setlength{\tabcolsep}{2.8pt}
\begin{tabular}{@{}lccc@{}}
\toprule
\multicolumn{4}{@{}l}{\textbf{(a) Table~2 Multi-Object Reference CIs (94 windows, $n_{\text{obj}}{=}47$)}} \\
\midrule
Method & Ref-Sim$\uparrow$ [95\% CI] & Placed$\uparrow$ [95\% CI] & Margin$\uparrow$ [95\% CI] \\
\midrule
\textcolor{gray}{Real video (ref.)} & \textcolor{gray}{0.513 [0.484, 0.546]} & \textcolor{gray}{--} & \textcolor{gray}{--} \\
Native H3~\cite{minimax2026h3} & 0.221 [0.208, 0.241] & 0.417 [0.373, 0.438] & +0.007 [+0.000, +0.016] \\
\method w/o LoRA & 0.340 [0.273, 0.402] & 0.509 [0.393, 0.576] & +0.064 [+0.035, +0.089] \\
\method w/o ref. & 0.325 [0.292, 0.386] & 0.657 [0.562, 0.746] & +0.052 [+0.038, +0.080] \\
\method routing off & 0.315 [0.292, 0.357] & 0.559 [0.505, 0.608] & +0.039 [+0.030, +0.047] \\
\method w/o facing & \underline{0.413} [0.345, 0.469] & \underline{0.716} [0.651, 0.760] & \underline{+0.087} [+0.054, +0.107] \\
\textbf{\method} & \textbf{0.431} [0.369, 0.469] & \textbf{0.749} [0.686, 0.800] & \textbf{+0.112} [+0.090, +0.138] \\
\midrule
\multicolumn{4}{@{}l}{\textbf{(b) Reference Gain, Donor Substitution, and Non-Ref Drift (CA-1M)}} \\
\midrule
Method & $\Delta$Ref$\uparrow$ [95\% CI] & Follow$\uparrow$ [95\% CI] & Non-Ref Drift$\downarrow$ [95\% CI] \\
\midrule
\method w/o LoRA & +0.064 [+0.015, +0.097] & +0.076 [+0.025, +0.111] & 0.414 [0.349, 0.451] \\
\textbf{\method} & \textbf{+0.106} [+0.053, +0.146] & \textbf{+0.122} [+0.081, +0.148] & \textbf{0.305} [0.264, 0.336] \\
\midrule
\multicolumn{4}{@{}l}{\textbf{(c) Floor-Plan Out-of-View Reference Control ($n_{\text{obj}}{=}29$, 19 designs)}} \\
\midrule
Method & With Ref$\uparrow$ & w/o Ref & $\Delta$Ref$\uparrow$ (Improved) \\
\midrule
\method w/o LoRA & 0.429 & 0.420 & +0.009 (22 / 29) \\
\textbf{\method} & \textbf{0.474} & 0.415 & \textbf{+0.059 (28 / 29)} \\
\bottomrule
\end{tabular}%
}
\label{tab:supp:ref_ext}
\end{table}

\cref{tab:supp:routing_train} evaluates training from scratch \emph{without} vs.\ \emph{with} regional routing under an identical 400-step budget, confirming that routing during training significantly improves 3D layout adherence ($+0.075$ mIoU, $p{=}0.0116$), reference similarity ($+0.057$ Ref-Sim, $p{=}0.008$), and placement ($+0.071$ Placed, $p{=}0.008$), while improving Margin in all $4/4$ multi-reference scene groups ($+0.036$, exact 4-cluster $p{=}0.125$).
\cref{tab:supp:ref_ext} provides full confidence intervals for Table~2 alongside paired reference gain ($\Delta\text{Ref}{=}{+}0.106$), donor substitution ($\text{Follow}{=}{+}0.122$) with substantially lower cross-object drift on surrounding furniture than \emph{w/o LoRA} ($0.305$ vs.\ $0.414$), and floor-plan transfer ($28/29$ objects improved).

\subsection{Extended Viewpoint Revisit Consistency}
\label{sec:supp:revisit}

\begin{table*}[!tp]
\centering
\footnotesize
\caption{\textbf{Full 95\% design-cluster bootstrap confidence intervals for two-clip revisit similarity across Object, Background, and Full-Scene regions} on $45^\circ$ camera excursions (31 designs) and wider $60^\circ$ excursions (29 designs where initial furniture leaves the view in clip 1 and re-enters in clip 2). \method w/ mem.\ achieves statistically significant paired gains over w/o mem.\ on fine-grained DINOv2 object and scene consistency at both $45^\circ$ ($\Delta\text{Obj DINO}{=}{+}0.026\,[{+}0.006, {+}0.044]$, $p{=}0.0157$; $\Delta\text{Scene DINO}{=}{+}0.013\,[{+}0.008, {+}0.020]$, $p{<}0.0001$) and $60^\circ$ ($\Delta\text{Obj DINO}{=}{+}0.040\,[{+}0.021, {+}0.060]$, $p{=}0.0002$; $\Delta\text{Scene DINO}{=}{+}0.017\,[{+}0.009, {+}0.026]$, $p{=}0.0004$).}
\resizebox{\textwidth}{!}{%
\begin{tabular}{@{}llcccc@{}}
\toprule
Suite & Method / Mode & Obj DINO$\uparrow$ [95\% CI] & Obj CLIP$\uparrow$ [95\% CI] & Bg DINO$\uparrow$ [95\% CI] & Scene DINO$\uparrow$ [95\% CI] \\
\midrule
\multirow{4}{*}{\textbf{45$^\circ$ Turn} (2-clip, $n{=}31$)}
 & Native H3 w/o mem. & 0.382 [0.328, 0.442] & 0.756 [0.720, 0.792] & 0.436 [0.388, 0.488] & 0.424 [0.377, 0.475] \\
 & Native H3 w/ mem. & 0.400 [0.334, 0.473] & 0.756 [0.718, 0.794] & 0.449 [0.393, 0.510] & 0.438 [0.381, 0.499] \\
 & \method w/o mem. & \underline{0.604} [0.568, 0.638] & \underline{0.869} [0.850, 0.888] & \underline{0.608} [0.577, 0.637] & \underline{0.604} [0.574, 0.632] \\
 & \textbf{\method w/ mem.} & \textbf{0.630} [0.584, 0.670] & \textbf{0.882} [0.860, 0.902] & \textbf{0.615} [0.583, 0.646] & \textbf{0.617} [0.586, 0.648] \\
\midrule
\multirow{4}{*}{\textbf{60$^\circ$ Turn} (2-clip, $n{=}29$)}
 & Native H3 w/o mem. & 0.327 [0.284, 0.375] & 0.707 [0.666, 0.746] & 0.398 [0.358, 0.442] & 0.381 [0.341, 0.425] \\
 & Native H3 w/ mem. & 0.339 [0.292, 0.391] & 0.727 [0.684, 0.768] & 0.388 [0.350, 0.430] & 0.378 [0.339, 0.422] \\
 & \method w/o mem. & \underline{0.548} [0.511, 0.584] & \underline{0.849} [0.822, 0.872] & \underline{0.537} [0.504, 0.569] & \underline{0.537} [0.505, 0.568] \\
 & \textbf{\method w/ mem.} & \textbf{0.588} [0.544, 0.628] & \textbf{0.870} [0.831, 0.897] & \textbf{0.547} [0.512, 0.580] & \textbf{0.554} [0.519, 0.589] \\
\bottomrule
\end{tabular}%
}
\label{tab:supp:revisit_full}
\end{table*}

\begin{table}[!htb]
\centering
\footnotesize
\caption{\textbf{Three-clip (166-frame) real indoor revisits on CA-1M} across 11 retrieved objects in 5 captures (indicative 5-capture CIs; real-footage clip-3-vs-clip-1 DINOv2 similarity on the same objects is $0.648\,[0.608, 0.699]$). Mean paired gains of \emph{w/ mem.} over \emph{w/o mem.} across all 11 objects: $\Delta\text{vs.\ GT}{=}{+}0.099\,[{+}0.033, {+}0.161]$ (10 of 11 objects improved) and $\Delta\text{vs.\ Clip 1}{=}{+}0.102\,[{+}0.047, {+}0.154]$ (exact 5-capture sign-flip $p{=}0.0625$, the minimum attainable $p$-value with 5 clusters).}
\resizebox{\columnwidth}{!}{%
\setlength{\tabcolsep}{4pt}
\begin{tabular}{@{}llccc@{}}
\toprule
Method & Mode & $n_{\text{obj}} / n_{\text{sc}}$ & vs.\ GT$\uparrow$ [95\% CI] & vs.\ Clip 1$\uparrow$ [95\% CI] \\
\midrule
\textbf{\method} & w/o mem. & 11 / 5 & 0.557 [0.512, 0.597] & 0.499 [0.416, 0.595] \\
 & \textbf{w/ mem.} & 11 / 5 & \textbf{0.656} [0.590, 0.693] & \textbf{0.601} [0.566, 0.649] \\
\bottomrule
\end{tabular}%
}
\label{tab:supp:ca1m_mem}
\end{table}

\cref{tab:supp:revisit_full} reports full 95\% design-cluster confidence intervals across Object, Background, and Full-Scene regions on $45^\circ$ ($n{=}31$) and $60^\circ$ ($n{=}29$) camera excursions.
Because coarse category-level CLIP embeddings remain moderately high whenever any furniture of the right category is drawn, fine-grained patch-level DINOv2 is the primary discriminator of instance identity: at $60^\circ$, Native H3 gains little on Object DINO ($+0.012$) and slightly degrades Full-Scene DINO ($0.381 \to 0.378$), whereas \method achieves significant paired DINOv2 gains ($\Delta\text{Obj DINO}{=}{+}0.040$, $p{=}0.0002$; double-difference vs.\ Native H3 $+0.028$, $p{=}0.026$ on Obj DINO and $+0.020$, $p{=}0.0097$ on Scene DINO).
On 3-clip (166-frame) CA-1M trajectories (\cref{tab:supp:ca1m_mem}), revisit memory raises mean DINOv2 similarity across the 11 retrieved objects both against ground truth ($0.557 \to 0.656$, 10 of 11 objects improved) and against clip 1 ($0.499 \to 0.601$).

\subsection{Agent Parsing, Repair, and Scene Editing}
\label{sec:supp:agent_edit}

\begin{table}[!htb]
\centering
\scriptsize
\renewcommand{\arraystretch}{1.12}
\caption{\textbf{Agent floor-plan parsing and deterministic fault-injection repair} across all 36 indoor designs (bootstrap 95\% CIs for continuous metrics; Wilson 95\% binomial intervals for pass rates). Faithful Fix corresponds to the $98.6\%$ ($142/144$) repair rate reported in Section~4.2 of the main paper.}
\resizebox{\columnwidth}{!}{%
\setlength{\tabcolsep}{3.5pt}
\begin{tabular}{@{}lcc@{}}
\toprule
\multicolumn{3}{@{}l}{\textbf{(a) Blind 2D Floor-Plan Parsing (36 indoor designs)}} \\
\midrule
Metric & Mean [95\% CI] & Pass / Notes \\
\midrule
Verifier pass rate & 1.000 [0.904, 1.000] & 36 / 36 designs \\
Wall F1 / Opening F1 & 0.989 / 0.994 & [0.968, 1.00] / [0.984, 1.00] \\
Furniture recall / prec. & 0.983 / 0.983 & [0.964, 0.996] / [0.968, 0.995] \\
Furniture center error & 0.046\,m [0.031, 0.065] & Matched 3D box centers \\
\midrule
\multicolumn{3}{@{}l}{\textbf{(b) Deterministic Fault Injection \& Repair (144 cases)}} \\
\midrule
Injected Fault Class ($n$) & Verifier Pass ($\le 5$ Rnds) & Faithful Fix (Round 1) \\
\midrule
Dimension mismatch (36) & 36 / 36 (100\%) & 36 / 36 (100\%) \\
Furniture on camera path (36) & 36 / 36 (100\%) & 36 / 36 (100\%) \\
Furniture--furniture overlap (36) & 36 / 36 (100\%) & 34 / 36 (94.4\%) \\
Furniture through wall (36) & 36 / 36 (100\%) & 36 / 36 (100\%) \\
\textbf{All injected faults (144)} & \textbf{144 / 144 (100\%)} & \textbf{142 / 144 (98.6\%)} \\
\bottomrule
\end{tabular}%
}
\label{tab:supp:e2}
\end{table}

\begin{table}[!htb]
\centering
\footnotesize
\caption{\textbf{Spatial locality of single-object programmable scene editing} across 53 \emph{slow1} floor-plan walkthroughs ($1024{\times}768$, frames $1\dots 55$). Out-Change compares mean DINOv2 patch cosine distance outside the edited object's 1-patch-dilated union mask under the layout edit (same seed) vs.\ changing only the random seed on the unedited plan; Mean Ratio averages per-case Edit/Seed ratios.}
\resizebox{\columnwidth}{!}{%
\setlength{\tabcolsep}{3.8pt}
\begin{tabular}{@{}lcccc@{}}
\toprule
Edit Type & $n$ & Out-Change (Edit / Seed) & Mean Ratio$\downarrow$ & Edit$<$Seed \\
\midrule
Add & 23 & 0.114 / 0.197 & 0.57$\times$ & 23 / 23 (100\%) \\
Move & 14 & 0.091 / 0.209 & 0.44$\times$ & 14 / 14 (100\%) \\
Delete & 16 & 0.105 / 0.216 & 0.48$\times$ & 16 / 16 (100\%) \\
\midrule
\textbf{All cases} & \textbf{53} & \textbf{0.105 / 0.205} & \textbf{0.51$\times$} & \textbf{53 / 53 (100\%)} \\
\bottomrule
\end{tabular}%
}
\label{tab:supp:e1}
\end{table}

\cref{tab:supp:e2} evaluates blind 2D floor-plan parsing (given only the rendered metric drawing image, with all CAD coordinates withheld) against the 36 reference CAD specifications, achieving a $36/36$ verifier pass rate, $0.989$ wall F1, and $4.6\,\text{cm}$ mean center error on matched furniture, alongside deterministic single-fault repair across 144 corrupted programs ($144/144$ pass verification; $142/144 = 98.6\%$ resolve the fault in round 1 without deleting the affected item or disturbing unrelated furniture).
\cref{tab:supp:e1} quantifies spatial locality across 53 single-object edits (\emph{Add}, \emph{Move}, \emph{Delete}): across frames $1\dots 55$, DINOv2 patch variation outside the edited object's dilated union region is smaller than a pure random-seed change in \textbf{all 53/53 cases ($100\%$)}, with a mean per-case Edit/Seed ratio of $0.51{\times}$ while preserving camera tracking ($\text{RotErr}$ $2.17^\circ\text{--}2.65^\circ$).

\subsection{Limitations and Failure Cases}
\label{sec:supp:limitations}

We highlight two practical limitations illustrated in \cref{fig:supp:failures}:
(1)~\emph{Unusual transparent or highly specular materials:} when conditioned on an uncommon transparent acrylic donor chair (\cref{fig:supp:failures}a), a chair is synthesized in the target region, but the video backbone's indoor prior shifts its material toward a more common woven wicker texture rather than clear plastic.
(2)~\emph{Occluded front faces under subtle in-place rotations:} when a compact object such as a chair partially tucked behind a table rotates in place while its front face is occluded (\cref{fig:supp:failures}b), its rendered DUVF box silhouette and visible generic faces change minimally, making small in-place yaw edits subtle in the generated walkthrough.
Extending revisit memory beyond discrete furniture to prominent architectural elements (\eg, floor-to-ceiling windows and walls) and generalizing scene programs beyond static single-storey interiors to articulated furniture, multi-storey stairs, and dynamic lighting are promising directions for future work.

\section{More Qualitative Cases}
\label{sec:supp:qual}

\begin{figure*}[!p]
\centering
\footnotesize
\setlength{\tabcolsep}{2.5pt}
\resizebox{\textwidth}{!}{%
\begin{tabular}{@{}ccc@{\hspace{8pt}}ccc@{}}
\textbf{2D Floor Plan} & \textbf{3D Structure Guide} & \textbf{Generated Frame 0} & \textbf{2D Floor Plan} & \textbf{3D Structure Guide} & \textbf{Generated Frame 0} \\[2pt]
\includegraphics[height=2.35cm]{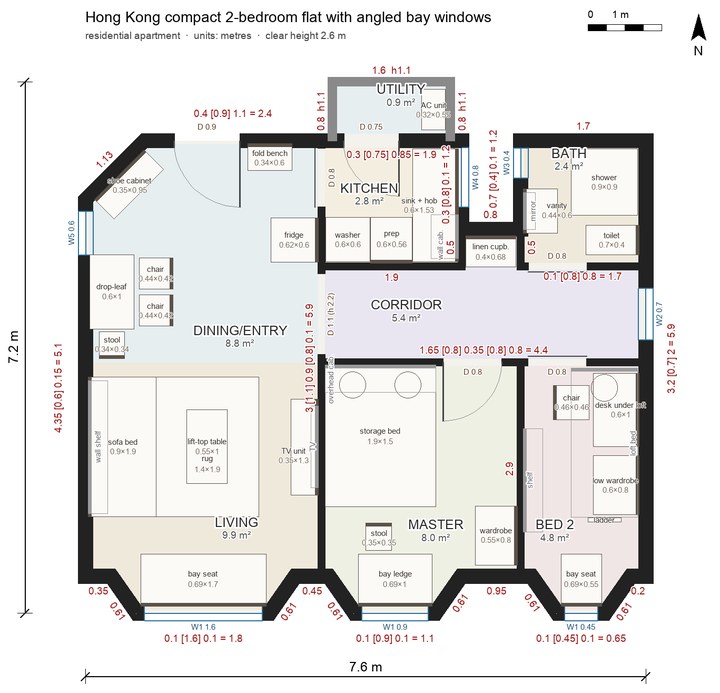} &
\includegraphics[height=2.35cm]{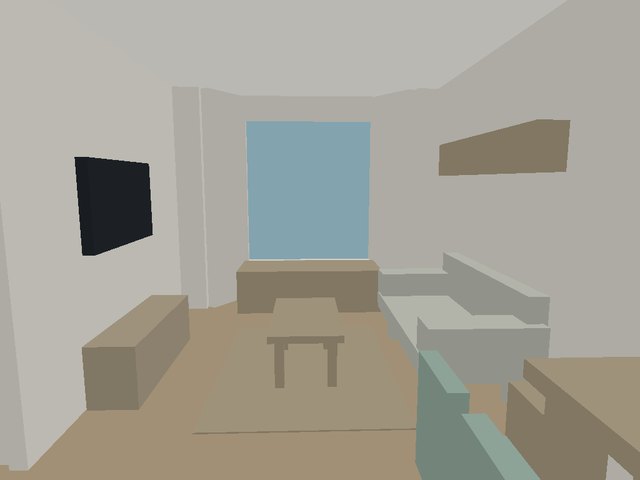} &
\includegraphics[height=2.35cm]{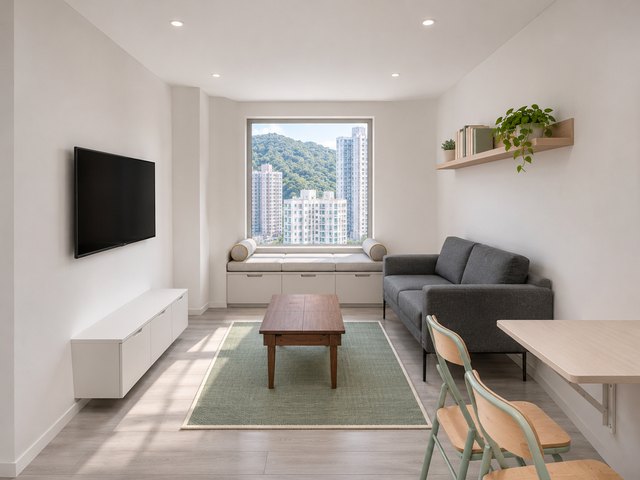} &
\includegraphics[height=2.35cm]{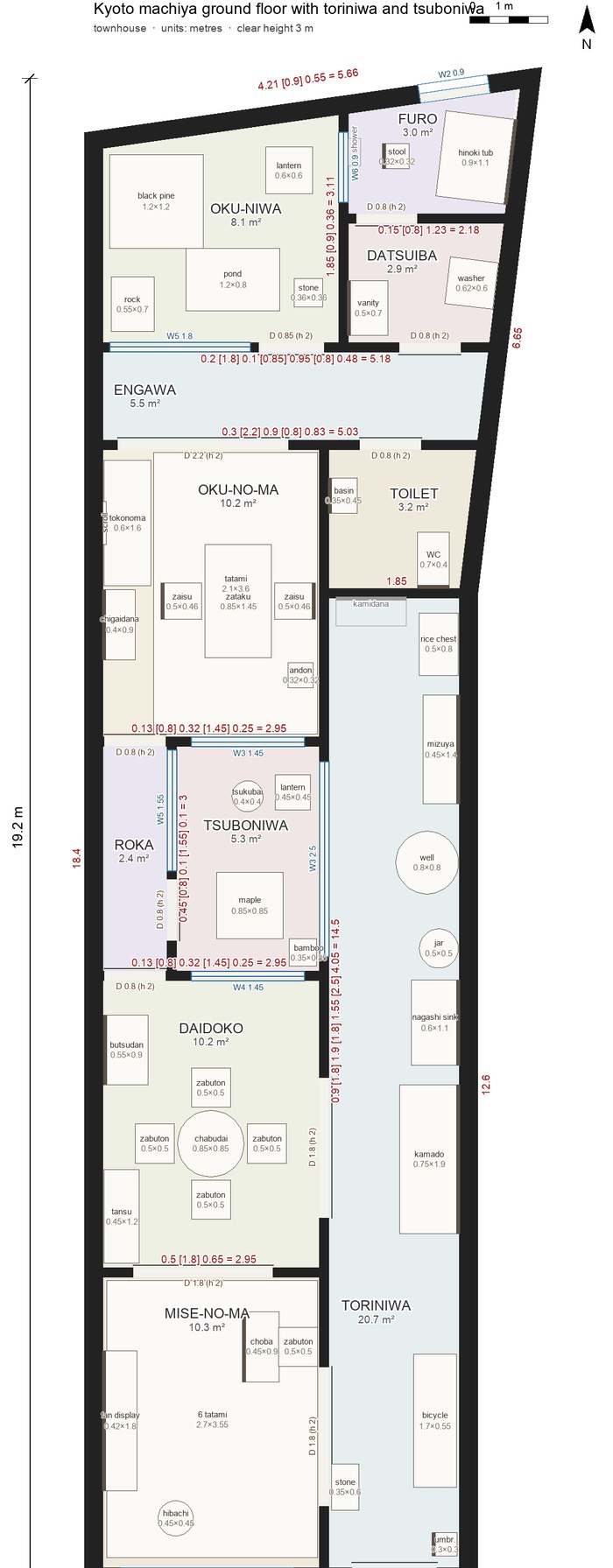} &
\includegraphics[height=2.35cm]{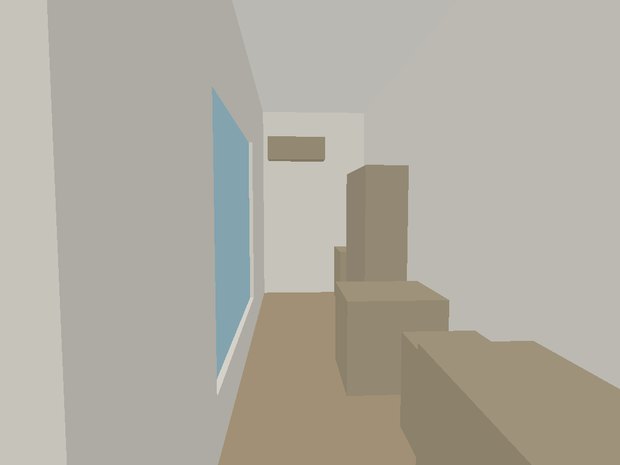} &
\includegraphics[height=2.35cm]{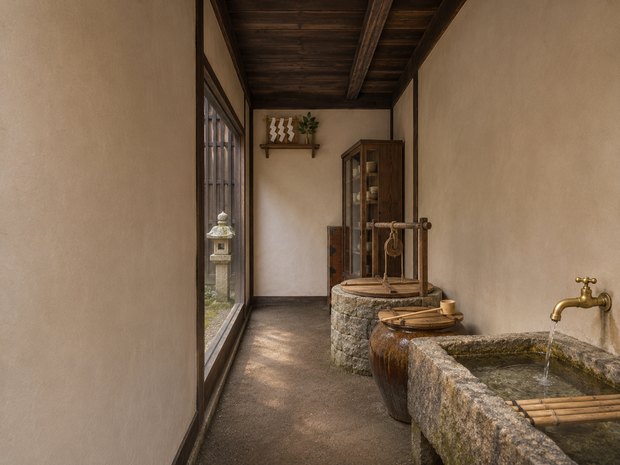} \\
\multicolumn{3}{c}{\scriptsize (a) Design 01: Compact Bay-Window Residence} &
\multicolumn{3}{c}{\scriptsize (b) Design 02: Kyoto Machiya Townhouse} \\[4pt]
\includegraphics[height=2.35cm]{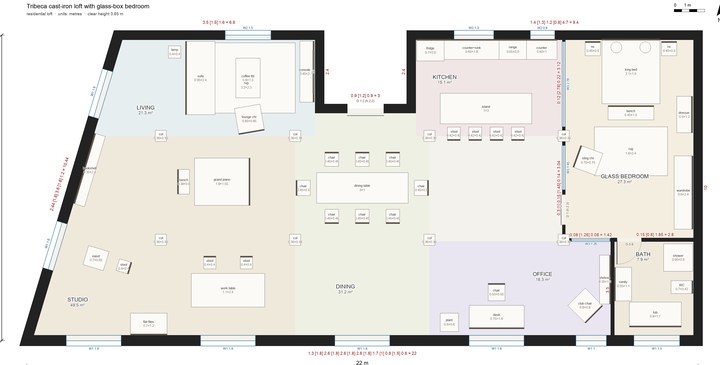} &
\includegraphics[height=2.35cm]{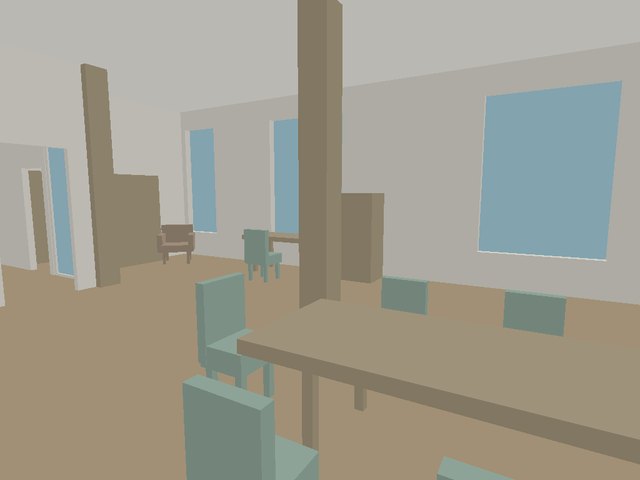} &
\includegraphics[height=2.35cm]{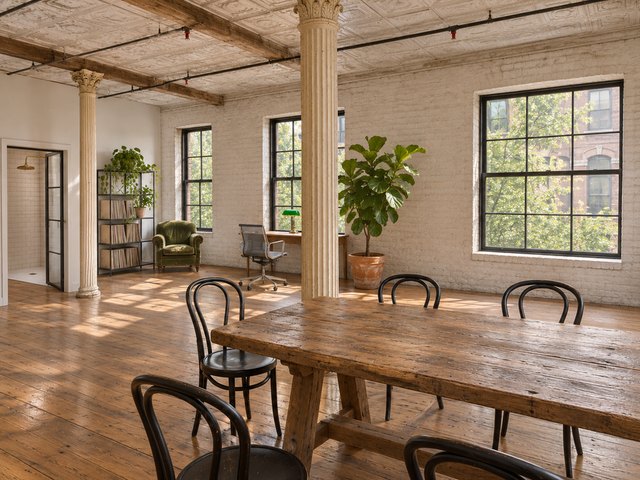} &
\includegraphics[height=2.35cm]{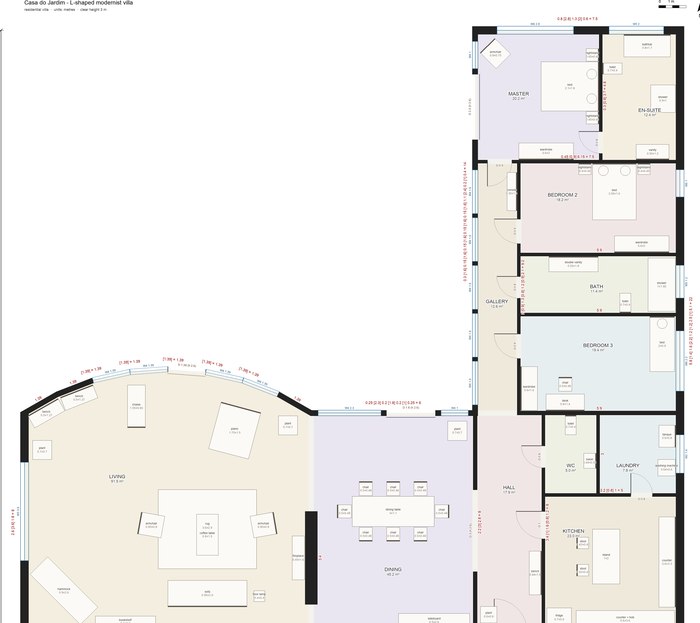} &
\includegraphics[height=2.35cm]{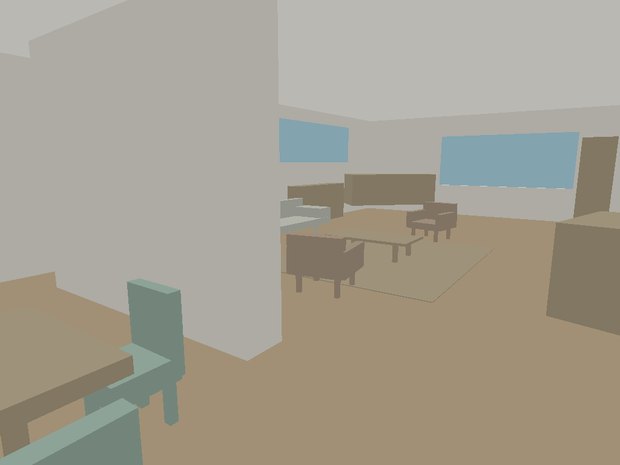} &
\includegraphics[height=2.35cm]{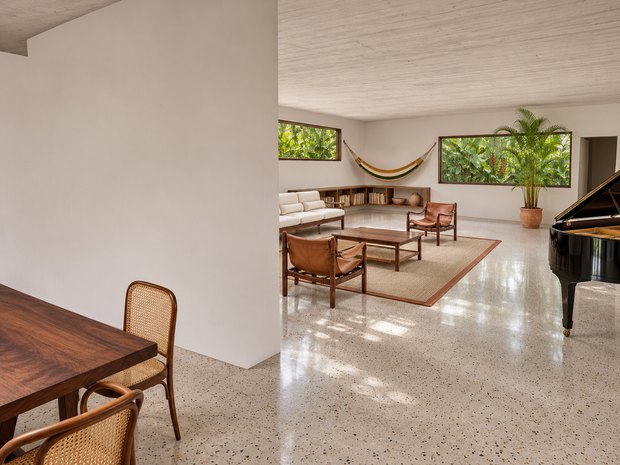} \\
\multicolumn{3}{c}{\scriptsize (c) Design 05: Tribeca Cast-Iron Loft} &
\multicolumn{3}{c}{\scriptsize (d) Design 07: Modernist Courtyard Villa} \\[4pt]
\includegraphics[height=2.35cm]{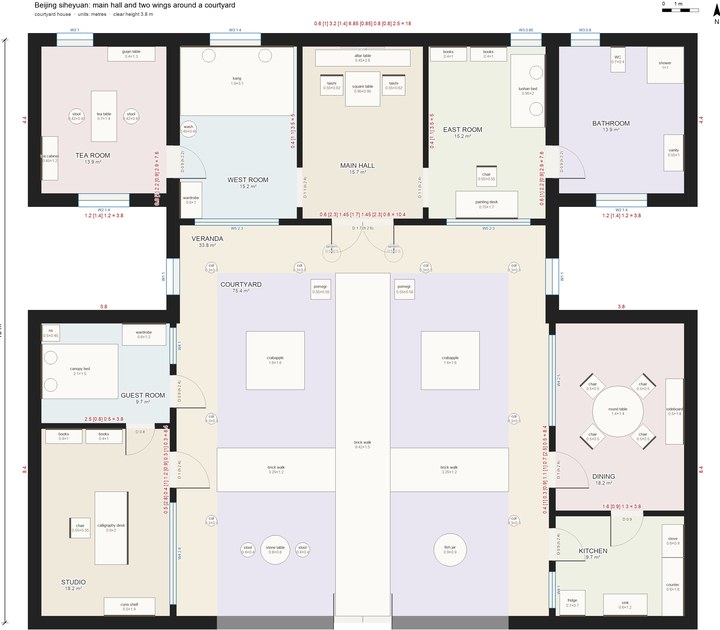} &
\includegraphics[height=2.35cm]{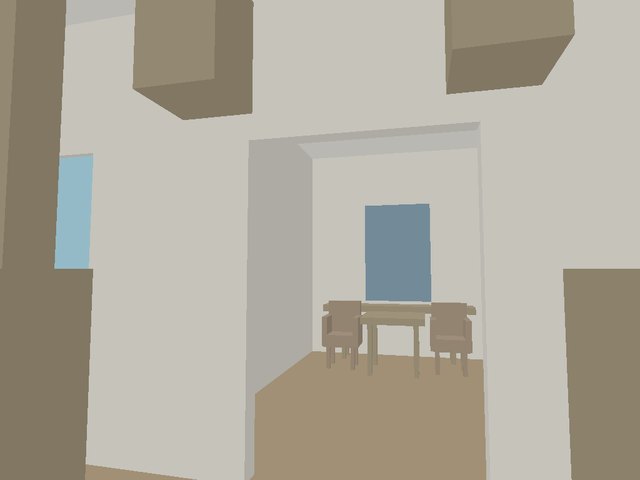} &
\includegraphics[height=2.35cm]{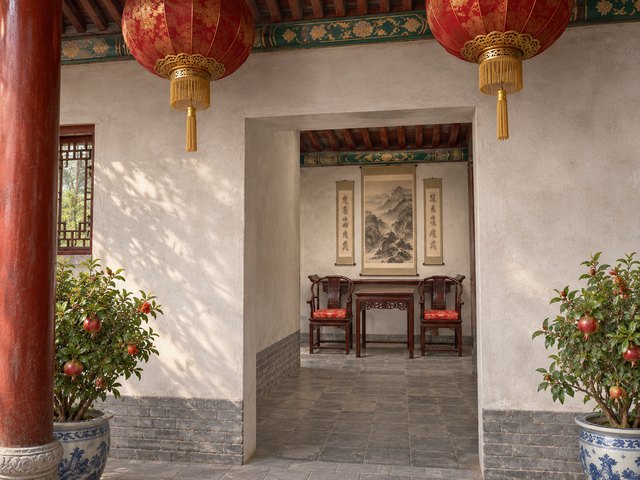} &
\includegraphics[height=2.35cm]{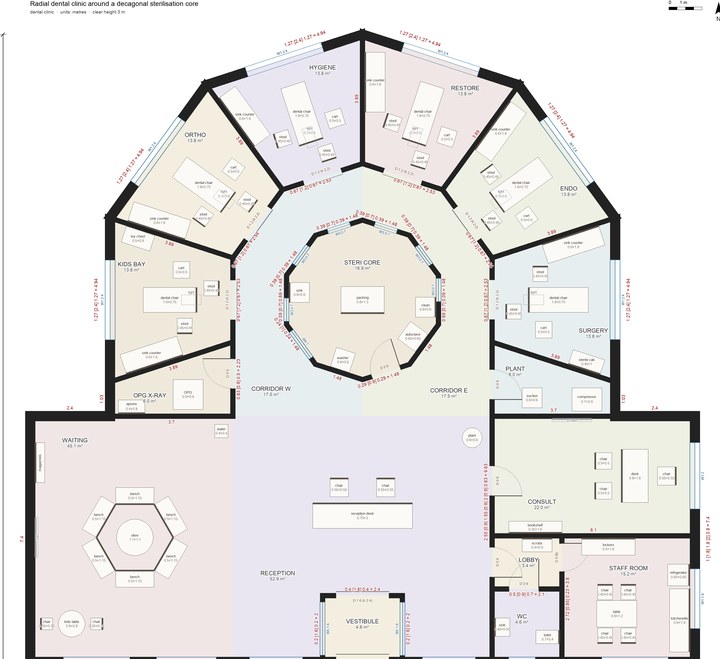} &
\includegraphics[height=2.35cm]{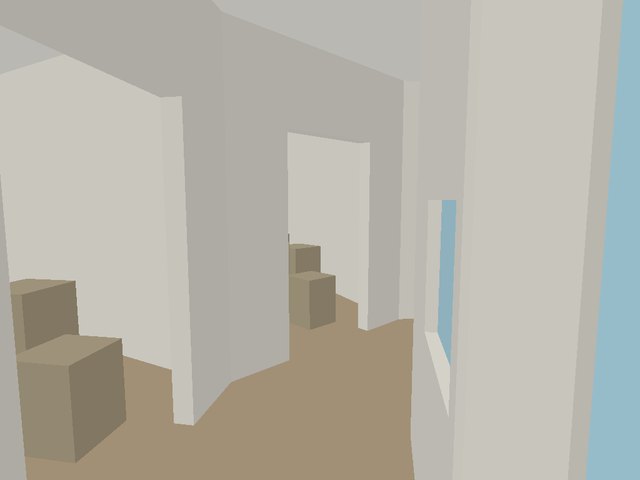} &
\includegraphics[height=2.35cm]{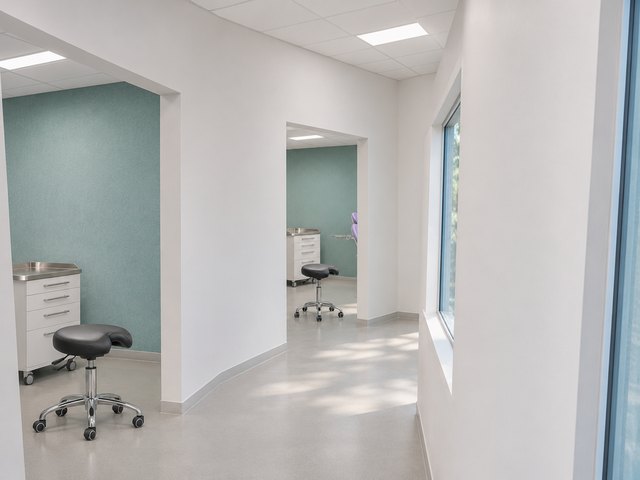} \\
\multicolumn{3}{c}{\scriptsize (e) Design 10: U-Court Courtyard Residence} &
\multicolumn{3}{c}{\scriptsize (f) Design 19: Radial Dental Clinic} \\
\end{tabular}%
}
\caption{\textbf{Floor-plan structure guides and VLM-verified starting frames across residential and clinical designs (Part 1).} Each triplet shows the metric-annotated 2D architectural floor plan (left; quantitative parsing accuracy in \cref{tab:supp:e2}), the starting-pose perspective view of the verified 3D structure guide (middle), and the VLM-checked $1024{\times}768$ starting walkthrough frame (right).}
\label{fig:supp:floorplans1}
\end{figure*}

\begin{figure*}[!p]
\centering
\footnotesize
\setlength{\tabcolsep}{2.5pt}
\resizebox{\textwidth}{!}{%
\begin{tabular}{@{}ccc@{\hspace{8pt}}ccc@{}}
\textbf{2D Floor Plan} & \textbf{3D Structure Guide} & \textbf{Generated Frame 0} & \textbf{2D Floor Plan} & \textbf{3D Structure Guide} & \textbf{Generated Frame 0} \\[2pt]
\includegraphics[height=2.35cm]{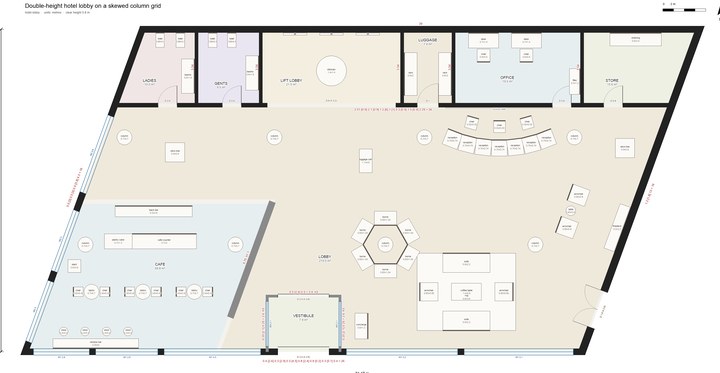} &
\includegraphics[height=2.35cm]{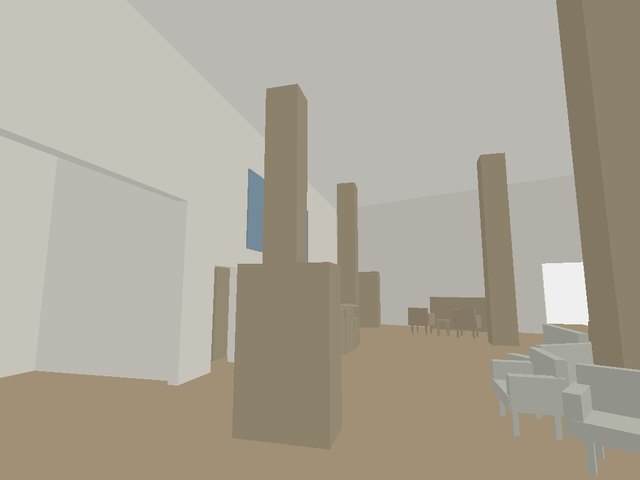} &
\includegraphics[height=2.35cm]{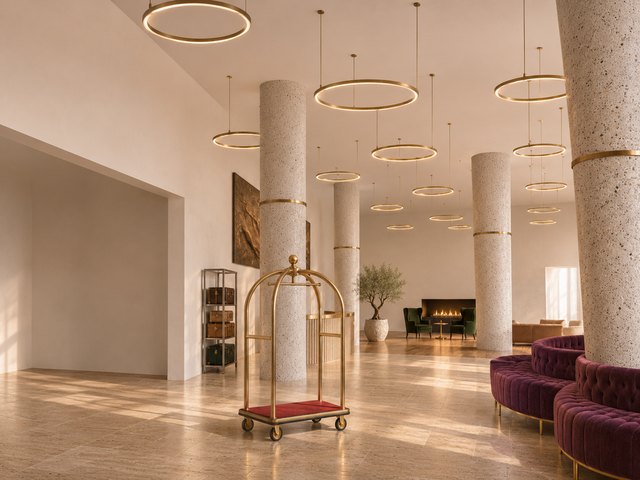} &
\includegraphics[height=2.35cm]{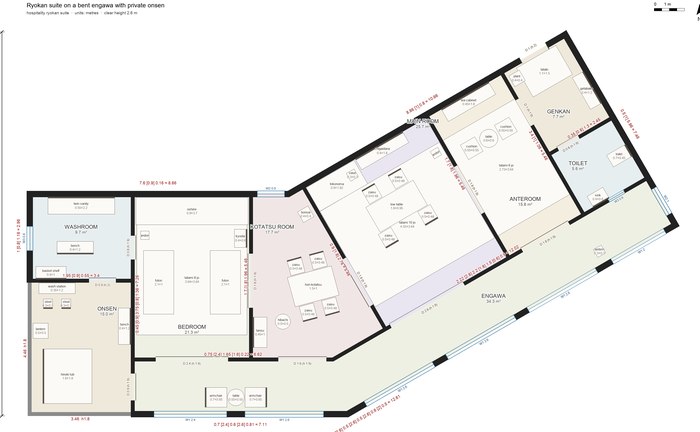} &
\includegraphics[height=2.35cm]{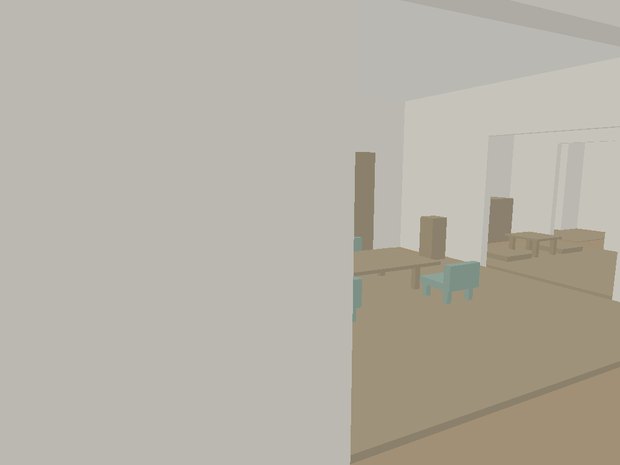} &
\includegraphics[height=2.35cm]{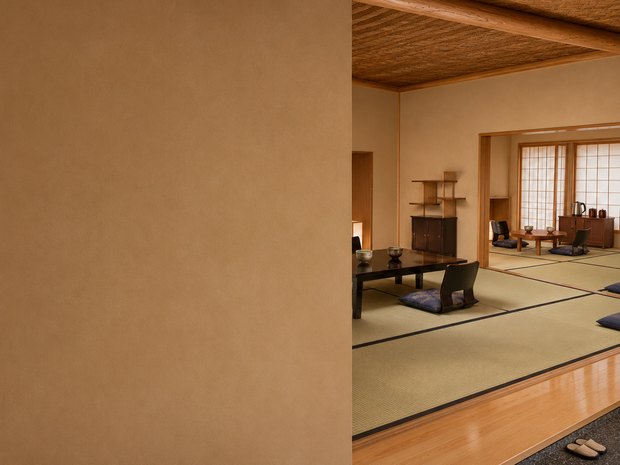} \\
\multicolumn{3}{c}{\scriptsize (a) Design 24: Skewed-Grid Hotel Lobby} &
\multicolumn{3}{c}{\scriptsize (b) Design 26: Bent-Wing Ryokan Suite} \\[4pt]
\includegraphics[height=2.35cm]{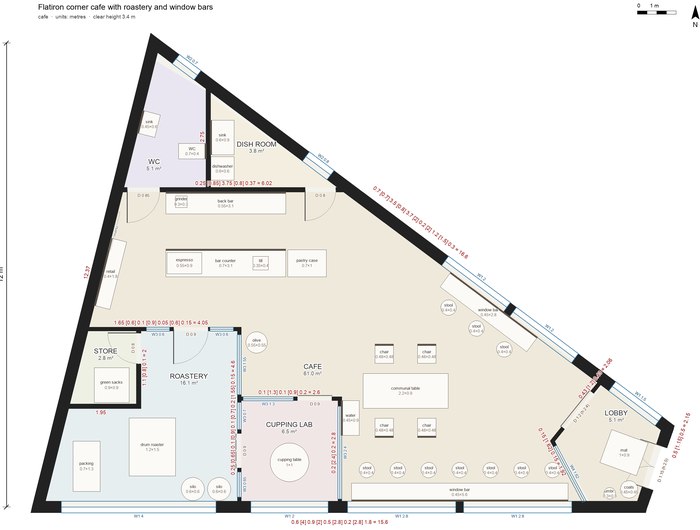} &
\includegraphics[height=2.35cm]{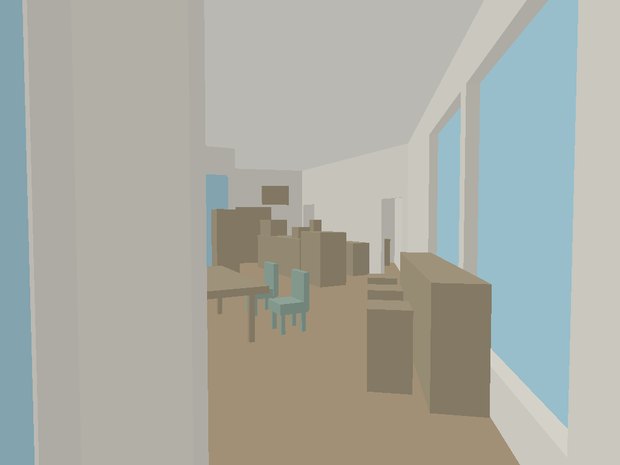} &
\includegraphics[height=2.35cm]{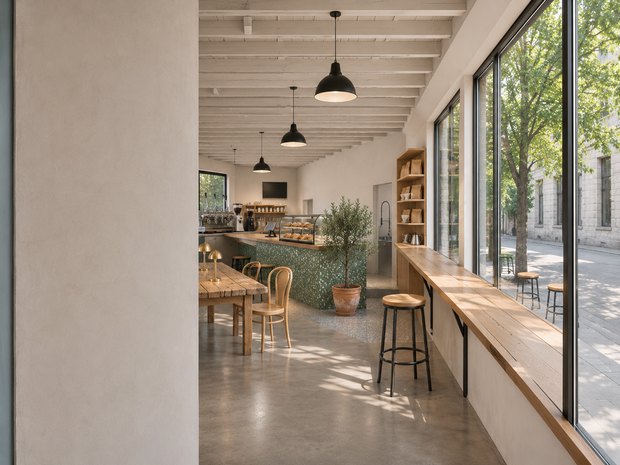} &
\includegraphics[height=2.35cm]{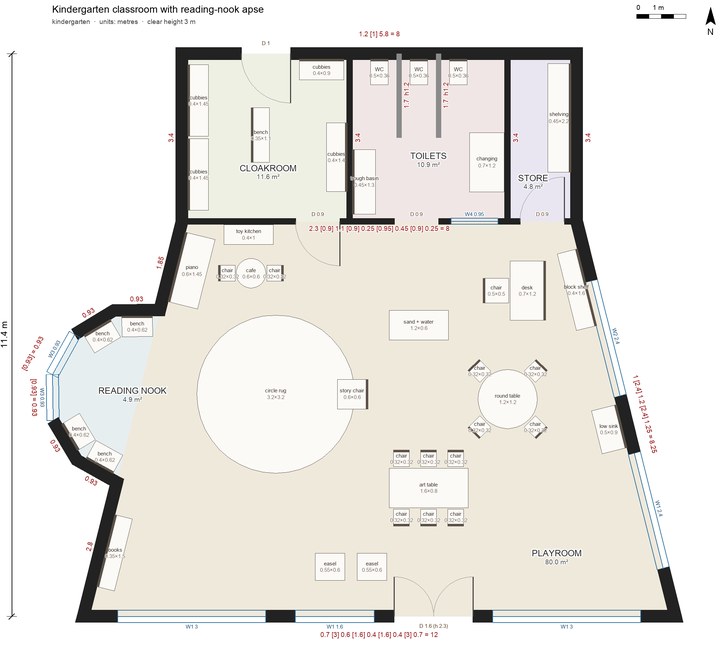} &
\includegraphics[height=2.35cm]{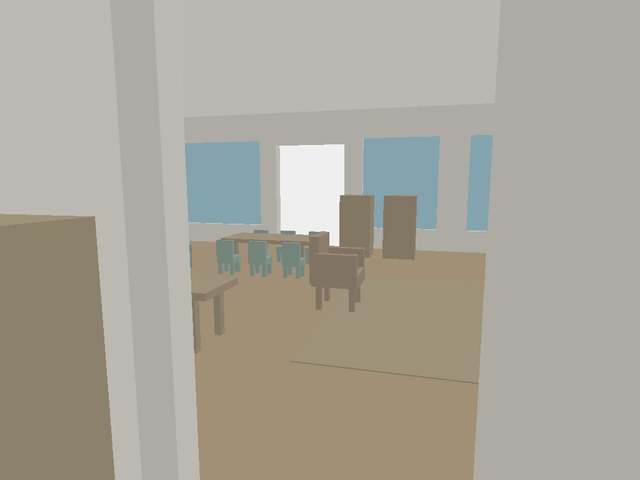} &
\includegraphics[height=2.35cm]{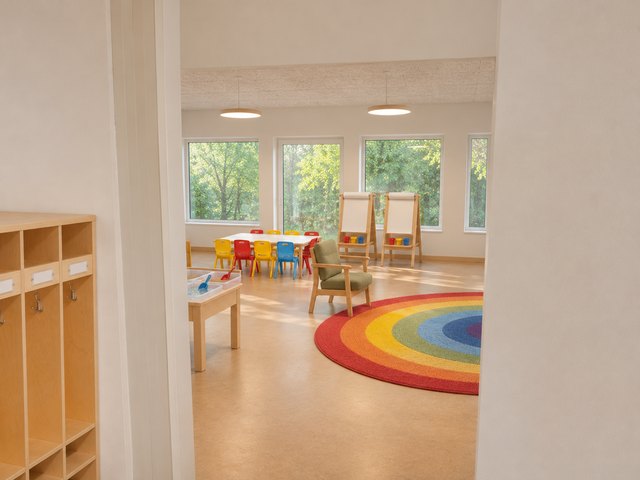} \\
\multicolumn{3}{c}{\scriptsize (c) Design 28: Flatiron Corner Cafe \& Roastery} &
\multicolumn{3}{c}{\scriptsize (d) Design 30: Kindergarten Apse Classroom} \\[4pt]
\includegraphics[height=2.35cm]{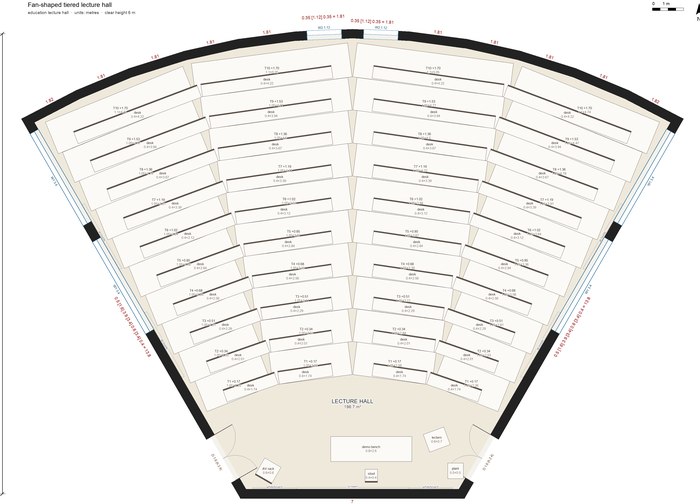} &
\includegraphics[height=2.35cm]{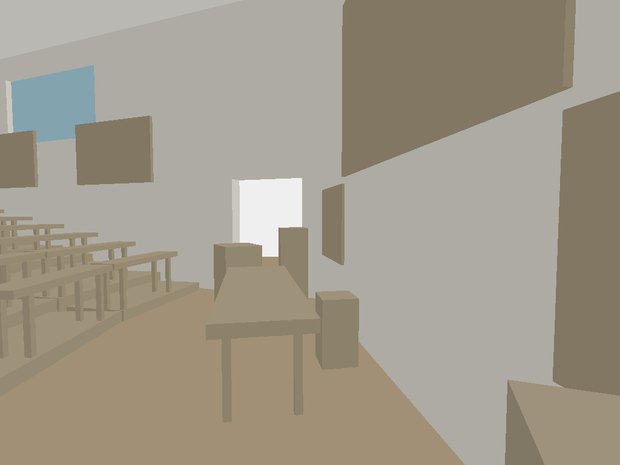} &
\includegraphics[height=2.35cm]{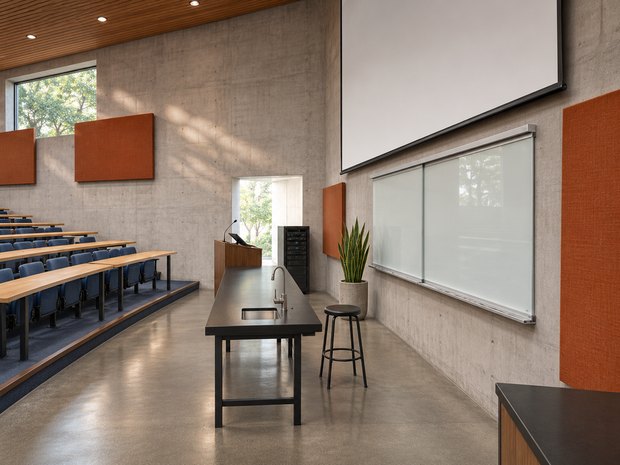} &
\includegraphics[height=2.35cm]{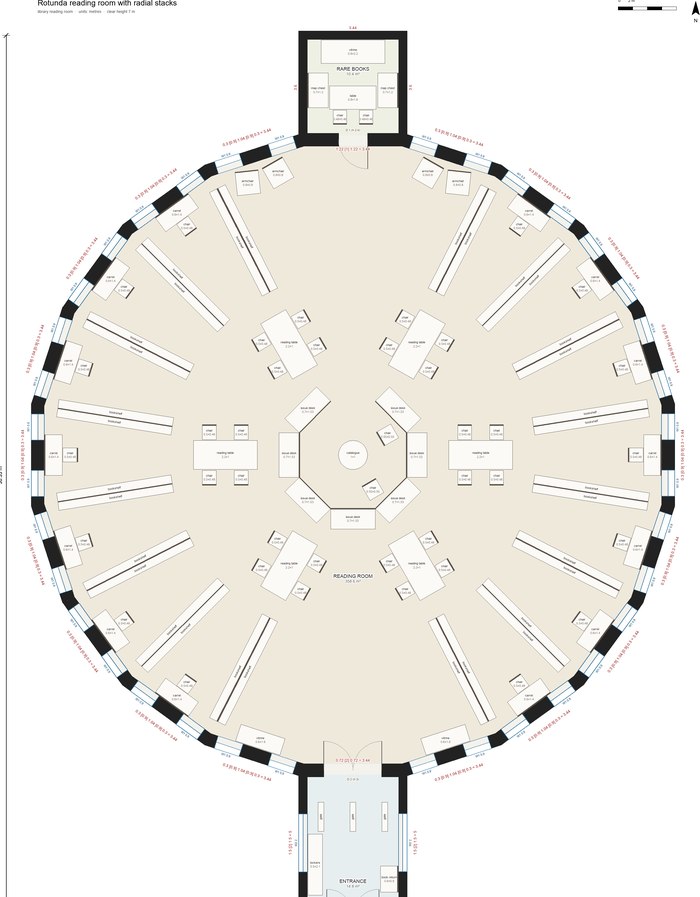} &
\includegraphics[height=2.35cm]{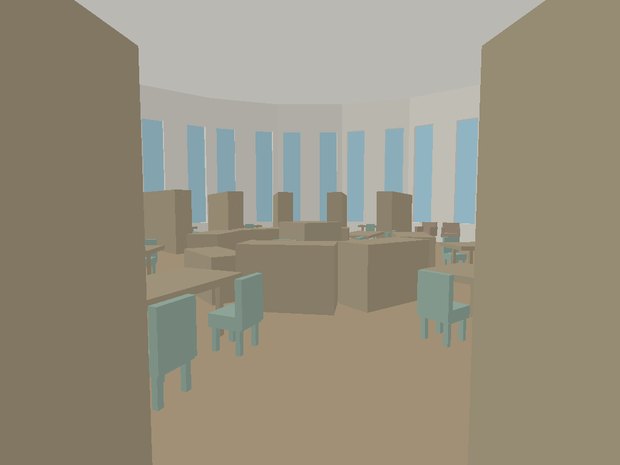} &
\includegraphics[height=2.35cm]{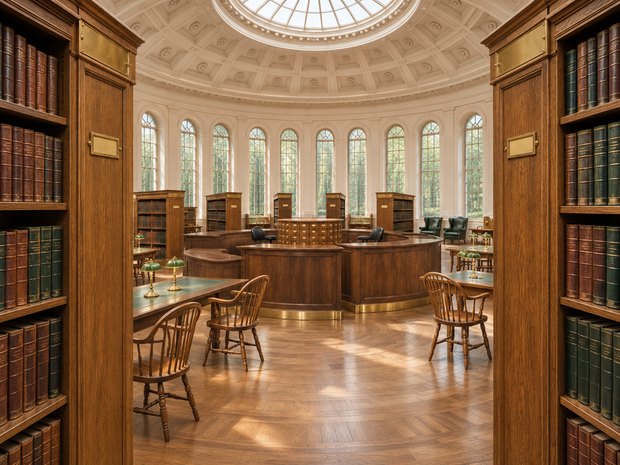} \\
\multicolumn{3}{c}{\scriptsize (e) Design 31: Fan-Shaped Tiered Lecture Hall} &
\multicolumn{3}{c}{\scriptsize (f) Design 32: Rotunda Radial Reading Room} \\
\end{tabular}%
}
\caption{\textbf{Floor-plan structure guides and VLM-verified starting frames across hospitality, commercial, and educational designs (Part 2).} Non-orthogonal walls, radial seating layouts, and polygonal apse approximations are verified by our deterministic geometric checker.}
\label{fig:supp:floorplans2}
\end{figure*}

\begin{figure*}[!p]
\centering
\footnotesize
\setlength{\tabcolsep}{2.2pt}
\begin{tabular}{@{}m{1.75cm}ccccc@{}}
 & \textbf{Ref.\ Crop} & \textbf{Early Frame} & \textbf{Mid Frame} & \textbf{Late Frame} & \textbf{Target Zoom} \\[2pt]
\multicolumn{6}{@{}l}{\scriptsize\textbf{(a) Out-of-view reference conditioning and donor substitution (cabinet entering on right at frames $28, 32, 41$; full $4{:}3$ field of view)}} \\[1pt]
\scriptsize Own Ref.\ ($A$) &
\raisebox{-0.45\height}{\includegraphics[width=2.0cm,height=1.85cm,keepaspectratio]{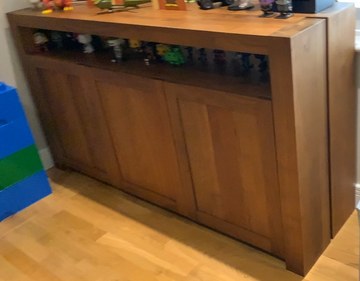}} &
\raisebox{-0.45\height}{\includegraphics[width=3.25cm]{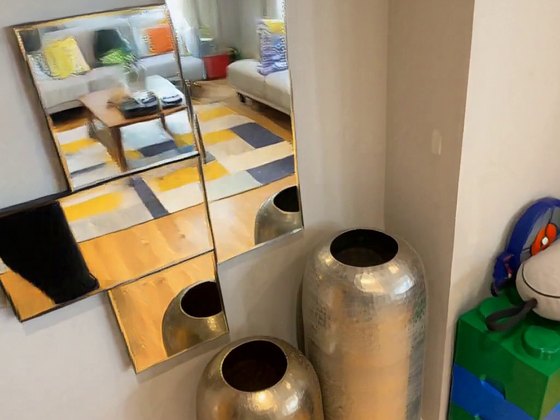}} &
\raisebox{-0.45\height}{\includegraphics[width=3.25cm]{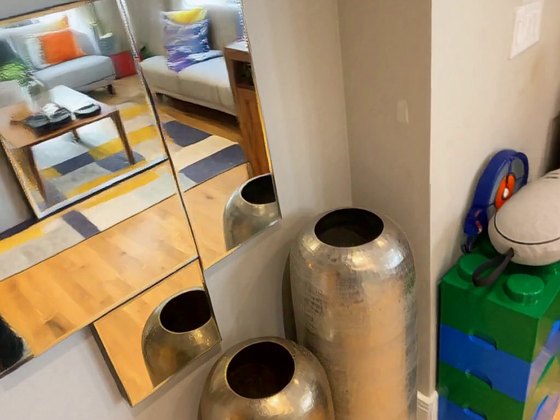}} &
\raisebox{-0.45\height}{\includegraphics[width=3.25cm]{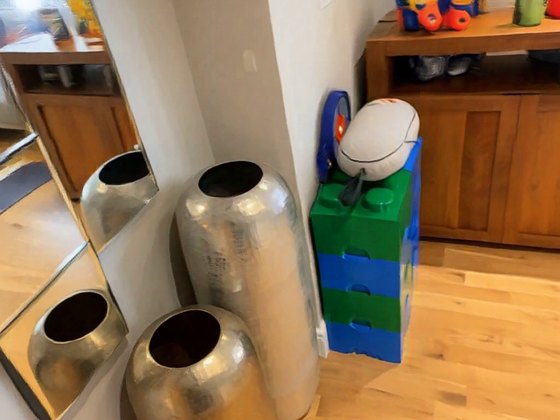}} &
\raisebox{-0.45\height}{\includegraphics[width=2.15cm,height=1.85cm,keepaspectratio]{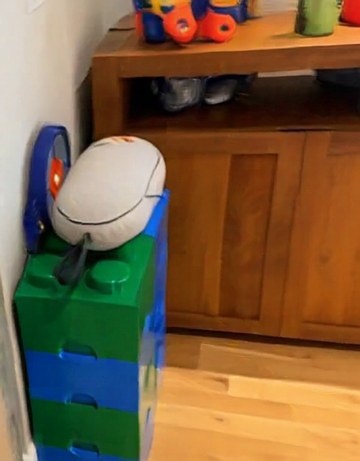}} \\[20pt]
\scriptsize Donor Ref.\ ($A'$) &
\raisebox{-0.45\height}{\includegraphics[width=2.0cm,height=1.85cm,keepaspectratio]{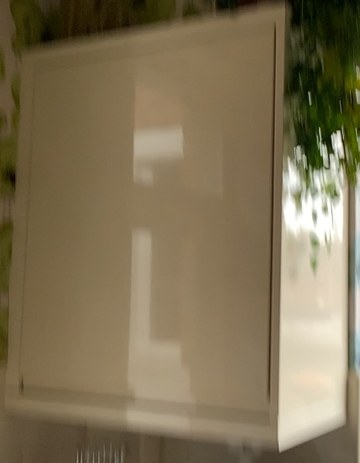}} &
\raisebox{-0.45\height}{\includegraphics[width=3.25cm]{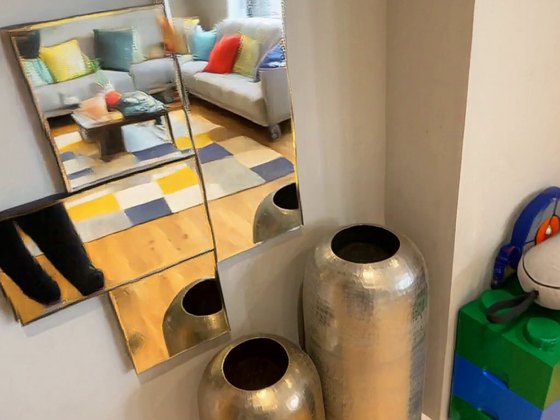}} &
\raisebox{-0.45\height}{\includegraphics[width=3.25cm]{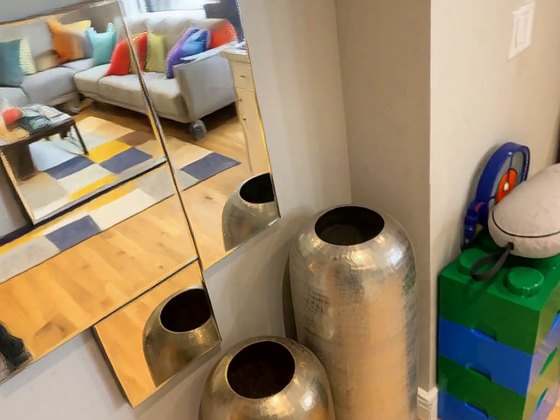}} &
\raisebox{-0.45\height}{\includegraphics[width=3.25cm]{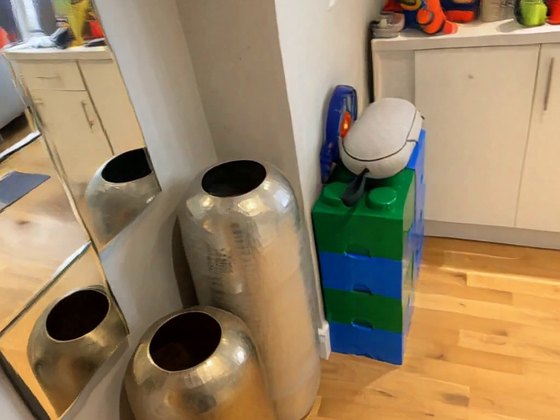}} &
\raisebox{-0.45\height}{\includegraphics[width=2.15cm,height=1.85cm,keepaspectratio]{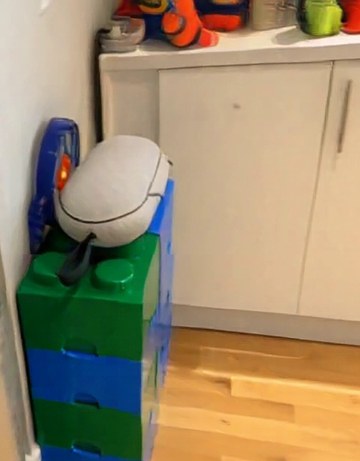}} \\[20pt]
\scriptsize No Ref. &
\centering\scriptsize\textcolor{gray}{(none)} &
\raisebox{-0.45\height}{\includegraphics[width=3.25cm]{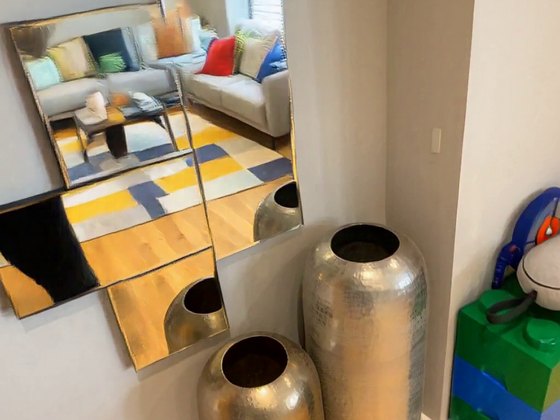}} &
\raisebox{-0.45\height}{\includegraphics[width=3.25cm]{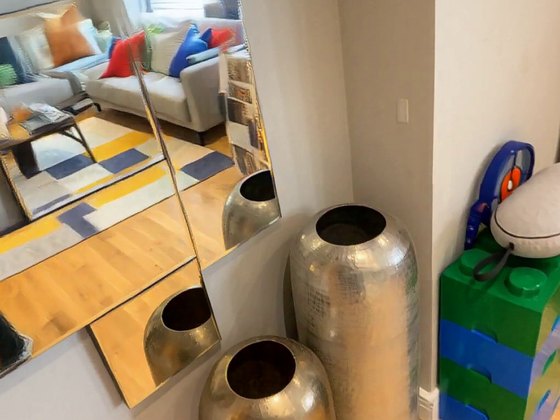}} &
\raisebox{-0.45\height}{\includegraphics[width=3.25cm]{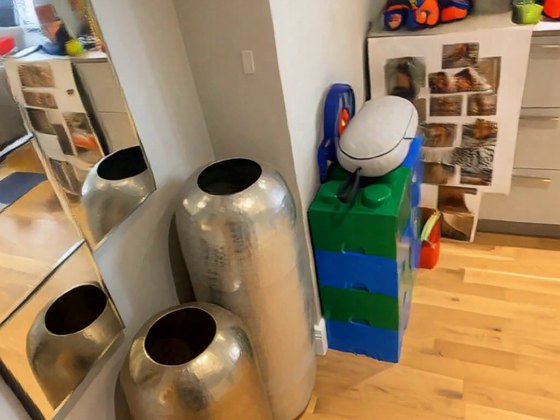}} &
\raisebox{-0.45\height}{\includegraphics[width=2.15cm,height=1.85cm,keepaspectratio]{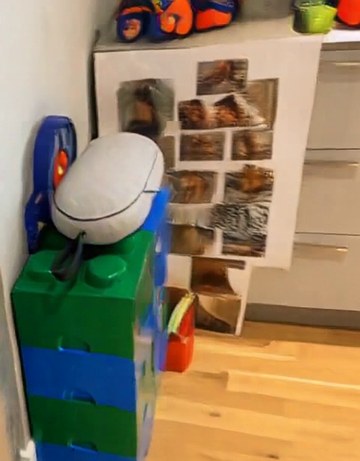}} \\[18pt]
\midrule
 & \textbf{Initial Zoom} & \textbf{Clip 1: Start} & \textbf{Clip 1: Turned Away} & \textbf{Clip 2: Return} & \textbf{Return Zoom} \\[2pt]
\multicolumn{6}{@{}l}{\scriptsize\textbf{(b) Two-clip viewpoint revisit consistency: camera pans left into kitchen in Clip 1, then returns to living room in Clip 2}} \\[1pt]
\scriptsize w/o Memory &
\raisebox{-0.45\height}{\includegraphics[width=2.15cm,height=1.85cm,keepaspectratio]{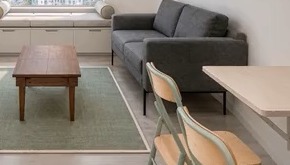}} &
\raisebox{-0.45\height}{\includegraphics[width=3.25cm]{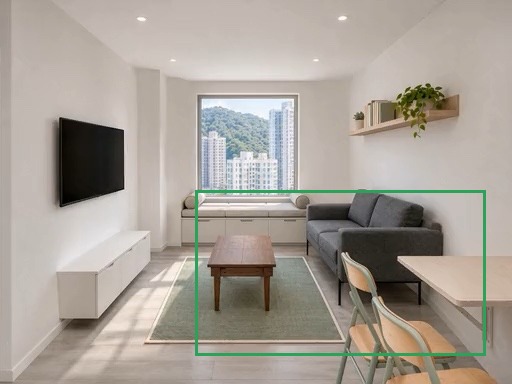}} &
\raisebox{-0.45\height}{\includegraphics[width=3.25cm]{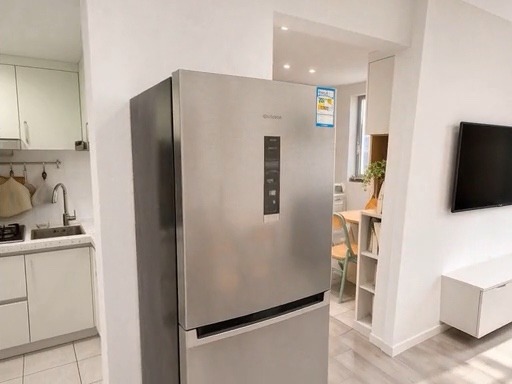}} &
\raisebox{-0.45\height}{\includegraphics[width=3.25cm]{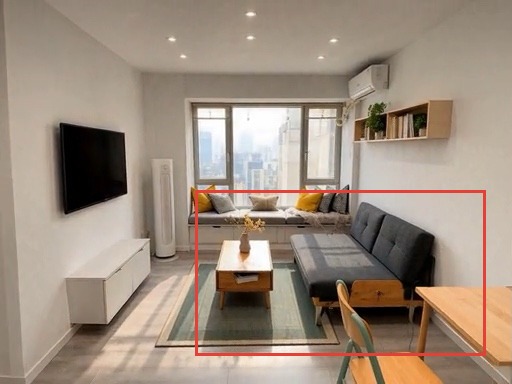}} &
\raisebox{-0.45\height}{\includegraphics[width=2.15cm,height=1.85cm,keepaspectratio]{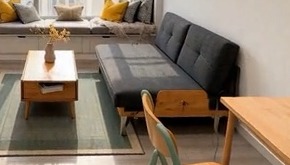}} \\[20pt]
\scriptsize \textbf{w/ Memory} &
\raisebox{-0.45\height}{\includegraphics[width=2.15cm,height=1.85cm,keepaspectratio]{fig/supp_assets/rev01_start_zoom.jpg}} &
\raisebox{-0.45\height}{\includegraphics[width=3.25cm]{fig/supp_assets/rev01_start.jpg}} &
\raisebox{-0.45\height}{\includegraphics[width=3.25cm]{fig/supp_assets/rev01_away.jpg}} &
\raisebox{-0.45\height}{\includegraphics[width=3.25cm]{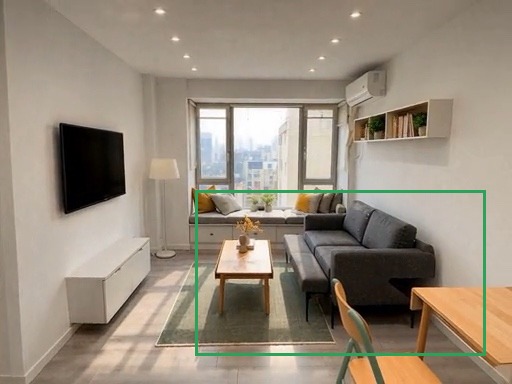}} &
\raisebox{-0.45\height}{\includegraphics[width=2.15cm,height=1.85cm,keepaspectratio]{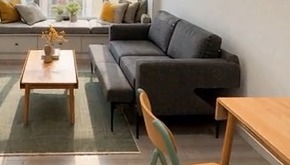}} \\[14pt]
\end{tabular}
\caption{\textbf{Multi-frame reference substitution and cross-clip viewpoint revisit consistency.} (a)~Full $4{:}3$ field-of-view progression complementing Figure~3 of the main paper under the same initial frame, DUVF proxy, camera trajectory, and seed (unsegmented source crops shown for visual context; \emph{No Ref.} omits reference crops and picture-binding clauses): as the camera pans right, the target slot reproduces the dark wooden sideboard ($A$), adopts the white lacquered cabinet ($A'$), or synthesizes open shelving without references while keeping surrounding layout stable. (b)~Across two chained clips where the living-room sofa and coffee table completely leave the view in Clip~1, generation without memory drifts to an armless oak-base futon and drawer table upon return (red box), whereas our object-centric revisit memory preserves the square-armrest dark sofa on thin black legs and slender-legged table from Clip~1 (green box).}
\label{fig:supp:ref_swap}
\end{figure*}

\begin{figure*}[!p]
\centering
\footnotesize
\setlength{\tabcolsep}{2.2pt}
\begin{tabular}{@{}lcccccc@{}}
 & \multicolumn{2}{c}{\textbf{Object Addition (\emph{Add})}} & \multicolumn{2}{c}{\textbf{Object Translation (\emph{Move})}} & \multicolumn{2}{c}{\textbf{Object Deletion (\emph{Delete})}} \\
\cmidrule(lr){2-3}\cmidrule(lr){4-5}\cmidrule(lr){6-7}
 & Before & After & Before & After & Before & After \\[2pt]
\raisebox{0.75cm}{\scriptsize Layout} &
\includegraphics[width=2.55cm]{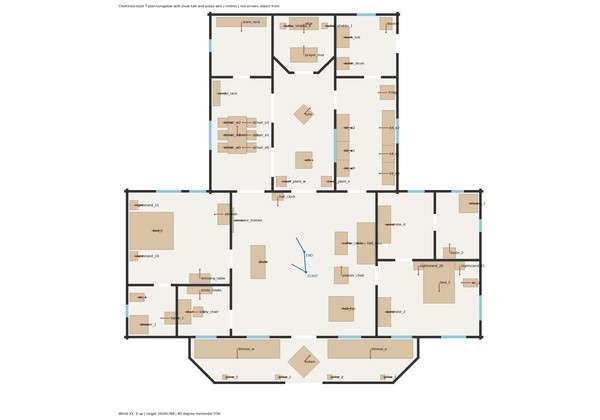} &
\includegraphics[width=2.55cm]{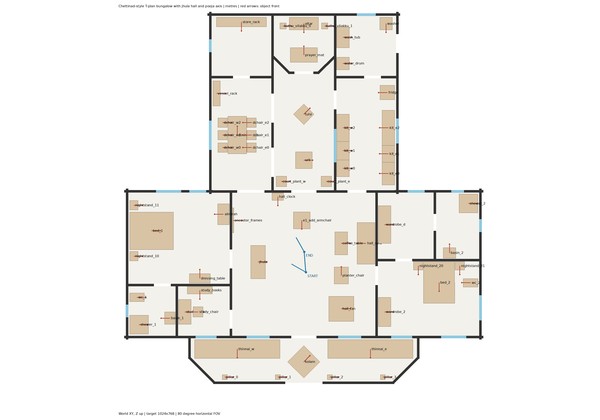} &
\includegraphics[width=2.55cm]{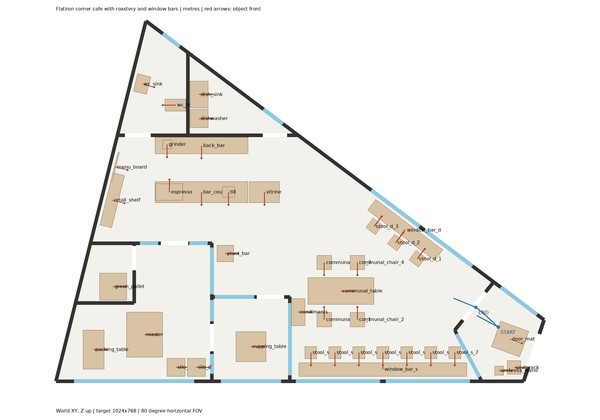} &
\includegraphics[width=2.55cm]{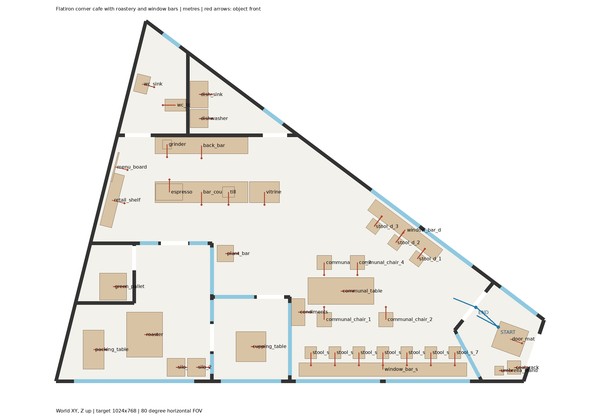} &
\includegraphics[width=2.55cm]{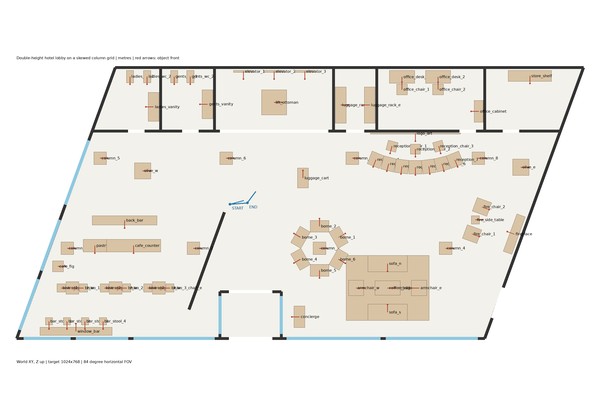} &
\includegraphics[width=2.55cm]{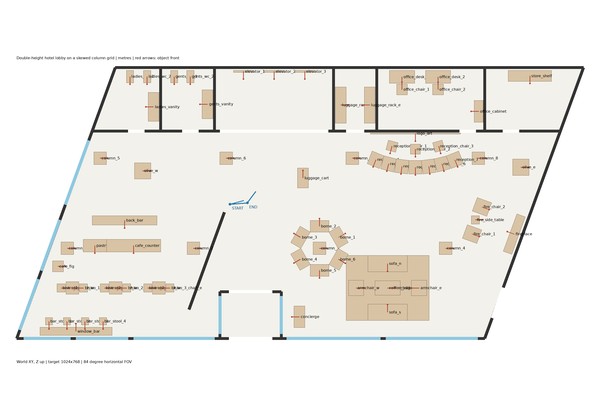} \\[2pt]
\raisebox{0.8cm}{\scriptsize DUVF} &
\includegraphics[width=2.55cm]{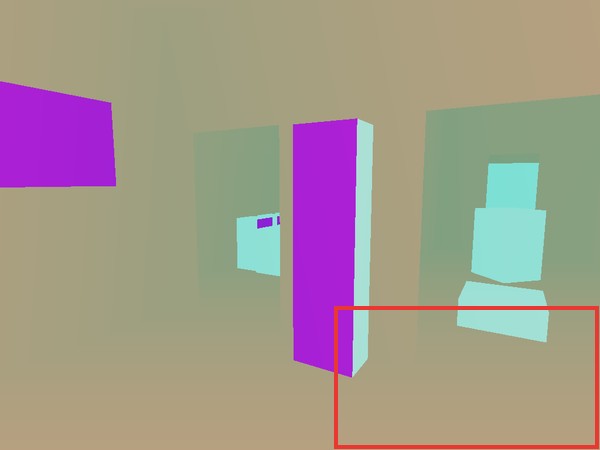} &
\includegraphics[width=2.55cm]{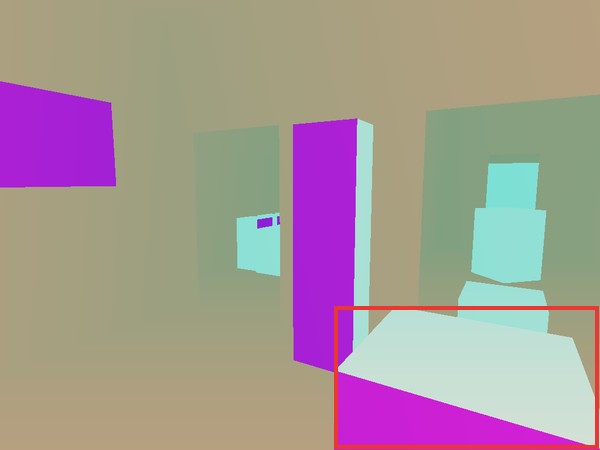} &
\includegraphics[width=2.55cm]{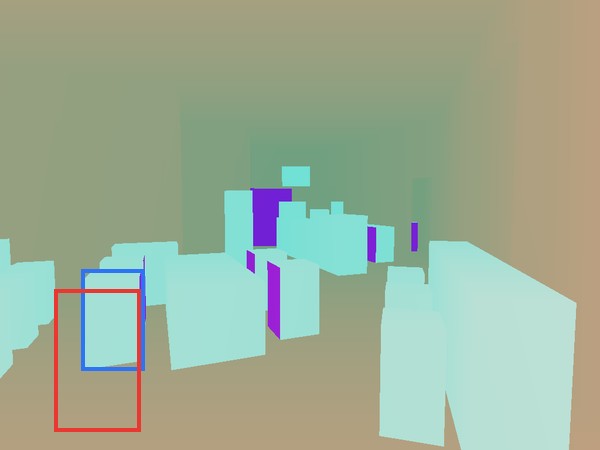} &
\includegraphics[width=2.55cm]{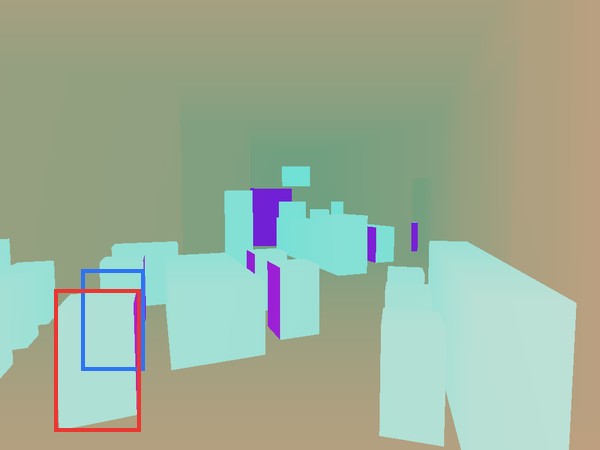} &
\includegraphics[width=2.55cm]{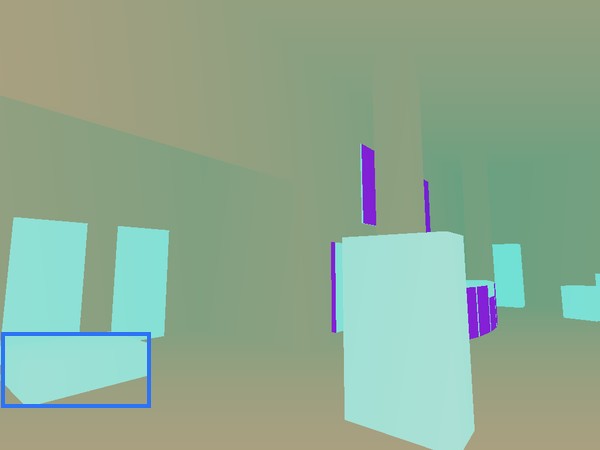} &
\includegraphics[width=2.55cm]{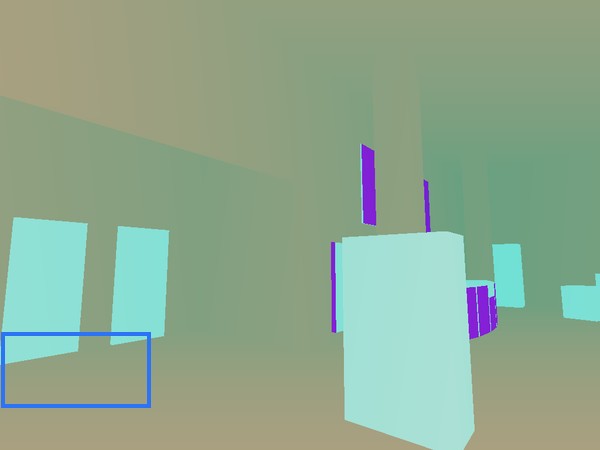} \\[2pt]
\raisebox{0.8cm}{\scriptsize Video} &
\includegraphics[width=2.55cm]{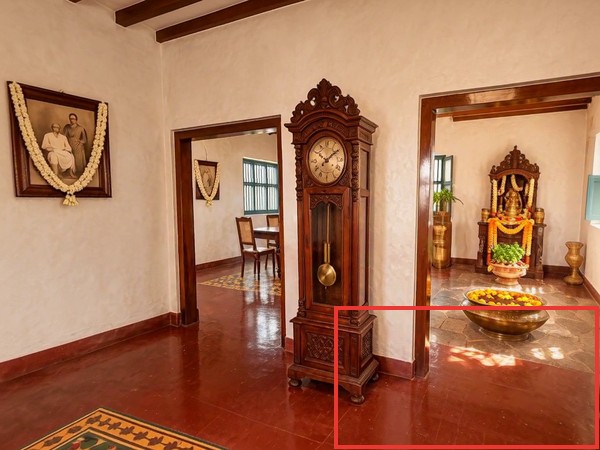} &
\includegraphics[width=2.55cm]{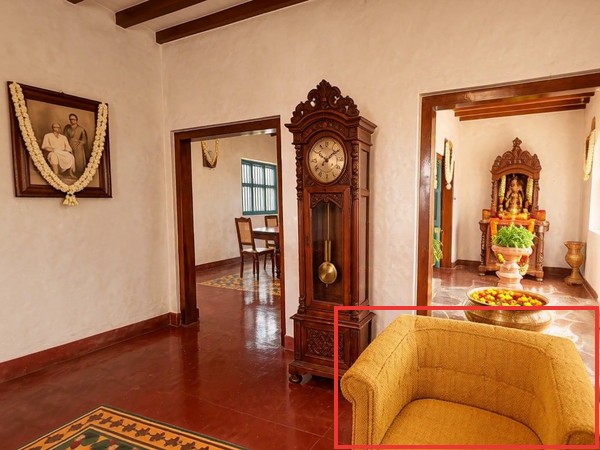} &
\includegraphics[width=2.55cm]{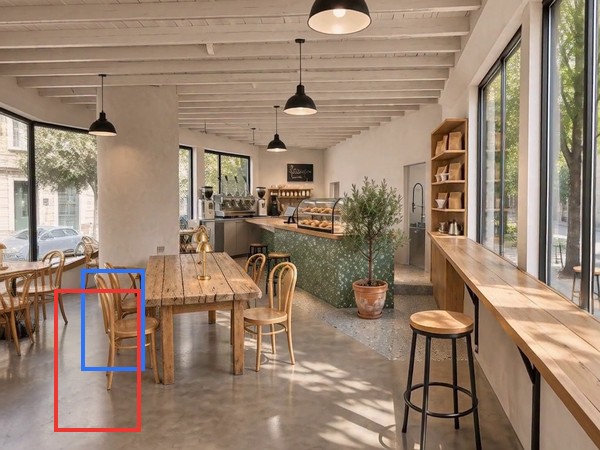} &
\includegraphics[width=2.55cm]{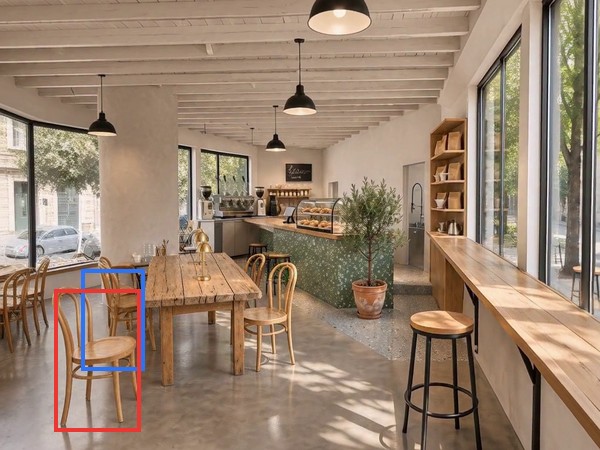} &
\includegraphics[width=2.55cm]{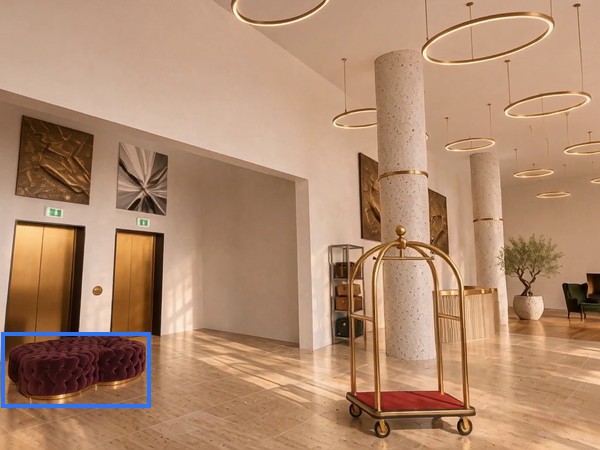} &
\includegraphics[width=2.55cm]{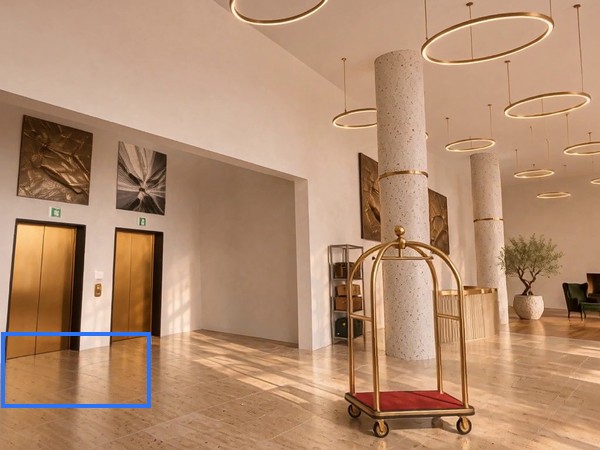} \\[2pt]
\raisebox{0.7cm}{\scriptsize Zoom} &
\includegraphics[width=2.55cm]{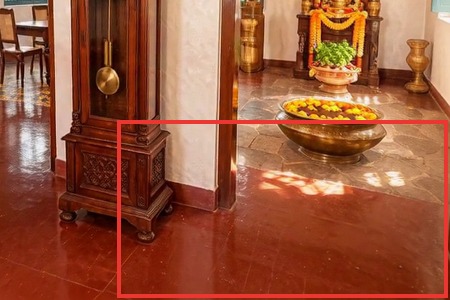} &
\includegraphics[width=2.55cm]{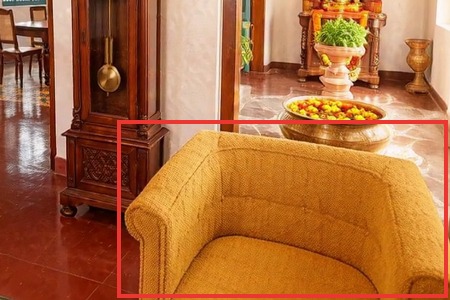} &
\includegraphics[width=2.55cm]{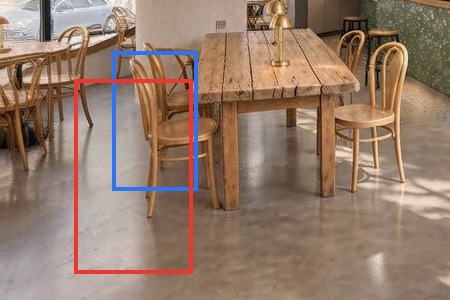} &
\includegraphics[width=2.55cm]{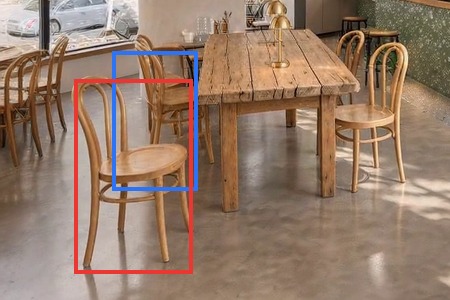} &
\includegraphics[width=2.55cm]{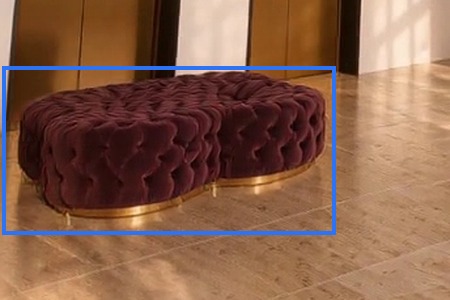} &
\includegraphics[width=2.55cm]{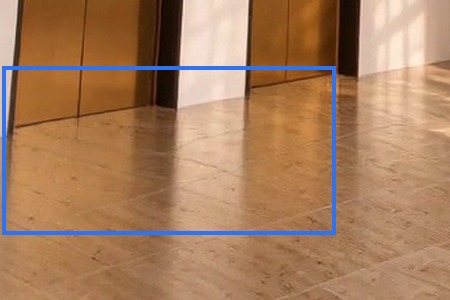} \\
\end{tabular}
\caption{\textbf{Selected examples of localized programmable 3D scene editing across $1024{\times}768$ walkthroughs} (fixed starting frame, camera trajectory, and seed). Blue and red boxes denote projected 3D program boxes before and after editing: adding a mustard armchair in a courtyard bungalow (Design~08, \emph{Add}), pulling out a bentwood dining chair in a corner cafe (Design~28, \emph{Move}), and removing an elevator-hall ottoman in a hotel lobby (Design~24, \emph{Delete}).}
\label{fig:supp:edits}
\end{figure*}

\begin{figure*}[!p]
\centering
\footnotesize
\setlength{\tabcolsep}{6pt}
\begin{tabular}{@{}cc@{\hspace{18pt}}cc@{}}
\textbf{Transparent Donor ($A'$)} & \textbf{Generated Target Crop} & \textbf{Before $+90^\circ$ Yaw} & \textbf{After $+90^\circ$ Yaw} \\[2pt]
\includegraphics[height=2.6cm]{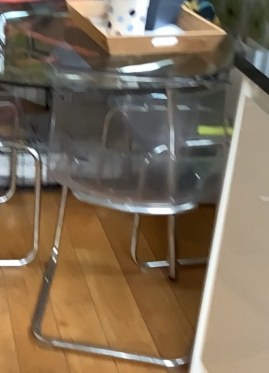} &
\includegraphics[height=2.6cm]{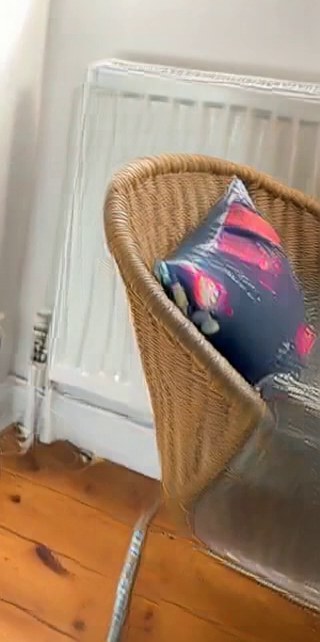} &
\includegraphics[height=2.6cm]{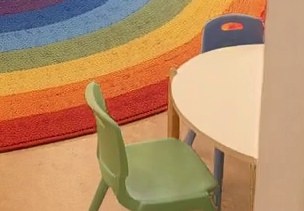} &
\includegraphics[height=2.6cm]{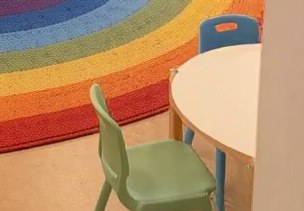} \\
\multicolumn{2}{c}{\scriptsize (a) Transparent acrylic donor approximated as woven wicker chair} &
\multicolumn{2}{c}{\scriptsize (b) Subtle appearance shift under in-place yaw rotation with occluded front face} \\
\end{tabular}
\caption{\textbf{Representative failure cases and limitations} (\cref{sec:supp:limitations}). (a)~When conditioned on an uncommon transparent acrylic donor chair (unsegmented source crop shown), a chair appears in the target region but shifts toward a more common indoor wicker texture. (b)~Rotating a compact chair by $+90^\circ$ in place while its front face is occluded behind a table alters the rendered 3D box silhouette only slightly, yielding a subtle visual orientation change.}
\label{fig:supp:failures}
\end{figure*}

To provide a visual assessment of \method across diverse interior typologies and control modes, we present qualitative galleries in \cref{fig:supp:floorplans1,fig:supp:floorplans2,fig:supp:ref_swap,fig:supp:edits,fig:supp:failures}, covering 12 architectural floor-plan designs (\cref{fig:supp:floorplans1,fig:supp:floorplans2}), multi-frame out-of-view reference substitution and two-clip viewpoint revisit consistency (\cref{fig:supp:ref_swap}), localized programmable layout editing (\cref{fig:supp:edits}), and representative failure modes (\cref{fig:supp:failures}).

\clearpage

\FloatBarrier
\end{document}